\documentclass[10pt,twocolumn,letterpaper]{article}

\usepackage{paperstyle}

\usepackage{graphicx}
\usepackage{amsmath}
\usepackage{amssymb}
\usepackage{booktabs}
\usepackage{multirow}
\usepackage{pifont}
\usepackage{xcolor}
\usepackage{algorithm}
\usepackage{algpseudocode}
\usepackage{graphicx, colortbl}
\usepackage{tabularx}
\usepackage{threeparttable}
\usepackage[table]{xcolor}
\definecolor{mygreen}{HTML}{D3EBC5}

\definecolor{strokeCoral}{RGB}{226,103,91}
\definecolor{strokeOrange}{RGB}{229,159,57}
\definecolor{strokeTeal}{RGB}{42,166,151}
\definecolor{strokeBlue}{RGB}{90,139,218}
\definecolor{strokePurple}{RGB}{130,93,202}
\definecolor{strokePink}{RGB}{221,88,148}

\newcommand{\strokecolours}{%
\textcolor{strokeCoral}{c}%
\textcolor{strokeOrange}{o}%
\textcolor{strokeTeal}{l}%
\textcolor{strokeBlue}{o}%
\textcolor{strokePurple}{u}%
\textcolor{strokePink}{r}%
\textcolor{strokeCoral}{s}%
}

\definecolor{parentA}{HTML}{E06830}
\definecolor{parentB}{HTML}{109088}

\providecommand{\bl}{}\renewcommand{\bl}[1]{#1}
\definecolor{oursblue}{RGB}{230,245,255}
\definecolor{linkblue}{rgb}{0.21,0.49,0.74}
\usepackage[pagebackref,breaklinks,colorlinks,allcolors=linkblue]{hyperref}

\usepackage{pdfrender}
\newcommand{\titlecrossover}{\textcolor{strokeCoral}{C}\textcolor{strokeOrange}{r}\textcolor{strokeTeal}{o}\textcolor{strokeBlue}{s}\textcolor{strokePurple}{s}\textcolor{strokePink}{o}\textcolor{strokeCoral}{v}\textcolor{strokeOrange}{e}\textcolor{strokeTeal}{r}}
\newcommand{\titlesketching}{{\fontfamily{augie}\selectfont\textpdfrender{TextRenderingMode=FillStroke,LineWidth=0.45pt}{Sketching}}}
\newcommand{\fittitle}[2]{\begingroup
  \sbox0{#1}\sbox2{#2}%
  \ifdim\wd2>\dimexpr\linewidth-2pt\relax\sbox2{\resizebox{\dimexpr\linewidth-2pt\relax}{!}{\usebox2}}\fi
  \raisebox{0pt}[\ht0][\dp0]{\usebox2}\endgroup}
\title{\texorpdfstring{\fittitle{Crossover Sketching: Creating Child Sketches from the Strokes of Their Parents}{\titlecrossover{} \titlesketching: Creating Child Sketches from the Strokes of Their Parents}}{Crossover Sketching: Creating Child Sketches from the Strokes of Their Parents}}
\newcommand{\authorlink}[2]{\href{#1}{\textbf{#2}}}
\vspace{-1em}
\author{%
\raisebox{12pt}[0pt][0pt]{\begin{tabular}[t]{@{}c@{}}
\authorlink{https://thecoder1012.github.io/}{Arkaprabha Basu}$^{1,2}$, \quad
\authorlink{https://chaitron.github.io/}{Chaitat Utintu}$^{1,3}$, \quad
\authorlink{https://www.surrey.ac.uk/people/yi-zhe-song}{Yi-Zhe Song}$^{1}$
\\
$^{1}$SketchX, CVSSP, University of Surrey \quad $^{2}$CoSTAR National Lab \quad $^{3}$UKRI AI: CDT in AI
\\
\texttt{\{a.basu, chaitat.u, y.song\}@surrey.ac.uk}
\\
\textbf{\href{https://thecoder1012.github.io/crossover_sketch/}{Project Page}} \quad $|$ \quad
\textbf{\href{https://github.com/Thecoder1012/crossover_sketch}{Code}}
\end{tabular}}%
\end{tabular}\vspace{24pt}\begin{tabular}{@{}c@{}}%
}

\newcommand{\rd}[1]{\textcolor{black}{#1}}
\begin{document}
\twocolumn[{\renewcommand\twocolumn[1][]{#1}
\maketitle
\centering
\vspace{-1.5em}
\includegraphics[width=\textwidth]{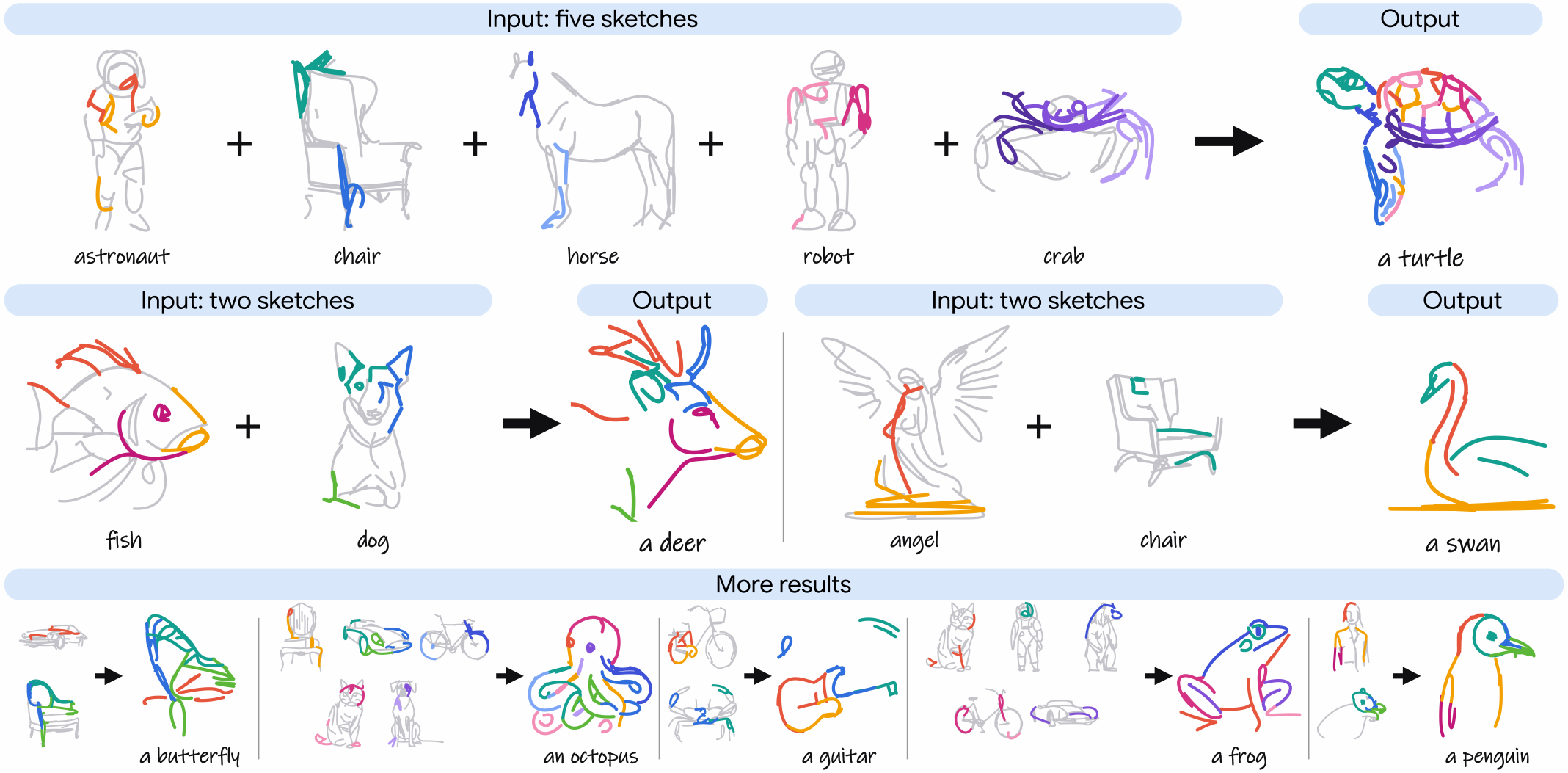}
\vspace{-2em}
\captionof{figure}{\textbf{A crossover of input sketches to create a new one.} Given a few parent sketches and a target word, \textit{Crossover Sketching} creates a child using only existing strokes, each bent slightly. Original parent sketches remain unchanged. Our outputs are \textit{black} sketches; \strokecolours{} are used only to trace each reused stroke back to its parent, while unused strokes appear \textcolor{gray}{grey}. Top: five sketches form a turtle. Middle: a fish and a dog form a deer, while an angel and a chair form a swan. Bottom: more results from multiple parent sketches.}
\label{fig:teaser}
\vspace{1em}
}]
\providecommand{\ours}{\textsc{Crossover}}
\providecommand{\bench}{ControlSketch-Cross}
\providecommand{\rvp}{verified pruning}
\providecommand{\gd}{floor}
\providecommand{\pcr}{contrastive steering}
\providecolor{defblue}{RGB}{38,92,180}
\providecolor{phgray}{RGB}{150,150,150}
\providecolor{phfill}{RGB}{246,246,246}
\providecommand{\defv}[1]{\textcolor{defblue}{#1}}
\providecommand{\cmark}{\ensuremath{\surd}}
\providecommand{\xmark}{\ensuremath{\times}}
\providecommand{\up}{\ensuremath{\uparrow}}
\providecommand{\down}{\ensuremath{\downarrow}}
\providecommand{\sig}{\ensuremath{^{*}}}
\providecommand{\note}[1]{\ensuremath{\;\triangleright\;}\text{\footnotesize #1}}
\providecommand{\eg}{\emph{e.g.},~}
\providecommand{\ie}{\emph{i.e.},~}
\providecommand{\etal}{\emph{et al.}}
\providecommand{\vs}{\emph{vs.}~}
\providecommand{\mathbb}[1]{\mathbf{#1}}
\providecommand{\figbox}[2]{\fcolorbox{phgray}{phfill}{\parbox[c][#1][c]{\dimexpr\linewidth-2\fboxsep-2\fboxrule\relax}{\centering\footnotesize\textcolor{phgray}{#2}}}}
\makeatletter
\providecommand{\captionsetup}[1]{}
\providecommand{\captionof}[2]{\def\@captype{#1}\caption{#2}}
\makeatother

\renewcommand{\topfraction}{0.95}\renewcommand{\bottomfraction}{0.8}\renewcommand{\textfraction}{0.05}
\renewcommand{\floatpagefraction}{0.85}\renewcommand{\dbltopfraction}{0.95}\renewcommand{\dblfloatpagefraction}{0.85}
\setcounter{topnumber}{4}\setcounter{bottomnumber}{2}\setcounter{totalnumber}{6}\setcounter{dbltopnumber}{2}
\setlength{\textfloatsep}{8pt plus 2pt minus 2pt}\setlength{\dbltextfloatsep}{8pt plus 2pt minus 2pt}
\setlength{\floatsep}{6pt plus 2pt minus 2pt}\setlength{\dblfloatsep}{6pt plus 2pt minus 2pt}
\setlength{\abovecaptionskip}{4pt}

\makeatletter
\renewcommand\paragraph{\@startsection{paragraph}{4}{\z@}{5pt \@plus 1.5pt \@minus 1pt}{-0.6em}{\normalfont\normalsize\bfseries}}
\makeatother
\ifdefined\tabbandw\else\newlength{\tabbandw}\fi
\makeatletter
\providecommand{\rowband}[2]{\rlap{\smash{\textcolor{mygreen}{\rule[\dimexpr-\dp\@arstrutbox+#2\relax]{\tabbandw}{\dimexpr\ht\@arstrutbox+\dp\@arstrutbox-#1-#2\relax}}}}}
\makeatother
\providecommand{\tabsetup}{\scriptsize\setlength{\tabcolsep}{0pt}\renewcommand{\arraystretch}{1.08}}
\providecommand{\tabhead}[1]{\begin{tabular}[b]{@{}c@{}}#1\end{tabular}}

\providecommand{\bl}[1]{\textcolor{blue}{#1}}
\begin{abstract}
\par\vspace{-1em}
Strokes do not care which object they belong to: bent a little, the strokes of a fish's fin become the antlers of a deer, and a dog's ears become its ears. Can a new object then be built entirely from strokes we already have? We introduce \emph{crossover sketching}: given two or more parent sketches and a target word, we assemble a child using only copies of the parents' strokes, each bent slightly; no stroke is drawn and the parents stay untouched. Score distillation bends strokes well, but cannot tell which strokes belong to the new object, so the result stays cluttered, one parent takes over, and the parents still show through. A person sees all of this at a glance, and so does a vision--language model, so we let one referee the optimisation. \emph{Verified pruning} drops a weak stroke only if the referee still sees the target without it, \emph{contrastive steering} pulls the child towards the target and away from its parents, and a simple floor makes every parent contribute. On ControlSketch and Sketchy, children are recognised 30\% and 43\% more often than without the referee, and were rarely mistaken for a parent in a user study. The method scales to five parents and, qualitatively, to simple scenes, and because every stroke is inherited, children keep their parents' drawing style, offering a way to grow sketch datasets without drawing anything.
\end{abstract}

\begin{figure*}[t]
  \centering
  \includegraphics[width=\textwidth]{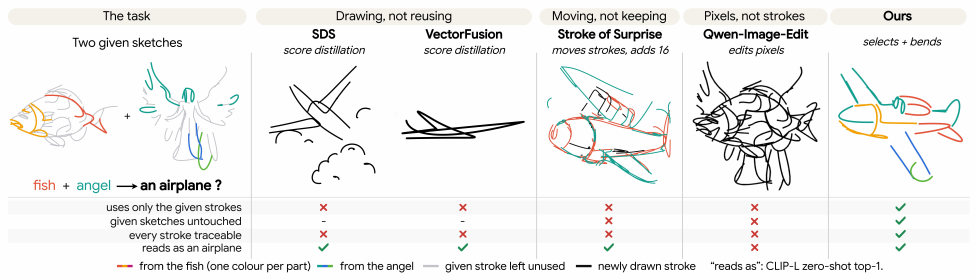}
  \caption{\textbf{Drawing an airplane is easy. Inheriting one is hard.} Can a fish and an angel become an airplane? Crossover demands four things: only inherited strokes, untouched parents, traceable \bl{strokes}, and a recognisable airplane. VectorFusion and \bl{SDS} draw from text without even seeing the parents\bl{,} while SoS~\cite{cheng2026strokeofsurprise} makes an airplane but moves parent strokes and adds 16 new ones (black). Qwen-Image-Edit works on pixels, losing stroke traceability without producing an airplane. Ours inherits strokes from both parents, leaving them unchanged and producing a traceable airplane.}
  \label{fig:challenges}
\end{figure*}
\vspace{-2em}

\providecommand{\bl}[1]{\textcolor{blue}{#1}}
\section{Introduction}
\label{sec:intro}
\bl{Look at a quick sketch of a fish: bend the few strokes of its fin a little, and they become the antlers of a deer; a dog's ears, likewise, become the deer's ears.}
Strokes carry shapes rather than meanings, and generative models already play with such double readings, from images that change identity when flipped \bl{or overlaid}~\cite{geng2024visualanagrams,burgert2024diffusionillusions} to letters bent \rd{to illustrate} the words they spell~\cite{iluz2023wordasimage} and sketches that become something else as strokes are added~\cite{cheng2026strokeofsurprise}.
All of them, however, either draw every reading from scratch or reshape a single given shape.
\bl{We ask a different question: \emph{can a new object be built entirely from strokes that already exist?}}

Given two or more sketches, say \bl{a fish and a dog}, and the name of a new object, \bl{a deer}, we assemble \bl{the deer} only from copies of the given strokes, each allowed to bend slightly, while the given sketches stay untouched (\cref{fig:teaser}).
Borrowing from biology, we call the given sketches \emph{parents}, the result a \emph{child}, and the task \emph{crossover sketching}; unlike in biology, though, a child may have more than two parents.
\bl{Every stroke of a child can thus be traced back to a parent, and it keeps \bl{its parent's drawing style}.}

Score distillation~\cite{poole2023dreamfusion,wang2023sjc}, the engine of text-driven vector sketching~\cite{jain2023vectorfusion,xing2023diffsketcher} \bl{(\cref{fig:challenges})}, bends strokes towards a prompt and is thus a natural starting point.
On its own, however, it leaves three problems open.
First, keeping or dropping a stroke is a yes-or-no choice that receives only weak pixel signals, so strokes that do not belong to \bl{the deer} linger as clutter.
Second, nothing asks every parent to contribute, so one parent often does all the work.
Third, the child is only pulled towards the target, so it may still look like a parent, and \bl{a deer that still reads as a fish} is no new sketch.

A person spots \bl{these} problems at a glance, and \bl{a} vision--language model (VLM)~\cite{liu2023llava,qwen3vl} \bl{can judge what a sketch shows}.
We therefore place a VLM inside the optimisation as a referee.
\emph{Verified pruning} removes the strokes the optimiser values least only if the referee still sees the target without them, and \emph{contrastive steering} turns the referee's verdict into a reward that pulls the strokes towards the target and away from the parents.
A parent-necessity loss with a floor of a few strokes makes every parent contribute.

Our contributions are thus (i) crossover sketching, the task of building new objects only from slightly bent strokes of existing sketches; (ii) referee-guided optimisation, which brings a VLM's judgement into score distillation through verified pruning and contrastive steering\bl{, with a parent-necessity loss so that every parent contributes}; and (iii) an evaluation of recognition, concealment and realism on triplets drawn from ControlSketch~\cite{arar2025swiftsketch} and Sketchy~\cite{sangkloy2016sketchy}.
\bl{Among methods that reuse strokes,} our children are recognised far more often\bl{, and the floor keeps every parent}.
\bl{Because every stroke is inherited, children also stay closest to the sketches their parents came from among all crossover methods, which points to a simple use: growing a sketch dataset with new categories without drawing a single stroke.}
\begin{figure*}[t]
  \centering
  \includegraphics[width=\textwidth]{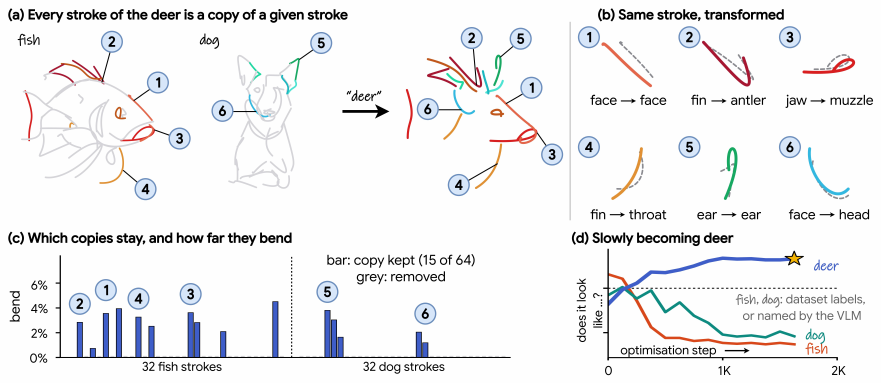}
  \caption{\textbf{Deconstructing a crossover.} How \bl{do} a fish and a dog become a deer without new strokes? (a) \bl{Every deer stroke is a copy of a fish or dog stroke.} (b) The optimisation bends \bl{the copies, creating} new parts for the child, \textit{e.g.,} a fish's fin becomes an antler. (c) \textit{Crossover Sketching} retains only \bl{a} few copied strokes ($\ell_i>0$) and bends \bl{each only slightly} (bar height, \bl{$\|\Delta_i\|$}) for visually appealing child creation. (d) During \bl{optimisation, the referee's} scores shift from fish \bl{and dog} to deer, while the child no longer resembles either parent.}
  \label{fig:hidden}
\end{figure*}
\vspace{-1em}
\section{Related Work}
\label{sec:related}

\noindent\textbf{Sketch \& Vector Generation.}
A sketch can convey an object with only a few strokes, and those few strokes often determine what we recognise~\cite{qu2023sketchxai,alaniz2022primitives,bhunia2022noisetolerant,xu2022sketchsurvey}.
This simplicity makes sketches useful for image retrieval~\cite{sain2023clip,koley2024abstraction,koley2024matchmakers,sangkloy2022thousand}, object detection and scene understanding~\cite{chowdhury2023detection,bhunia2023sketch2saliency,chowdhury2022fscoco,chowdhury2023scenetrilogy,bourouis2024openvocab}, and image or 3D generation~\cite{voynov2023sketchguided,koley2023picture,koley2024itsall,bandyopadhyay2024doodle3d}.
To produce such drawings, early models learned strokes as sequences or continuous representations~\cite{ha2018sketchrnn,das2022sketchode,das2023chirodiff,wang2023sketchknitter,bandyopadhyay2024sketchinr}.
Consequently, differentiable rasterisation~\cite{li2020diffvg} made curves optimisable through their rendered appearance, allowing CLIP~\cite{radford2021clip} and diffusion-based score distillation~\cite{poole2023dreamfusion,wang2023sjc} to guide strokes using image priors~\cite{rombach2022ldm,saharia2022imagen,podell2024sdxl,peebles2023dit,esser2024sd3}.
This opened the way to sketches, scenes, lettering and animations~\cite{frans2022clipdraw,vinker2022clipasso,vinker2023clipascene,chan2022linedrawings,jain2023vectorfusion,xing2023diffsketcher,xing2024svgdreamer,qu2023sketchdreamer,iluz2023wordasimage,gal2024breathing}, followed by improved objectives~\cite{wang2023prolificdreamer,hertz2023dds,katzir2024nfsd,yu2024csd,kim2023csd,koo2024pds,mcallister2024bridge,liang2024luciddreamer,huang2024dreamtime} and direct vector generators~\cite{wu2023iconshop,zhang2024neuralpath,thamizharasan2024vecfusion,rodriguez2025starvector,arar2025swiftsketch,vinker2025sketchagent}.
However, these methods \bl{focus} only on how to draw a new sketch. \bl{Moving away from that, we pose a different question: can existing sketches create a new one with only the strokes they have, more like a crossover, so that the child keeps its parents' strokes but takes the shape of the target class?}

\noindent\textbf{Creative Recombination \& Visual Illusions.}
Treating strokes as reusable parts brings us to creative recombination. Part-aware 3D methods construct shapes from components~\cite{hertz2022spaghetti,koo2023salad,nakayama2023difffacto}, while generative image models blend, separate or combine concepts~\cite{liu2022composable,richardson2024conceptlab,vinker2023inspiration,avrahami2023breakascene,li2024tp2o,ng2024partcraft}.
They show how existing information can create new objects, but do not require every resulting stroke to remain traceable to a fixed source.
Visual illusions take this further, showing how meaning changes when images are flipped~\cite{geng2024visualanagrams}, separated by frequency~\cite{geng2024factorized}, overlaid~\cite{burgert2024diffusionillusions}, or arranged as tilings~\cite{aigerman2024escher}; even letters can take on new visual roles~\cite{iluz2023wordasimage,tanveer2023dsfusion}. Recently, \bl{Stroke of Surprise} \rd{(SoS)}~\cite{cheng2026strokeofsurprise} changes a vector sketch's identity by moving strokes and introducing new ones during optimisation\bl{, so that one drawing reads as both objects}. Our setting, however, begins with \textit{fixed} sketches and no new strokes are allowed: the child must \textit{only} inherit \bl{its parents'} geometry while taking on a new desired identity.

\vspace{-0.8em}
\noindent\textbf{VLMs as Judges \& Guides.}
Relying on optimisation under such a dire constraint creates a tension: a continuous loss can bend strokes and adjust their importance, but cannot reliably judge whether removing one would preserve the object. This leads us towards \bl{VLMs}. While CLIP and SigLIP measure image-text alignment~\cite{radford2021clip,zhai2023siglip}, question-based evaluators~\cite{hu2023tifa,cho2024dsg,lin2024vqascore,ghosh2023geneval,huang2023t2icompbench} and VLMs~\cite{alayrac2022flamingo,li2023blip2,liu2023llava,chen2024internvl,qwen3vl} can probe what an image depicts.
Such judgements have guided image-generation rewards~\cite{xu2023imagereward,kirstain2023pickapic,black2024ddpo,clark2024draft,wallace2024diffusiondpo}, score distillation~\cite{ye2024dreamreward,bai2025vlm3d}, and iterative planning and correction~\cite{rocamonde2024vlmrm,lian2024llmgrounded,feng2023layoutgpt,wu2024sld,yang2024rpg,yang2024idea2img}.
Meanwhile, other methods encourage or suppress concepts~\cite{liu2022composable,chefer2023attendexcite,gandikota2023erasing}, or prune weak network components~\cite{frantar2023sparsegpt,sun2024wanda}.
Yet removing a visible stroke is fundamentally different: it may change the drawing's meaning altogether.
We therefore give the VLM two complementary roles: \emph{judging} whether proposed strokes can safely disappear, and \emph{guiding} optimisation towards the target while suppressing the identities of its sources.

\begin{figure*}[!ht]
  \centering
    \includegraphics[width=\textwidth]{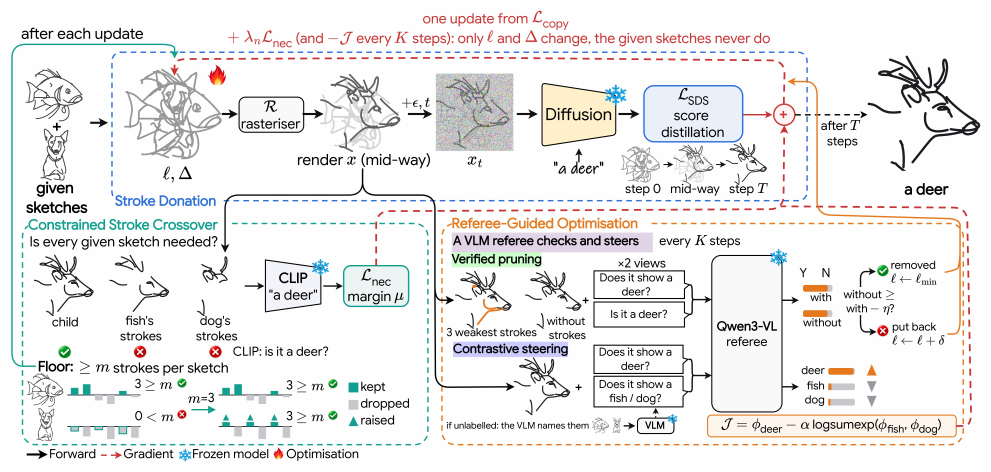}
  \vspace{-1.7em}
  \caption{\textbf{Method overview.} We mix, keep and bend; we never draw. \bl{Parent strokes are copied, leaving the originals untouched, and score distillation} \citep{wang2023sjc, poole2023dreamfusion} \bl{on the rasterised copies} guides which to keep and how to bend them towards a deer\bl{, but SDS alone is not enough}. \emph{Does every parent contribute?} Parent necessity \bl{makes} both fish and dog donate strokes. \emph{Which strokes can safely leave?} Verified pruning removes weak strokes only if a VLM referee still sees the deer. \emph{Does it still resemble its parents?} Contrastive steering adds gradients towards the deer and away from the fish and dog. Together, they shape the optimisation trajectory into a visually plausible child.}
  \label{fig:overview}
\end{figure*}
\providecommand{\figorbox}[3]{\IfFileExists{#1}{\includegraphics[width=\linewidth]{#1}}{\figbox{#2}{#3}}}
\section{Preliminaries}
\label{sec:revisit}
\vspace{-0.4em}
We represent a sketch as a set of strokes $S=\{s_i\}_{i=1}^{n}$, each a cubic B\'ezier curve with four control points, $s_i\in\mathbb{R}^{4\times2}$.
A differentiable rasteriser $\mathcal{R}$~\cite{li2020diffvg} turns strokes into an image, $x=\mathcal{R}(S)$, so that gradients of any image loss reach the control points.
To make such a sketch show a concept, text-to-sketch methods~\cite{jain2023vectorfusion,xing2023diffsketcher} borrow the knowledge of a text-to-image diffusion model~\cite{rombach2022ldm} through score distillation \rd{(SDS)}~\cite{poole2023dreamfusion}.
Noise $\epsilon$ is added to the image\bl{'s latent} at a random level $t$, giving $x_t$, and the diffusion model $\epsilon_\psi$ tries to predict this noise given the text $y$, \eg ``a deer''.
Where its prediction is wrong, the image does not look like a deer, and the error tells every control point where to move:
\vspace{-0.5em}
\begin{equation}
  \nabla_{S}\mathcal{L}_{\mathrm{SDS}}=\mathbb{E}_{t,\epsilon}\Big[w(t)\,\big(\epsilon_\psi(x_t;y,t)-\epsilon\big)\,\frac{\partial x}{\partial S}\Big],
  \label{eq:sds}
\end{equation}
\par\vspace{-0.5em}
\noindent where $w(t)$ weighs the noise levels \rd{\citep{poole2023dreamfusion}}. Score distillation is good at \emph{shaping} strokes \bl{but} a poor judge of which strokes belong to which object.
\section{Proposed Methodology}
\label{sec:method}
\vspace{-0.2em}
\paragraph{Overview.}
Sketch generators draw new strokes~\cite{vinker2022clipasso,xing2023diffsketcher,vinker2025sketchagent} and image editors mix pixels~\cite{meng2022sdedit,brooks2023instructpix2pix,zhang2023controlnet,wu2025qwenimage}, so almost no stroke traces back to a parent.
Finding a deer inside a fish and a dog, in contrast, is a search over strokes that already exist: we copy every parent stroke and learn which copies to keep and how much to bend them, while every parent must contribute to the crossover (\cref{sec:crossover}). A VLM referee then decides which strokes may leave and steers the child away from its parents (\cref{sec:referee}; \cref{fig:overview,fig:hidden}).

\subsection{Constrained Stroke Crossover}
\label{sec:crossover}
Suppose we have a fish and a dog, but want to draw a deer without adding a new stroke. Where do we begin? The strokes are there; we only need to decide which to keep and how much to bend them. Let the given sketches be parents $P_A$ and $P_B$ \bl{(or more)}, representing concepts $a$ and $b$, and let $y$ denote the target, a deer\rd{; with more parents, everything below runs over all \bl{parents, $O$ over all pairs}}.

\noindent\textbf{Crossover.}
We begin by making one copy of every parent stroke $s_i$, leaving the original sketches untouched. Each copy learns two quantities: a keep score $\ell_i$, deciding if it survives, and a small displacement $\Delta_i\in\mathbb{R}^{4\times2}$, adjusting its four control points. The resulting child is therefore
\begin{equation}
    C=\bl{C_A\cup C_B=}\{s_i+\Delta_i:s_i\in P_A\cup P_B,\ \ell_i>0\},
    \label{eq:child}
\end{equation}
where $C_A$ and $C_B$ denote the strokes inherited from each parent. Initially, every stroke is kept without bending, so the child starts as the two sketches overlaid. \bl{It} can only remove or bend strokes, never introduce new ones \bl{(\cref{fig:hidden}c)}.

However, deciding whether to keep a stroke is a discrete choice \bl{that gradients cannot optimise directly}. We therefore render each copy with a soft opacity $\sigma(\ell_i/\tau)$, gradually decreasing the temperature $\tau$ over $T$ steps so that strokes can change freely early on and settle into keep-or-drop decisions later. With this differentiable child $\widetilde C$ \rd{(and $\widetilde C_p$ for the copies from parent $p$)}, we use SDS driven, $\mathcal{L}_{\mathrm{SDS}}$, evaluated on $\bl{\mathcal{R}}(\widetilde C)$ with target $y$, to guide its appearance towards the target, while penalising unnecessary strokes and excessive bending, weighted by $\lambda_\ell$ and $\lambda_e$:

\begin{equation}
\mathcal{L}_{\mathrm{copy}}
=\mathcal{L}_{\mathrm{SDS}}
+\lambda_\ell\sum_{p\in\{A,B\}}\frac{1}{|P_p|}\sum_{s_i\in P_p}\sigma(\ell_i)
+\lambda_e\sum_i\|\Delta_i\|_2^2.
\label{eq:copy}
\end{equation}

\noindent\textbf{Contribution of parents.}
But producing only a deer is one part of it. What if the optimisation \bl{chooses} all of its strokes from the fish, leaving the dog with nothing to contribute at all? The result may resemble the target, but it would not be a crossover. We therefore ask the complete child to resemble the target more strongly than the strokes inherited from any single parent. Using CLIP similarity $\mathrm{sim}_y(X)=\mathrm{sim}(\bl{\mathcal{R}(X),y})$, to the target $y$, a margin $\mu$, and writing $O_{AB}=O(\widetilde C_A,\widetilde C_B)$ for the overlap penalty weighted by $\lambda_o$, we introduce

\begin{equation}
\mathcal{L}_{\mathrm{nec}}
=\sum_{p\in\{A,B\}}[\mu-\mathrm{sim}_y(\widetilde C)+\mathrm{sim}_y(\widetilde C_p)]_+
+\lambda_o O_{AB}\rd{,}
\label{eq:necessity}
\end{equation}

\noindent where $[\,\cdot\,]_+=\max(0,\cdot)$ and $O$ measures the overlap between the parents' blurred ink~\bl{\cite{cheng2026strokeofsurprise}}, discouraging their strokes from simply lying on top of one another. The first term encourages the whole child to represent the target better than either parent's contribution alone. We additionally enforce a floor of $m$ strokes per parent, restoring its $m$ highest-scoring copies if needed, so that every parent \bl{continues} to contribute throughout optimisation.

\bl{This design lets} us select and bend strokes towards a new object without losing their origins. However, two questions remain \bl{unanswered}: First, which strokes can \textit{safely disappear} without \textit{destroying} the target? Second, how do we ensure the child no longer \textit{resembles} its parents? This leads us to referee-guided optimisation in \bl{\cref{sec:referee}}.

\subsection{Referee-Guided Optimisation}
\label{sec:referee}

To answer both questions, we introduce a frozen \bl{VLM} as a referee, following question-based evaluation~\cite{hu2023tifa,lin2024vqascore}. Given a question $q_c$, such as \texttt{Does this line drawing show a deer?}, we measure the referee's confidence through
\begin{equation}
\phi_c(x)
=\log p(\mathrm{Yes}\mid x,q_c)
-\log p(\mathrm{No}\mid x,q_c),
\label{eq:vlm_score}
\end{equation}
where a higher score indicates stronger evidence for concept $c$. We use this judgement in two ways: first, to verify which strokes can be removed, and second, to steer the remaining strokes towards \bl{the target} and away from their parents.

\vspace{0.2em}
\noindent\textbf{Verified Pruning.}
The optimiser already assigns a keep score to every stroke, but a low score does not necessarily mean that the stroke is unimportant. Removing it might simplify the drawing, or destroy what makes the deer recognisable. So, rather than trusting the optimiser alone, we let it propose and the referee decide.

Every $K$ steps, we select $k$ kept strokes with the lowest scores as candidates $\Pi$, without violating the parent floor. Similar to network pruning~\cite{frantar2023sparsegpt,sun2024wanda}, these are the weakest candidates, but their removal must now be verified. The referee compares the current child \bl{$\widetilde C$} with the child without $\Pi$, using a score \bl{$\bar\phi_y$} averaged across question phrasings and small image shifts. The candidates are removed only if the target remains recognisable within a tolerance \bl{$\eta$}:
\begin{equation}
\ell_i\leftarrow
\begin{cases}
\ell_{\min}, & \bl{\bar\phi_y(\rd{\mathcal{R}(}\widetilde C\setminus\Pi\rd{)})\geq\bar\phi_y(\rd{\mathcal{R}(}\widetilde C\rd{)})-\eta},\\
\ell_i+\delta, & \text{otherwise},
\end{cases}
\;\forall i\in\Pi.
\label{eq:verified_pruning}
\end{equation}
Thus, accepted candidates \bl{drop to $\ell_{\min}{<}0$, the lowest keep score,} while rejected ones \bl{gain $\delta$, delaying their next proposal}. We also retain the child \bl{$\widetilde C^\star$} with the highest $\bar\phi_y$, since later optimisation may spoil an earlier good result.

\noindent\textbf{Contrastive Steering.}
However, removing unnecessary strokes only answers our first question. The resulting sketch may now resemble a deer, but what if it still carries the outline of the dog? Pruning alone cannot resolve this, since the remaining strokes must also move towards a new identity.

We therefore give the same referee a second role: not merely judging the target, as in VLM-guided score distillation~\cite{bai2025vlm3d}, but also discouraging the \bl{parents' identities}, following the idea of negative guidance~\cite{gandikota2023erasing,liu2022composable}. For a target $y$ and parent concepts $a$ and $b$ \bl{(for unlabelled parents, named once by the referee)}, we maximise
\begin{equation}
\mathcal{J}
=\phi_y(\bl{\mathcal{R}(\widetilde C)})
-\alpha\log\left(
e^{\phi_a(\bl{\mathcal{R}(\widetilde C)})}+e^{\phi_b(\bl{\mathcal{R}(\widetilde C)})}
\right)\!\rd{.}
\label{eq:contrastive_reward}
\end{equation}
The first term rewards the target, while the \bl{second} penalises resemblance to whichever parent remains most visible \bl{(\cref{fig:hidden}d)}.
\bl{Every $K$ steps, we back-propagate $\mathcal{J}$ through the frozen referee and the rasteriser down to $\ell$ and $\Delta$; as $\mathcal{J}$} and \bl{the} loss operate on different scales, we balance their gradients for each parameter group $\theta\in\{\ell,\Delta\}$:
\begin{equation}
\rd{g_\theta}\leftarrow
\nabla_\theta\mathcal{L}
-\beta\frac{\|\nabla_\theta\mathcal{L}\|_2}
{\|\nabla_\theta\mathcal{J}\|_2}
\nabla_\theta\mathcal{J},
\label{eq:reward_gradient}
\end{equation}
where $\mathcal{L}=\mathcal{L}_{\mathrm{copy}}+\lambda_n\mathcal{L}_{\mathrm{nec}}$ and $\beta$ controls the influence from the referee. Together, verified pruning decides which strokes can safely leave, while contrastive steering guides what remain towards the target \bl{while discouraging} the parents\bl{; the referee itself never changes}.

\providecommand{\bl}[1]{\textcolor{blue}{#1}}
\section{Experimental Analysis}
\label{sec:experiments}

\begin{table*}[!htb]
\centering
\caption{\textbf{Comparison with existing methods.} We evaluate crossover on ControlSketch (top) and Sketchy (bottom). Methods that draw from text or edit pixels (grey) serve only as references, since they do not preserve inherited vector strokes. Our direct competitors instead select or bend existing strokes. \bl{Selection alone fails; ours leads SoS by $31$/$16$ success points. Without parent labels, ours still leads SoS by $20$/$13$ points.} \bl{In Ours (unlabelled), the referee names the parents itself.} Best stroke-reusing result in \textbf{bold}, second \underline{underlined}.}
\tabsetup\renewcommand{\arraystretch}{1.0}
\setlength{\fboxsep}{1.1pt}
\definecolor{grpshade}{gray}{0.90}
\def\g#1{\textcolor{black!72}{#1}}
\def\grp#1{\multicolumn{17}{@{}l@{}}{\rlap{\colorbox{grpshade}{\makebox[\dimexpr\linewidth-2\fboxsep\relax][c]{\textbf{#1}}}}}\\}
\newlength{\fow}\settowidth{\fow}{CLIP-L feature overlap}\setlength{\fow}{0.34\fow}

\setlength{\tabbandw}{\linewidth}
\begin{threeparttable}
\begin{tabular*}{\linewidth}{@{\extracolsep{\fill}}l c ccccccc ccc *{3}{>{\centering\arraybackslash}p{\fow}} cc@{}}
\toprule
 & Task & \multicolumn{7}{c}{Recognition}
 & \multicolumn{3}{c}{Concealment}
 & \multicolumn{3}{c}{\bl{CLIP-L feature overlap}}
 & \multicolumn{2}{c}{CLIP-L by type} \\
\cmidrule(lr){2-2}
\cmidrule(lr){3-9}
\cmidrule(lr){10-12}
\cmidrule(lr){13-15}
\cmidrule(lr){16-17}

Method & \bl{Succ.}\up & CLIP-L\up & SigLIP\up & Sketch\tnote{$\ddagger$}\up
& CLIP-L@5\up & \bl{InternVL}\up & Margin\up & CLIP-S\up
& Parent\down & \bl{Lik.}\down & \bl{Sim.}\down
& KID\down & F1\up & Aesth.\up & Anim.\up & Obj.\up \\
\midrule

\grp{ControlSketch: reference generation (no stroke reuse; not a crossover)}

\multicolumn{17}{l}{\g{\textit{Draw from scratch (target text only; no parent input)}}}\\

\g{CLIPDraw~\cite{frans2022clipdraw}}
& \g{56.0} & \g{72.0} & \g{71.0} & \g{13.3}
& \g{88.0} & \g{1.07} & \g{5.1} & \g{25.7}
& \g{1.0} & \g{$-$2.49} & \g{0.720}
& \g{0.04} & \g{1.7} & \g{3.76} & \g{71.1} & \g{75.0} \\

\g{VectorFusion~\cite{jain2023vectorfusion}}
& \g{66.0} & \g{71.0} & \g{81.0} & \g{52.0}
& \g{93.0} & \g{3.19} & \g{6.8} & \g{28.1}
& \g{2.0} & \g{$-$5.41} & \g{0.763}
& \g{0.02} & \g{23.2} & \g{4.07} & \g{64.5} & \g{91.7} \\

\g{DiffSketcher~\cite{xing2023diffsketcher}}
& \g{64.0} & \g{70.0} & \g{75.0} & \g{39.8}
& \g{89.0} & \g{2.58} & \g{6.8} & \g{27.6}
& \g{4.0} & \g{$-$4.47} & \g{0.743}
& \g{0.03} & \g{22.3} & \g{4.06} & \g{64.5} & \g{87.5} \\

\g{SketchAgent~\cite{vinker2025sketchagent}}
& \g{61.0} & \g{70.0} & \g{81.0} & \g{86.7}
& \g{95.0} & \g{3.26} & \g{7.6} & \g{28.2}
& \g{0.0} & \g{$-$6.02} & \g{0.746}
& \g{0.02} & \g{47.1} & \g{4.42} & \g{71.1} & \g{66.7} \\

\multicolumn{17}{l}{\g{\textit{Edit pixels (raster parent sketches; no vector-stroke preservation)}}}\\

\g{Qwen-Image-Edit~\cite{wu2025qwenimage}}
& \g{75.0} & \g{81.0} & \g{82.0} & \g{61.2}
& \g{89.0} & \g{5.35} & \g{6.3} & \g{24.7}
& \g{19.0} & \g{$-$6.73} & \g{0.730}
& \g{0.08} & \g{1.9} & \g{4.85} & \g{85.5} & \g{66.7} \\

\midrule

\grp{ControlSketch: parent strokes provided}

\multicolumn{17}{l}{\textit{Select strokes, do not bend}}\\

Random selection
& \bl{0.0} & 0.0 & 0.0 & 4.1
& 12.0 & \bl{$-$2.67} & $-$2.4 & 20.8
& 31.0 & \bl{$-$1.51} & 0.777
& \underline{0.03} & 2.3 & 3.76 & 0.0 & 0.0 \\

Greedy CLIP selection
& \bl{0.0} & 5.0 & 2.0 & 6.1
& 29.0 & \bl{$-$2.83} & $-$3.8 & 22.2
& 58.0 & \bl{1.31} & 0.837
& \underline{0.03} & 1.4 & 3.78 & 5.3 & 4.2 \\

VLM selection~\cite{qwen3vl}
& \bl{0.0} & 2.0 & 0.0 & 3.1
& 9.0 & \bl{$-$5.08} & $-$6.3 & 20.0
& 63.0 & \bl{1.55} & 0.850
& \underline{0.03} & 14.7 & 3.89 & 2.6 & 0.0 \\

\multicolumn{17}{l}{\textit{Select and bend strokes}}\\

Stroke of Surprise$^\dagger$~\cite{cheng2026strokeofsurprise}
& \bl{38.0} & \bl{57.0} & 59.0 & 22.4
& \underline{75.0} & \bl{1.74} & 2.0 & 26.4
& \bl{31.0} & \bl{$-$0.32} & 0.806
& 0.04 & 7.8 & 4.13 & \bl{60.5} & 45.8 \\

\rowband{0pt}{0.8pt}\textbf{Ours}
& \bl{\textbf{69.0}} & \textbf{77.0} & \textbf{82.0} & \textbf{46.9}
& \textbf{92.0} & \bl{\textbf{3.12}} & \textbf{6.6} & \textbf{28.3}
& \underline{6.0} & \bl{\textbf{$-$3.68}} & \textbf{0.775}
& \textbf{0.02} & \textbf{31.6} & \textbf{4.22} & \textbf{78.9} & \underline{70.8} \\
\rowband{0.8pt}{0pt}\bl{Ours (unlabelled)}
& \bl{\underline{58.0}} & \bl{\underline{75.0}} & \bl{\underline{75.0}} & \bl{\underline{42.9}}
& \bl{\textbf{92.0}} & \bl{\underline{2.87}} & \bl{\underline{6.0}} & \bl{\underline{28.0}}
& \bl{\textbf{3.0}} & \bl{\underline{$-$3.26}} & \bl{\underline{0.776}}
& \bl{\textbf{0.02}} & \bl{\underline{24.1}} & \bl{\underline{4.20}} & \bl{\underline{75.0}} & \bl{\textbf{75.0}} \\

\midrule

\grp{Sketchy: reference generation (no stroke reuse; not a crossover)}

\multicolumn{17}{l}{\g{\textit{Draw from scratch (target text only; no parent input)}}}\\

\g{CLIPDraw~\cite{frans2022clipdraw}}
& \g{57.0} & \g{72.0} & \g{75.0} & \g{13.3}
& \g{88.0} & \g{1.07} & \g{5.2} & \g{25.7}
& \g{1.0} & \g{$-$2.85} & \g{0.732}
& \g{0.04} & \g{1.7} & \g{3.76} & \g{71.1} & \g{75.0} \\

\g{VectorFusion~\cite{jain2023vectorfusion}}
& \g{66.0} & \g{71.0} & \g{81.0} & \g{52.0}
& \g{93.0} & \g{3.19} & \g{7.0} & \g{28.1}
& \g{2.0} & \g{$-$6.37} & \g{0.768}
& \g{0.02} & \g{24.5} & \g{4.07} & \g{64.5} & \g{91.7} \\

\g{DiffSketcher~\cite{xing2023diffsketcher}}
& \g{64.0} & \g{70.0} & \g{76.0} & \g{39.8}
& \g{90.0} & \g{2.58} & \g{7.0} & \g{27.6}
& \g{4.0} & \g{$-$5.27} & \g{0.755}
& \g{0.03} & \g{19.9} & \g{4.06} & \g{64.5} & \g{87.5} \\

\g{SketchAgent~\cite{vinker2025sketchagent}}
& \g{67.0} & \g{73.0} & \g{81.0} & \g{86.7}
& \g{96.0} & \g{3.26} & \g{7.7} & \g{28.2}
& \g{0.0} & \g{$-$7.08} & \g{0.758}
& \g{0.02} & \g{47.0} & \g{4.42} & \g{71.1} & \g{79.2} \\

\multicolumn{17}{l}{\g{\textit{Edit pixels (raster parent sketches; no vector-stroke preservation)}}}\\

\g{Qwen-Image-Edit~\cite{wu2025qwenimage}}
& \g{73.0} & \g{77.0} & \g{77.0} & \g{56.1}
& \g{87.0} & \g{4.95} & \g{6.3} & \g{24.6}
& \g{16.0} & \g{$-$7.41} & \g{0.726}
& \g{0.07} & \g{3.8} & \g{4.80} & \g{85.5} & \g{50.0} \\

\midrule

\grp{Sketchy: parent strokes provided}

\multicolumn{17}{l}{\textit{Select strokes, do not bend}}\\

Random selection
& \bl{0.0} & 1.0 & 2.0 & 3.1
& 14.0 & \bl{$-$2.92} & $-$1.4 & 21.0
& 14.0 & \bl{$-$1.72} & 0.807
& \underline{0.02} & 13.6 & 3.97 & 1.3 & 0.0 \\

Greedy CLIP selection
& \bl{2.0} & 7.0 & 5.0 & 3.1
& 29.0 & \bl{$-$2.22} & $-$3.4 & 21.9
& 42.0 & \bl{0.35} & 0.843
& \underline{0.02} & 15.8 & 3.99 & 7.9 & 4.2 \\

VLM selection~\cite{qwen3vl}
& \bl{0.0} & 2.0 & 0.0 & 2.0
& 13.0 & \bl{$-$5.04} & $-$7.1 & 19.5
& 63.0 & \bl{1.93} & 0.881
& \underline{0.02} & 28.0 & 4.04 & 2.6 & 0.0 \\

\multicolumn{17}{l}{\textit{Select and bend strokes}}\\

Stroke of Surprise\bl{$^\dagger$}~\cite{cheng2026strokeofsurprise}
& \bl{44.0} & \underline{61.0} & 66.0 & 23.5
& \underline{80.0} & \bl{1.63} & 2.7 & 26.7
& 28.0 & \bl{$-$1.21} & \underline{0.791}
& 0.03 & 16.7 & 4.08 & 68.4 & \underline{37.5} \\

\rowband{0pt}{0.8pt}\textbf{Ours}
& \bl{\textbf{60.0}} & \textbf{67.0} & \textbf{77.0} & \underline{35.7}
& 77.0 & \bl{\underline{2.38}} & \underline{6.0} & \underline{27.5}
& \underline{4.0} & \bl{\textbf{$-$4.24}} & \textbf{0.789}
& \textbf{0.01} & \textbf{37.2} & \underline{4.32} & \underline{75.0} & \textbf{41.7} \\
\rowband{0.8pt}{0pt}\bl{Ours (unlabelled)}
& \bl{\underline{57.0}} & \bl{\textbf{67.0}} & \bl{\underline{71.0}} & \bl{\textbf{37.8}}
& \bl{\textbf{81.0}} & \bl{\textbf{2.54}} & \bl{\textbf{6.3}} & \bl{\textbf{27.6}}
& \bl{\textbf{2.0}} & \bl{\underline{$-$4.22}} & \bl{0.792}
& \bl{\underline{0.02}} & \bl{\underline{34.3}} & \bl{\textbf{4.33}} & \bl{\textbf{76.3}} & \bl{\underline{37.5}} \\

\bottomrule
\end{tabular*}
\begin{tablenotes}[flushleft]\scriptsize
\item[] \bl{$^\dagger$Starts from all strokes of both parents (supp.).}\quad $^\ddagger$Over the 98 triplets whose target has a QuickDraw class (all but deer, not included in QuickDraw).
\end{tablenotes}
\end{threeparttable}
\vspace{-0.5em}
\label{tab:main}
\vspace{-0.3em}
\end{table*}
\vspace{-0.3em}
\noindent\textbf{Evaluation Protocol.}
\bl{To test whether} strokes from unrelated sketches can form a recognisable new object, we pair sketches of two different classes from ControlSketch~\cite{arar2025swiftsketch} or Sketchy~\cite{sangkloy2016sketchy} with a target from 30 classes, distinct from both parents. We evaluate 100 such triplets per dataset. \bl{A child is a \emph{success} (Succ.) if} both CLIP-L~\cite{radford2021clip} and SigLIP~\cite{zhai2023siglip} \bl{rank} the target \bl{first among the target and parent classes}, while \bl{InternVL3-38B~\cite{zhu2025internvl3}} does not recognise either parent \bl{(yes/no log-odds below 0; Qwen3-VL-32B~\cite{qwen3vl} in the supp.). InternVL and Lik.\ give these log-odds for the target and the closer parent, Parent counts children CLIP-L names as a parent, Sim.\ is CLIP-L similarity to the closer parent, and Margin is the target--parent text gap ($\times$100). Sketch uses a QuickDraw\rd{~\cite{ha2018sketchrnn}} classifier, \mbox{CLIP-L@5} checks CLIP-L's top five, and KID and F1 compare the children with dataset sketches; \cref{tab:dist} reports KID ($\times10^3$) for its own 15-class study instead (all metrics in the supp.).} Finally, since almost no existing method directly addresses this task, we compare four baseline families (\cref{tab:main}): drawing from scratch~\cite{frans2022clipdraw,jain2023vectorfusion,xing2023diffsketcher,vinker2025sketchagent}, editing pixels~\bl{\cite{wu2025qwenimage}}, selecting existing strokes without bending (random, CLIP, Qwen3-VL), and selecting and bending strokes~\cite{cheng2026strokeofsurprise}\bl{, adapted to start from all parent strokes}.

\vspace{-0.2em}
\paragraph{Implementation Details.}
We use frozen Stable Diffusion~1.5~\cite{rombach2022ldm} for score distillation, CLIP \bl{ViT-B/32}~\cite{radford2021clip} for parent necessity, and Qwen3-VL-32B~\cite{qwen3vl} as the referee\bl{; in Ours (unlabelled), it names the parents itself}. All models remain frozen, with only stroke scoring and bends optimised throughout. Each child undergoes \bl{$T{=}2000$} optimisation steps, with $K{=}125$, $k{=}3$, \bl{$\eta{=}0.25$}, $m{=}3$, $\alpha{=}1$, and $\beta{=}1$\rd{; remaining hyperparameters are in the supp}.

\begin{table}[!htb]
\centering
\caption{\textbf{Distributional analysis.} A classifier trained only on \bl{dataset} sketches is tested on 20 children per class (15 classes per dataset, other-class parents). Prec., Rec., F1: macro; Conf.: probability of the target; KID ($\times10^3$): distance to held-out \bl{dataset} sketches. \bl{Unseen: F1 of a class learned only from its 20 children (\bl{Dataset}: 20 sketches).} Best method in \textbf{bold}, second \underline{underlined}.}
\tabsetup\renewcommand{\arraystretch}{1.03}
\setlength{\tabcolsep}{0.9pt}
\setlength{\tabbandw}{\linewidth}
\begin{tabular*}{\linewidth}{@{\extracolsep{\fill}}l cccccc cccccc@{}}
\toprule
 & \multicolumn{6}{c}{ControlSketch} & \multicolumn{6}{c}{Sketchy} \\
\cmidrule(lr){2-7}\cmidrule(lr){8-13}
Method & \tabhead{Prec.\\\up} & \tabhead{Rec.\\\up} & \tabhead{F1\\\up} & \tabhead{Conf.\\\up} & \tabhead{KID\\\down} & \bl{\tabhead{Unseen\\\up}} & \tabhead{Prec.\\\up} & \tabhead{Rec.\\\up} & \tabhead{F1\\\up} & \tabhead{Conf.\\\up} & \tabhead{KID\\\down} & \bl{\tabhead{Unseen\\\up}} \\
\midrule
\bl{Dataset} & 98.8 & 98.7 & 98.7 & 93.1 & 0.0 & \bl{97.7} & 90.2 & 89.6 & 89.6 & 63.0 & 0.1 & \bl{89.6} \\
Random sel. & 0.5 & 6.0 & 0.9 & 6.2 & 51.3 & \bl{1.0} & 6.1 & 7.3 & 4.1 & 6.9 & 25.6 & \bl{8.9} \\
Greedy CLIP & 5.3 & 8.0 & 5.0 & 9.1 & 24.4 & \bl{13.0} & 23.5 & 14.3 & 13.4 & 9.8 & 13.0 & \bl{32.1} \\
VLM select & 1.0 & 3.3 & 1.3 & 3.9 & 13.8 & \bl{8.3} & 7.9 & 7.3 & 6.2 & 7.1 & 9.0 & \bl{23.1} \\
SoS & 63.5 & 60.0 & 59.8 & 44.8 & 14.6 & \bl{84.7} & \underline{67.9} & 57.0 & 57.0 & 33.1 & 17.3 & \bl{57.6} \\
\rowband{0pt}{0.8pt}\textbf{Ours} & \underline{90.7} & \underline{84.3} & \underline{85.7} & \underline{69.9} & \textbf{10.6} & \bl{\textbf{88.1}} & \textbf{81.7} & \underline{69.3} & \underline{70.5} & \textbf{46.3} & \textbf{7.5} & \bl{\textbf{78.5}} \\
\rowband{0.8pt}{0pt}\bl{Ours (unl.)} & \bl{\textbf{92.9}} & \bl{\textbf{88.0}} & \bl{\textbf{88.5}} & \bl{\textbf{72.2}} & \bl{\underline{11.7}} & \bl{\underline{87.1}} & \bl{\textbf{81.7}} & \bl{\textbf{71.0}} & \bl{\textbf{72.4}} & \bl{\underline{45.5}} & \bl{\underline{8.1}} & \bl{\underline{76.1}} \\
\bottomrule
\end{tabular*}
\label{tab:dist}
\par\vspace{-1em}
\end{table}
\begin{figure}[!htb]
  \centering
  \includegraphics[width=\linewidth]{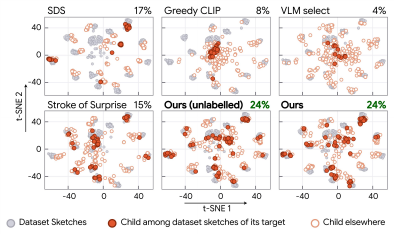}
  \par\vspace{-0.3em}
\caption{\textbf{\bl{Which children live among their target's sketches?}} One t-SNE~\cite{vandermaaten2008tsne} of ControlSketch sketches (grey) and every method's \bl{outputs}. Filled points land among \bl{dataset} sketches of their target, hollow ones elsewhere; the number gives their share.}
  \label{fig:dist}
  \par\vspace{-1em}
\end{figure}
\begin{figure*}[!htb]
  \centering
  \includegraphics[width=\textwidth]{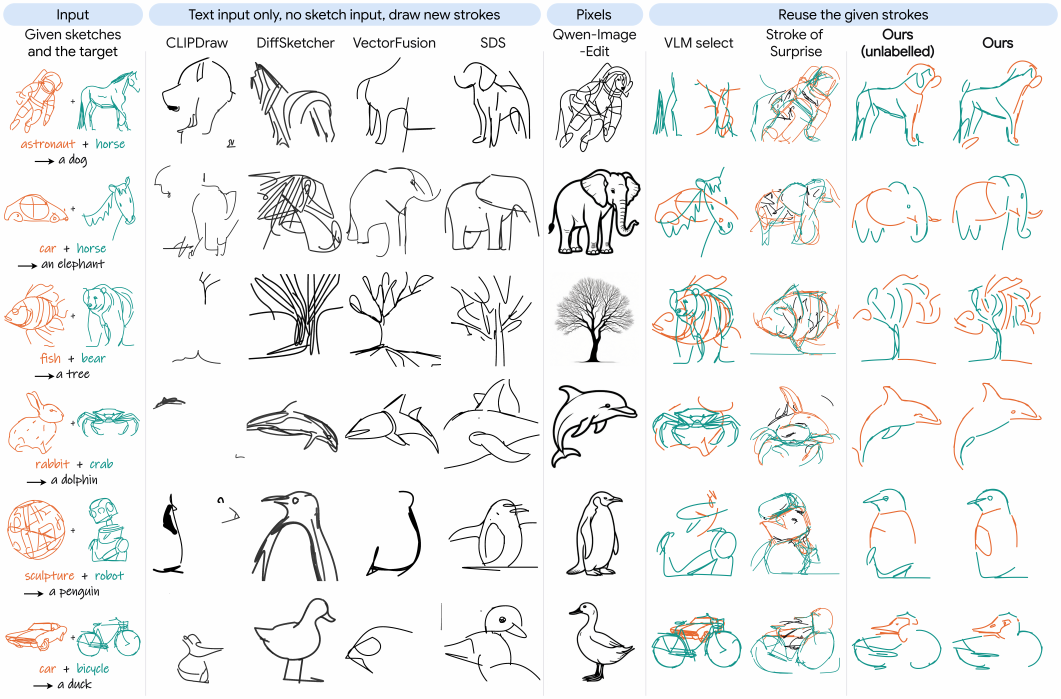}
\caption{\textbf{Qualitative comparison.} Each row shows the same parent sketches and target, but the methods approach generation differently. Among methods reusing parent strokes, VLM selection struggles to form targets, while SoS~\citep{cheng2026strokeofsurprise} moves strokes but also introduces new ones (black), often leaving cluttered results. Ours instead selects and slightly bends inherited strokes to form clearer, visually recognisable children, with \strokecolours{} tracing every retained stroke to its parent. \bl{Ours (unlabelled) does the same without the parents' names.}}
  \label{fig:qual}
\end{figure*}
\vspace{-0.3em}
\paragraph{Comparison with existing methods.} 
Creating a recognisable target is only part of the task; the strokes must also come from the given parents. \cref{tab:main} shows that drawing from text or editing pixels may reach the target without using the original vector strokes. Selecting existing strokes avoids drawing new ones, but without bending, the target rarely emerges. SoS~\cite{cheng2026strokeofsurprise} can move existing strokes, yet also introduces new ones. Ours improves success over SoS by $\bl{31}$ and $\bl{16}$ \bl{points} on ControlSketch and Sketchy\bl{, and by $20$ and $13$ even unlabelled; SoS stays ahead only on Sketchy CLIP-L@5 ($80$ vs $77$)}. \cref{fig:qual} illustrates this visually: selection leaves the parents recognisable \bl{and} SoS~\citep{cheng2026strokeofsurprise} adds new strokes, whereas ours\bl{, labelled or not,} forms the target solely from bent parent strokes.

\vspace{-0.3em}
\paragraph{Distributional Analysis.}
Since every stroke is a copy, a child should keep the drawing style of the dataset its parents came from. A \bl{linear CLIP-L} classifier \bl{(details in the supp.)} trained only on \bl{dataset} sketches recognises our children best among crossovers, with the lowest KID overall (\cref{tab:dist}), and the best coverage among \bl{dataset} sketches of their target (\cref{fig:dist}). In other words, copied strokes carry their dataset's style and distribution with them, so crossovers can even add new categories to a dataset\bl{: a class learned only from our 20 children reaches $88.1$ and $78.5$ F1 (Unseen)}.

\begin{table}[t]
\centering
\caption{\textbf{User study.} \bl{Forty} participants labelled each child (six labels or unrecognisable, Unrec.), rated confidence, picked a favourite (Pref.), and judged if it looked human-drawn (Drawn). Ours leads in recognition, and is most often judged as human-drawn. Best in \textbf{bold}, second \underline{underlined}.}
\tabsetup
\begin{tabularx}{\linewidth}{@{}l *{7}{>{\centering\arraybackslash}X}@{}}
\toprule
 & \multicolumn{3}{c}{Recognition (\%)} & \multicolumn{2}{c}{Confidence} & \multicolumn{2}{c}{Quality (\%)} \\
\cmidrule(lr){2-4}\cmidrule(lr){5-6}\cmidrule(lr){7-8}
Method & Target\up & Parent\down & Unrec.\down & Mean\up & Sure\up & Pref.\up & Drawn\up \\
\midrule
VLM select~\cite{qwen3vl} & 0.0 & \bl{55.0} & \bl{45.0} & \bl{\underline{2.35}} & 0.0 & 0.0 & \bl{\underline{30.0}} \\
SoS~\cite{cheng2026strokeofsurprise} & \bl{\underline{57.5}} & \underline{25.0} & \bl{\underline{17.5}} & 2.25 & \underline{25.0} & \bl{\underline{12.5}} & \bl{22.5} \\
\rowcolor{mygreen}
\textbf{Ours} & \bl{\textbf{97.5}} & \bl{\textbf{2.5}} & \textbf{0.0} & \bl{\textbf{2.90}} & \bl{\textbf{90.0}} & \bl{\textbf{87.5}} & \bl{\textbf{67.5}} \\
\bottomrule
\end{tabularx}
\label{tab:user}
\par\vspace{-1em}
\end{table}

\vspace{-0.55em}
\paragraph{User Study.}
Can people recognise a new object assembled entirely from the strokes of others? In our blind user study (\cref{tab:user}), participants identified the intended target in $\bl{97.5}\%$ of judgements for ours, compared with $\bl{57.5}\%$ for SoS~\citep{cheng2026strokeofsurprise} and $0\%$ for VLM selection. \bl{Only $2.5\%$} of our children were mistaken for a parent, and recognition confidence was highest. Participants also preferred ours in $\bl{87.5}\%$ of comparisons and judged $\bl{67.5}\%$ as human-drawn.

\begin{table}[t]
\centering
\caption{\textbf{Component ablation on ControlSketch.} From base crossover, \bl{each referee-guided addition improves} success, unlike unverified pruning; ablating the full method reverses these gains. \bl{Missing: a parent keeps $<$3 strokes.}}
\tabsetup\setlength{\tabcolsep}{1.1pt}
\begin{tabular}{@{}l*{6}{c}@{}}
\toprule
Configuration & \bl{Succ.}\up & CLIP-L\up & SigLIP\up & \bl{InternVL}\up & Parent\down & Missing\down \\
\midrule
Base crossover & \bl{53.0} & 64.0 & 72.0 & \bl{2.28} & 6.0 & 19.0 \\
$+$ floor, unverified pruning & \bl{48.0} & 66.0 & 71.0 & \bl{2.06} & 6.0 & \textbf{0.0} \\
$+$ verified pruning & \bl{55.0} & 67.0 & 77.0 & \bl{2.72} & \bl{\underline{5.0}} & \textbf{0.0} \\
$+$ target reward ($\alpha{=}0$) & \bl{59.0} & 68.0 & 80.0 & \bl{2.86} & 7.0 & \textbf{0.0} \\
\rowcolor{mygreen}
$+$ contrastive, \textbf{ours} & \bl{\textbf{69.0}} & \textbf{77.0} & \textbf{82.0} & \bl{\underline{3.12}} & 6.0 & \textbf{0.0} \\
\midrule
Verified pruning, no floor & \bl{58.0} & 69.0 & 80.0 & \bl{2.71} & 7.0 & \bl{\underline{18.0}} \\
Ours, no necessity loss & \bl{\underline{61.0}} & \bl{\underline{76.0}} & \bl{\underline{81.0}} & \bl{\textbf{3.13}} & \textbf{2.0} & \textbf{0.0} \\
\bl{Ours, rigid strokes} & \bl{23.0} & \bl{33.0} & \bl{37.0} & \bl{0.28} & \bl{20.0} & \bl{\textbf{0.0}} \\
Ours, no bending & 2.0 & 7.0 & 5.0 & \bl{$-$1.91} & 27.0 & \textbf{0.0} \\
\bottomrule
\end{tabular}
\label{tab:ablation}
\par\vspace{-1em}
\end{table}

\begin{figure}[!htb]
  \centering
  \includegraphics[width=\linewidth]{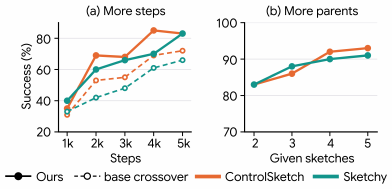}
  \caption{\textbf{More steps, more parents.} (a) Longer optimisation improves success (2 fixed parents), and ours (solid) consistently outperforms \bl{base crossover} (dashed), achieving comparable results in fewer steps. (b) More parents offer additional strokes (5k fixed steps), improving success on both ControlSketch and Sketchy. However, \bl{most} gains eventually saturate.}
\label{fig:stepsparent}
\end{figure}

\begin{figure}[!htb]
  \centering
  \includegraphics[width=\linewidth]{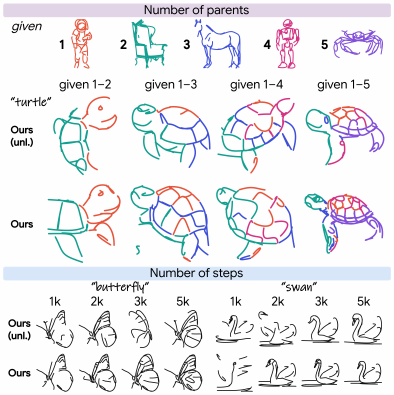}
\caption{\textbf{More parents, more steps.} Adding parents enriches the turtle through inherited strokes (top; colours mark origins), while longer optimisation makes the butterfly and swan cleaner and more complete (bottom)\bl{, also without the parents' names (unl.)}.}
  \label{fig:budget}
  \par\vspace{-0.5em}
\end{figure}
\vspace{-0.3em}
\paragraph{Ablative Studies.}
\cref{tab:ablation} follows the method from crossover to the full implementation. \bl{Base crossover (\cref{eq:copy,eq:necessity}; no floor, no referee) reaches $\bl{53}\%$ success on ControlSketch and $\bl{42}\%$ on Sketchy \bl{(\cref{fig:stepsparent}a)}.} Initial optimisation bends strokes towards the target, but leaves unnecessary strokes and sometimes loses a parent's contribution. \bl{The floor protects} both parents, yet pruning without a referee \bl{even lowers success}. Verified pruning helps remove unwanted strokes without destroying the target, while target reward and contrastive steering strengthen the child and keep parent resemblance low. \bl{Conversely,} without the floor, parent contributions weaken; without the necessity loss, success drops; \bl{rigid strokes, only moved, rotated and scaled, reach just $23\%$}; and without bending, crossover almost collapses. More steps and more parents help (\cref{fig:stepsparent})\bl{, but plateau around 4k steps on ControlSketch and at four parents on Sketchy}. \cref{fig:budget} \bl{shows both phenomena. The supplementary shows rough-to-detailed children, cross-dataset parents and many children per target.}
\begin{figure}[t]
  \centering
  \includegraphics[width=\linewidth]{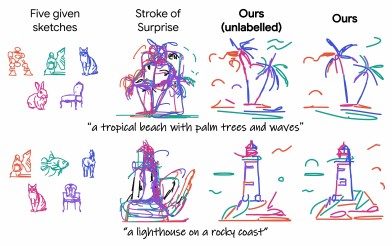}
\caption{\textbf{From objects to scenes.} With five unrelated parent sketches and a target caption, we push crossover further by creating an entire scene. SoS~\citep{cheng2026strokeofsurprise} adds strokes (black) yet struggles to form recognisable scenes\bl{, whereas} ours\bl{, labelled or not,} uses parents' strokes effectively and arranges them into a visually recognisable coherent scene.}
  \label{fig:scene}
  \par\vspace{-0.5em}
\end{figure}
\paragraph{Scene Construction.}
\bl{We also} extend crossover from single objects to \bl{an entire} scene. \bl{We use} five parent sketches, \bl{a target caption} and 5k steps\bl{, and compare against} SoS~\citep{cheng2026strokeofsurprise}\bl{, which adds new strokes}. As shown in \cref{fig:scene}, both of our methods produce more recognisable scenes, while \bl{building} each object \bl{only} from parent strokes.

\section{Conclusion}
\noindent\textbf{Limitations \& Future Work.}
Crossover sketching faces two primary limitations. First, each child requires iterative test-time optimisation~\cite{poole2023dreamfusion}, making generation computationally expensive and slow. For interactive sketching, faster stroke optimisation could offer a way forward. Second, the outcome depends strongly on the geometry offered by the parents. Since we select parents randomly, unsuitable strokes may require considerably longer optimisation or may not even converge to a recognisable target. Thus, parents with more suitable geometry can accelerate optimisation and improve generation quality.

\noindent \textbf{Conclusion.} In this study, we approached sketch generation from a different perspective. Much like Lego, where individual building blocks unite to form something new. A sketch can be seen as a collection of building blocks, where each block is a stroke inherited from another. Referee-guided optimisation allows these strokes to be evaluated during creation and provides additional gradients, making it more informed than simply optimising towards the target. We also show that our method achieves substantially better distributional coverage compared to existing methods. We believe this opens a new avenue for the sketch community: looking beyond the sketch generation and considering the strokes themselves as building blocks that can be inherited, rearranged, and given entirely new meanings.

\vspace{0.2em}

\section*{Acknowledgements}
This research was funded by the Arts and Humanities Research Council (AHRC) as part of the CoSTAR National Lab (grant AH/Y001060/1). We sincerely thank the CoSTAR National Lab for the support and resources provided to complete this research work.

\newpage

\clearpage
\setcounter{page}{1}
\maketitlesupplementary
\providecolor{mygreen}{RGB}{211,235,197}
\renewcommand{\thetable}{S\arabic{table}}
\renewcommand{\thefigure}{S\arabic{figure}}
\DeclareRobustCommand{\texttt}[1]{{\ttfamily\spaceskip=0.5em plus 0.3em minus 0.1em\xspaceskip=\spaceskip #1}}
\renewcommand{\topfraction}{0.9}\renewcommand{\dbltopfraction}{0.92}\renewcommand{\textfraction}{0.08}
\renewcommand{\floatpagefraction}{0.5}\renewcommand{\dblfloatpagefraction}{0.5}
\setcounter{dbltopnumber}{1}
\makeatletter\setlength{\@fptop}{0pt}\setlength{\@dblfptop}{0pt}
\newcommand{\suppnewpage}{\par\ifdim\pagegoal=\maxdimen\else\if@firstcolumn\newpage\null\newpage\else\newpage\fi\fi}
\makeatother
\providecommand{\g}[1]{\textcolor{black!55}{#1}}

\noindent Can a child be recognised without drawing a stroke, and how far can such a crossover go? The main paper answers these questions; here we give the details behind the results and examine the boundaries of the method. We first describe the evaluation triplets, optimisation, metrics and baselines (\cref{sec:supp_bench,sec:supp_impl,sec:supp_eval,sec:supp_baselines}). We then study the unlabelled referee, unseen classes, drawing style and parent geometry (\cref{sec:supp_unlabelled,sec:supp_unseen,sec:supp_style,sec:supp_further}). Finally, we describe the user study (\cref{sec:supp_user}) and show more crossovers, including whole scenes assembled from three datasets (\cref{sec:supp_more}).

\section{Evaluation Triplets}
\label{sec:supp_bench}
Can unrelated sketches donate strokes to a recognisable child? To test this without choosing favourable parents by hand, we construct \emph{triplets}: two sketches from different classes and a target distinct from both.

On ControlSketch~\cite{arar2025swiftsketch}, we draw parents uniformly from its 15 training classes, each represented by 32 cubic B\'ezier strokes. Our 30 targets are airplane, bird, boat, butterfly, car, cat, crab, deer, dog, dolphin, duck, elephant, fish, frog, giraffe, guitar, horse, house, mouse, octopus, owl, penguin, rabbit, snail, swan, teapot, tree, turtle, umbrella and whale. We prompt animal targets in side view (e.g., \texttt{a snail, side view}) and other objects by name (e.g., \texttt{a teapot}). From a pool of 1{,}000 triplets, with 23--42 examples per target, we randomly choose 100 for evaluation.

But how can we compare this with Sketchy~\cite{sangkloy2016sketchy} without changing the task itself? We keep the same 100 triplets and targets, replacing only the parents with Sketchy drawings. Ten of the 15 parent classes have direct matches. For the remaining five, we fix the replacements: bat for angel, armor for astronaut, teddy bear for robot, windmill for sculpture and wheelchair for woman. Thus, the targets remain identical across datasets, while the inherited strokes change. Since Sketchy does not provide cubic curves, we fit each stroke segment with one cubic B\'ezier curve so that both datasets use the same representation.

We leave all parents upright and centred, as in the original datasets. The 100 evaluation triplets per dataset, the 20 user-study triplets and the 30 multi-parent samples use fixed random seeds. We release these lists so that comparisons can begin with exactly the same parents and targets.

\section{Implementation Details}
\label{sec:supp_impl}
The main paper introduces the settings that decide when a stroke stays or leaves: $T{=}2{,}000$ optimisation steps, a referee check every $K{=}125$ steps, $k{=}3$ candidates, tolerance $\eta{=}0.25$, a floor $m{=}3$ and reward weights $\alpha{=}\beta{=}1$. The remaining settings are in \cref{tab:supp_hparams}; here we explain what happens to a stroke during a run.
\begin{table}[t]
\centering
\caption{\textbf{Hyper-parameters} used in all experiments; symbols as in the paper.}
\label{tab:supp_hparams}
\tabsetup
\setlength{\tabbandw}{\linewidth}
\begin{tabularx}{\linewidth}{@{}l@{\hspace{8pt}}>{\raggedright\arraybackslash}X@{}}
\toprule
Setting & Value \\
\midrule
Diffusion prior & Stable Diffusion 1.5, guidance 100, $t\sim\mathcal{U}[0.05,0.95]$ \\
Renders & child $512^2$; single-parent renders $224^2$; referee $448^2$ \\
Optimiser & Adam; bends lr 0.2, keep scores lr 0.1 \\
Keep scores & initialised to 3, bounded to $[\ell_{\min},3]$ with $\ell_{\min}{=}{-3}$ \\
Opacity & $\sigma\big((\ell_i+n_t\xi)/\tau\big)$, logistic $\xi$; $\tau=\max(0.2,1-t/T)$, $n_t=\max(0,1-2t/T)$ \\
Loss weights & $\lambda_n{=}10$ ($\mu{=}0.03$), $\lambda_o{=}5$, $\lambda_\ell{=}0.3$, $\lambda_e{=}50$; canvas term $\lambda_{\mathrm{box}}{=}10$ \\
Keep-penalty ramp & $r_t=\min(1,\max(0,2t/T-1))$ \\
Verified pruning & every $K$ steps from $0.3T$; $k{=}3$; $\eta{=}0.25$; $\delta{=}1$; 2 phrasings $\times$ 2 views \\
Floor & $m{=}3$ strokes per parent ($m{=}2$ for three or more parents) \\
Contrastive steering & every $K$ steps; $\alpha{=}1$; $\beta{=}1$ (reward gradient rescaled to the loss gradient) \\
Referee checks & $K{=}125$ for $T{=}2{,}000$; $K=T/40$ for $T\geq3{,}000$ \\
Referee & Qwen3-VL-32B-Instruct, bf16 \\
\bottomrule
\end{tabularx}
\end{table}

\paragraph{From parents to a child.}
Suppose the fish and dog are placed together, before anything resembles a deer. We copy each stroke into its original position on a $512^2$ canvas, with keep score 3 and no bend (\cref{eq:child}). The given sketches never change; only their copies' keep scores and bends are optimised with Adam through a differentiable PyTorch rasteriser.

A stroke must be allowed to leave, but forcing that decision too early could discard a useful antler or ear. We therefore render it with soft opacity $\sigma\big((\ell_i+n_t\xi)/\tau\big)$, where $\sigma$ is the sigmoid, $\ell_i$ the copy's keep score, $\tau$ the temperature at step $t$ of $T$, $\xi$ logistic noise and $n_t$ its scale. At first, high temperature and noise let copies explore keep-or-drop decisions. Both decay as $\tau=\max(0.2,1-t/T)$ and $n_t=\max(0,1-2t/T)$, letting decisions settle as the child takes shape. Likewise, the keep penalty in \cref{eq:copy} begins only in the second half of the run: its weight $\lambda_\ell$ is scaled by the ramp $r_t=\min(1,\max(0,2t/T-1))$, while a canvas term with weight $\lambda_{\mathrm{box}}$ discourages strokes from leaving the frame.

\paragraph{The three frozen models.}
Three frozen models provide different signals, without learning any new model weights. Stable Diffusion~1.5~\cite{rombach2022ldm} guides the child through score distillation, with guidance 100 and noise levels in $[0.05,0.95]$. CLIP ViT-B/32~\cite{radford2021clip} measures parent necessity from $224^2$ renders of the child and each parent's copied strokes. Finally, the Qwen3-VL-32B~\cite{qwen3vl} referee, run in bf16, judges a $448^2$ rendering. Rather than trusting one phrasing or view, we ask each yes/no question in two forms on two slightly shifted images; verified pruning uses their mean $\bar\phi_y$ (\cref{eq:verified_pruning}).

\paragraph{Referee schedule.}
A low keep score early in optimisation does not mean a stroke is useless. We therefore begin verified pruning after $30\%$ of the run, when the child has found a rough shape. At each check, the $k$ weakest retained strokes are proposed for removal; if the referee refuses, their scores gain $\delta{=}1$, so they are not proposed again immediately. Contrastive steering acts at the same checks, with its reward gradient matched in magnitude to the loss gradient (\cref{eq:reward_gradient}); $\beta$ then controls the strength of that guidance. A 2{,}000-step run makes 16 checks, while runs of at least 3{,}000 steps make 40, using $K=T/40$. Because later updates may spoil an earlier child, we return the best one the referee has seen.

\paragraph{Cost.}
This refinement comes at a cost, mainly from test-time optimisation rather than the referee. On one GPU, a 2{,}000-step child takes about five minutes, including roughly 16 seconds for the referee; a 5{,}000-step child takes about twelve minutes. Scenes from five parents and up to 219 strokes require 34--43 minutes over 7{,}000 steps (\cref{fig:supp_limit}), about one minute of which is spent on referee checks. \Cref{tab:supp_time} compares the time per child with the methods of \cref{tab:main}.
\begin{table}[t]
\centering
\caption{\textbf{Time per child.} Mean wall-clock seconds per child over the 100 triplets of each dataset in \cref{tab:main}, as logged by each run on one NVIDIA H200 GPU; for SketchAgent, the time of its calls to the agent model. Methods that draw from scratch do not see the parents, so one run per triplet serves both datasets. The referee takes 17\,s (ControlSketch) and 16\,s (Sketchy) of our time at 2{,}000 steps, and 41\,s and 38\,s at 5{,}000 steps. Methods in grey serve only as references.}
\label{tab:supp_time}
\tabsetup
\setlength{\tabbandw}{\linewidth}
\begin{tabular*}{\linewidth}{@{\extracolsep{\fill}}lccc@{}}
\toprule
 & & \multicolumn{2}{c}{Seconds per child\,\down} \\
\cmidrule(lr){3-4}
Method & Steps & ControlSketch & Sketchy \\
\midrule
\g{CLIPDraw~\cite{frans2022clipdraw}} & \g{2{,}000} & \multicolumn{2}{c}{\g{168}} \\
\g{VectorFusion~\cite{jain2023vectorfusion}} & \g{2{,}000} & \multicolumn{2}{c}{\g{527}} \\
\g{DiffSketcher~\cite{xing2023diffsketcher}} & \g{default} & \multicolumn{2}{c}{\g{219}} \\
\g{SketchAgent~\cite{vinker2025sketchagent}} & \g{--} & \multicolumn{2}{c}{\g{7.9}} \\
\g{Qwen-Image-Edit~\cite{wu2025qwenimage}} & \g{--} & \g{50.3} & \g{50.3} \\
\midrule
Random selection & -- & $<$0.1 & $<$0.1 \\
Greedy CLIP selection & -- & 9.9 & 4.8 \\
VLM selection~\cite{qwen3vl} & -- & 3.7 & 3.9 \\
Stroke of Surprise~\cite{cheng2026strokeofsurprise} & 2{,}000 & 846 & 890 \\
Base crossover & 2{,}000 & 286 & 241 \\
\midrule
\rowband{0pt}{0.8pt}\textbf{Ours} & 2{,}000 & 305 & 260 \\
\rowband{0.8pt}{0pt}\textbf{Ours} & 5{,}000 & 763 & 650 \\
\bottomrule
\end{tabular*}
\end{table}

\section{Evaluation Details}
\label{sec:supp_eval}
Our evaluation asks three related questions: does the child look like its target, does it hide its parents, and does it resemble sketches from the same dataset? We define the corresponding columns of \cref{tab:main}, then describe the distribution study and the effect of using the referee itself as a judge.

\paragraph{Metrics.}
A deer that still looks like its fish parent is not a successful crossover. Thus, \emph{Succ.}\ requires CLIP-L~\cite{radford2021clip} and SigLIP~\cite{zhai2023siglip} to rank the target first, while InternVL3-38B~\cite{zhu2025internvl3}, independently asked about each parent, must reject both (yes/no log-odds below zero for the closer parent). For recognition, both CLIP-L and SigLIP rank against a dataset-wide list containing all 30 targets and the parent classes, prompted as \texttt{a simple line drawing of a [class]}. A child may therefore read as neither its target nor a parent; \emph{CLIP-L} and \emph{Parent} need not sum to $100\%$.

In \cref{tab:main}, the \emph{Recognition} columns ask how clearly the target emerges. \emph{CLIP-L} and \emph{SigLIP} are top-1 accuracies, while \emph{CLIP-L@5} includes the target among the first five. \emph{Sketch} is a classifier trained on real QuickDraw~\cite{ha2018sketchrnn} drawings and is measured on 98 triplets: QuickDraw covers 29 of our 30 targets, but not deer. \emph{InternVL} gives the independent judge's target log-odds; \emph{Margin} measures $100$ times CLIP-L's target-prompt similarity minus that of the closer parent, and \emph{CLIP-S} gives CLIPScore with CLIP-L and the target prompt.

\emph{Concealment} looks at what remains of the parents. \emph{Parent} counts children that CLIP-L names as a parent, \emph{Lik.}\ gives InternVL3-38B's log-odds for the closer parent, and \emph{Sim.}\ measures CLIP-L image similarity to that parent's sketch; all three should be low. To examine realism, KID and the precision--recall F1 compare CLIP-L features with real QuickDraw sketches of the targets. \emph{Aesth.}\ uses the LAION aesthetic predictor, the linear head on CLIP-L features also used by DiffSketcher~\cite{xing2023diffsketcher}; \emph{Anim.}\ and \emph{Obj.}\ separate CLIP-L accuracy over 76 animal and 24 object triplets. \emph{Missing}, in \cref{tab:ablation}, counts children in which any parent has fewer than $m{=}3$ retained strokes.

Three supplementary experiments (\cref{tab:supp_cross,tab:onepair,tab:quickdraw}) were evaluated before InternVL3-38B replaced Qwen3-VL as the parent judge in the main paper. Their success numbers still use Qwen3-VL, so we examine the agreement of both judges below.

\begin{table*}[t]
\centering
\caption{\textbf{Qwen3-VL as the judge.} Success as in \cref{tab:main}, with the parent test done by InternVL3-38B~\cite{zhu2025internvl3} (as in \cref{tab:main}) or by Qwen3-VL-32B, the model our referee uses, together with Qwen3-VL's yes/no log-odds for the target and for the closer parent (Lik.). Same verdict: both judges agree on whether a parent is seen. Methods in grey do not reuse the given strokes and serve only as references. Rates in \%; among methods that reuse the given strokes, best in bold and second underlined (Same verdict is not ranked).}
\label{tab:supp_judge}
\tabsetup
\setlength{\tabbandw}{\linewidth}
\begin{tabular*}{\linewidth}{@{\extracolsep{\fill}}l ccccc ccccc@{}}
\toprule
 & \multicolumn{5}{c}{ControlSketch} & \multicolumn{5}{c}{Sketchy} \\
\cmidrule(lr){2-6}\cmidrule(lr){7-11}
 & \multicolumn{2}{c}{Succ.\up} & \multicolumn{2}{c}{Qwen3-VL log-odds} & & \multicolumn{2}{c}{Succ.\up} & \multicolumn{2}{c}{Qwen3-VL log-odds} & \\
\cmidrule(lr){2-3}\cmidrule(lr){4-5}\cmidrule(lr){7-8}\cmidrule(lr){9-10}
Method & InternVL & Qwen & Target\up & Lik.\down & \tabhead{Same\\verdict} & InternVL & Qwen & Target\up & Lik.\down & \tabhead{Same\\verdict} \\
\midrule
\g{CLIPDraw~\cite{frans2022clipdraw}} & \g{56.0} & \g{58.0} & \g{0.99} & \g{$-$6.72} & \g{91.0} & \g{57.0} & \g{60.0} & \g{0.99} & \g{$-$7.09} & \g{90.0} \\
\g{VectorFusion~\cite{jain2023vectorfusion}} & \g{66.0} & \g{66.0} & \g{4.59} & \g{$-$11.79} & \g{92.0} & \g{66.0} & \g{67.0} & \g{4.59} & \g{$-$12.24} & \g{95.0} \\
\g{DiffSketcher~\cite{xing2023diffsketcher}} & \g{64.0} & \g{64.0} & \g{2.33} & \g{$-$10.06} & \g{92.0} & \g{64.0} & \g{64.0} & \g{2.33} & \g{$-$10.57} & \g{93.0} \\
\g{SketchAgent~\cite{vinker2025sketchagent}} & \g{61.0} & \g{64.0} & \g{3.58} & \g{$-$14.77} & \g{91.0} & \g{67.0} & \g{66.0} & \g{3.58} & \g{$-$15.11} & \g{96.0} \\
\g{Qwen-Image-Edit~\cite{wu2025qwenimage}} & \g{75.0} & \g{76.0} & \g{8.96} & \g{$-$15.71} & \g{99.0} & \g{73.0} & \g{72.0} & \g{8.41} & \g{$-$15.97} & \g{92.0} \\
\midrule
Random selection & 0.0 & 0.0 & $-$2.91 & $-$1.81 & 75.0 & 0.0 & 0.0 & $-$3.58 & $-$3.43 & 74.0 \\
Greedy CLIP selection & 0.0 & 0.0 & $-$3.37 & 1.75 & 64.0 & 2.0 & 2.0 & $-$2.88 & $-$1.25 & 73.0 \\
VLM selection~\cite{qwen3vl} & 0.0 & 0.0 & $-$6.75 & 2.40 & 78.0 & 0.0 & 0.0 & $-$6.90 & 1.46 & 76.0 \\
Stroke of Surprise~\cite{cheng2026strokeofsurprise} & 38.0 & 31.0 & 1.05 & 0.19 & 70.0 & 44.0 & 39.0 & 1.07 & $-$1.60 & 68.0 \\
\midrule
\rowband{0pt}{0.8pt}Ours (unlabelled) & \underline{58.0} & \underline{55.0} & \underline{4.86} & \underline{$-$5.89} & 78.0 & \underline{57.0} & \underline{55.0} & \underline{4.12} & \underline{$-$8.44} & 88.0 \\
\rowband{0.8pt}{0pt}\textbf{Ours} & \textbf{69.0} & \textbf{68.0} & \textbf{5.57} & \textbf{$-$6.53} & 86.0 & \textbf{60.0} & \textbf{59.0} & \textbf{4.20} & \textbf{$-$8.93} & 90.0 \\
\bottomrule
\end{tabular*}
\end{table*}

\paragraph{Distribution study.}
An inherited stroke should carry more than its shape; it may also carry its dataset's drawing style. To test this, \cref{tab:dist,fig:dist} use 15 target classes per dataset, giving 300 children per method (20 per class). ControlSketch has 15 training classes; from Sketchy's 125 classes, we choose church, crocodilian, dolphin, frog, geyser, hat, hotdog, kangaroo, motorcycle, mushroom, pear, rifle, sheep, tank and teapot. Every child is built in 5{,}000 steps from two \emph{other-class} training sketches, never from the class it is meant to show. We compare it with held-out ControlSketch validation sketches or Sketchy test sketches.

A classifier that has seen only real sketches provides one test of whether these children belong among them. We train multinomial logistic regression ($C{=}10$) on CLIP-L ViT-L/14 image features of half the held-out sketches in each class, leaving the other half as reference. The \emph{Dataset} row in \cref{tab:dist} is its accuracy on that reference half. \emph{Prec.}, \emph{Rec.}\ and \emph{F1} are macro averages across the 15 classes; \emph{Conf.}\ is the probability assigned to the target. KID ($\times10^3$) compares generated and reference CLIP-L features using a cubic polynomial kernel and 100 random subsets of up to 100 sketches. The \emph{Unseen} column reverses the test: can children themselves \emph{teach} a classifier a class it has never seen? We return to this in \cref{sec:supp_unseen}.

\paragraph{The classifier.}
Each sketch is rendered with black strokes on a white $512^2$ canvas and encoded by the CLIP ViT-L/14 image encoder~\cite{radford2021clip}; we L2-normalise the resulting 768-dimensional feature. The classifier is a 15-way multinomial logistic regression on these features (\texttt{scikit-learn}, L2 regularisation with $C{=}10$, L-BFGS, at most 3{,}000 iterations). For every class we take up to 200 held-out dataset sketches: the first half trains the classifier, and the second half forms the reference set used for the \emph{Dataset} row, KID and the t-SNE maps. Children never enter training in \cref{tab:dist}; they are only classified. For the \emph{Unseen} column (\cref{tab:supp_unseen}), the same classifier is retrained with the training sketches of one class replaced by its 20 children (alone, or with five dataset sketches), and we report that class's F1 on all reference sketches, averaged over the 15 classes.

Why 15 classes, when the crossover benchmark has 30 targets? Comparing children with dataset sketches requires held-out sketches of every target class, and ControlSketch has them only for its 15 classes; 23 of our 30 crossover targets do not exist in it. For Sketchy, which has 125 classes, we keep the same number, so that each dataset contributes 300 children per method and its classifier chooses among the same number of classes. These 15 Sketchy classes cover animals, vehicles, objects, food and places.

\paragraph{Qwen3-VL as the judge.}
\label{sec:supp_judge}
Our method uses Qwen3-VL-32B~\cite{qwen3vl} as a referee, but the paper deliberately uses InternVL3-38B~\cite{zhu2025internvl3} to judge whether a parent remains visible. Otherwise, a child might merely learn to satisfy the model guiding it. How much does the verdict change if we let the referee judge its own children? \Cref{tab:supp_judge} repeats the success test with Qwen3-VL and reports its target and closer-parent log-odds.

\begin{figure*}[t]
  \centering
  \includegraphics[width=\linewidth,height=0.92\textheight,keepaspectratio]{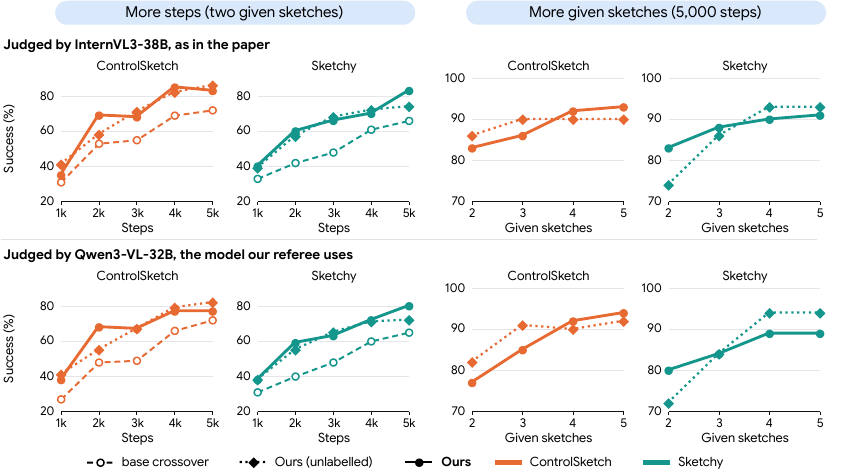}
  \caption{\textbf{More steps and more parents, with either judge.} Top: success judged by InternVL3-38B, as in \cref{tab:main}; Ours and base crossover are \cref{fig:stepsparent} of the paper, and Ours (unlabelled), where the referee names the parents itself, is added. Bottom: the same children judged by Qwen3-VL-32B, the model our referee uses. Left: longer optimisation with two given sketches; right: more given sketches at 5{,}000 steps (base crossover was not run with more parents). Each point is the success over the 100 triplets of a dataset.}
  \label{fig:supp_unl_curves}
\end{figure*}

For almost every method, success changes by no more than three points; the two judges also agree on parent visibility for $64$--$99\%$ of children. SoS~\cite{cheng2026strokeofsurprise} is the exception, gaining seven and five points when InternVL judges. Ours leads among stroke-reusing methods with either judge, although its margin over SoS is wider under Qwen3-VL (37 and 20 points) than InternVL3-38B (31 and 16). This is precisely why we use the independent judge in the main paper. The ablation agrees (\cref{tab:supp_ablation_qwen}): verified pruning, target reward and contrastive steering improve success under both judges, while rigid or unbent strokes sharply weaken crossover. The step-wise curves lead to the same finding: with Qwen3-VL judging, ours remains above base crossover from 1{,}000 to 5{,}000 steps on both datasets (\cref{fig:supp_unl_curves}).
\begin{table}[t]
\centering
\caption{\textbf{The component ablation with either judge.} Does the progression depend on who judges? Across 100 ControlSketch triplets (2{,}000 steps), we compare success and target log-odds from InternVL3-38B and referee Qwen3-VL-32B. Referee guidance improves crossover under both. Other metrics are unchanged from \cref{tab:ablation}; best in bold, second underlined.}
\label{tab:supp_ablation_qwen}
\tabsetup
\setlength{\tabbandw}{\linewidth}
\begin{tabular*}{\linewidth}{@{\extracolsep{\fill}}lcccc@{}}
\toprule
 & \multicolumn{2}{c}{Succ.\up} & \multicolumn{2}{c}{Target log-odds\up} \\
\cmidrule(lr){2-3}\cmidrule(lr){4-5}
Configuration & InternVL & Qwen & InternVL & Qwen \\
\midrule
Base crossover & 53.0 & 48.0 & 2.28 & 3.09 \\
$+$ floor, unverified pruning & 48.0 & 49.0 & 2.06 & 3.93 \\
$+$ verified pruning & 55.0 & 53.0 & 2.72 & 4.58 \\
$+$ target reward ($\alpha{=}0$) & 59.0 & 60.0 & 2.86 & \underline{5.32} \\
\rowband{0pt}{0pt}$+$ contrastive, \textbf{ours} & \textbf{69.0} & \textbf{68.0} & \underline{3.12} & \textbf{5.57} \\
\midrule
Verified pruning, no floor & 58.0 & \underline{61.0} & 2.71 & 5.22 \\
Ours, no necessity loss & \underline{61.0} & 55.0 & \textbf{3.13} & 4.89 \\
Ours, rigid strokes & 23.0 & 22.0 & 0.28 & 1.42 \\
Ours, no bending & 2.0 & 2.0 & $-$1.91 & $-$1.12 \\
\bottomrule
\end{tabular*}
\end{table}

\section{Baseline Adaptations}
\label{sec:supp_baselines}
Almost no existing method was designed to inherit and reshape strokes from two parents. We therefore retain each baseline's original capabilities, adapt only what the crossover setting requires, and give every method the same triplets (\cref{tab:main}).

\paragraph{Drawing from scratch (references only).}
A recognisable target is easy to draw if no stroke must come from a parent. CLIPDraw~\cite{frans2022clipdraw} and VectorFusion~\cite{jain2023vectorfusion}, in sketch mode, each optimise 16 strokes over 2{,}000 iterations using the target followed by \texttt{minimal 2d line drawing. on a white background.}, e.g., \texttt{a snail, side view minimal 2d line drawing. on a white background.} DiffSketcher~\cite{xing2023diffsketcher} uses 16 strokes of width 1.5 and its default schedule. SketchAgent~\cite{vinker2025sketchagent} receives only the target class and draws 6--21 strokes (11.4 on average) with Claude Haiku 5.5 as its agent. None sees the parents, so these are references rather than direct competitors.

\begin{figure*}[t]
  \centering
  \includegraphics[width=\linewidth,height=0.92\textheight,keepaspectratio]{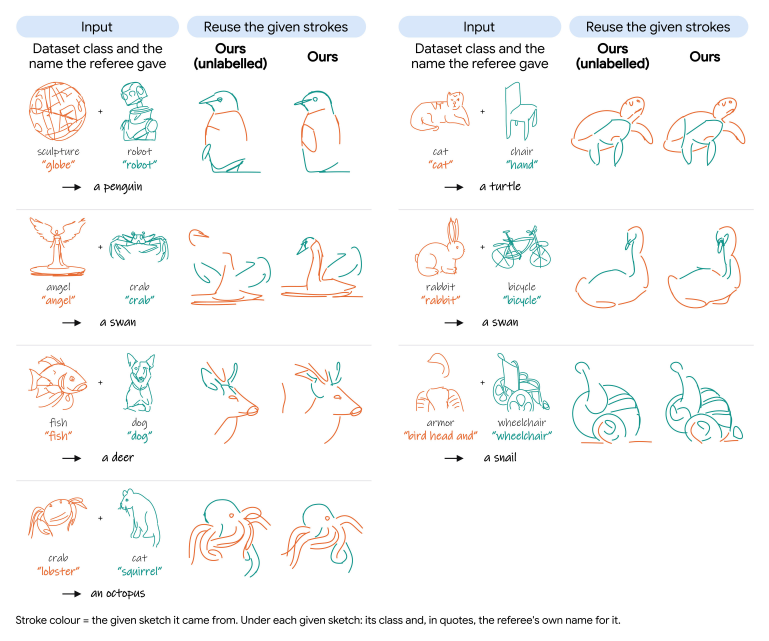}
  \caption{\textbf{What the referee calls the parents.} Can unlabelled sketches still produce recognisable children? Each parent shows its dataset class and the referee's name (in quotes). Even when a sculpture becomes \texttt{a globe}, a chair \texttt{a hand} or a cat \texttt{a squirrel}, the children made without labels (left) remain recognisable beside those using the true names (right).}
  \label{fig:supp_unl}
\end{figure*}

\paragraph{Editing pixels (reference only).}
Qwen-Image-Edit~\cite{wu2025qwenimage} does see the parents, but only as raster images. It receives the instruction \texttt{Draw [target] as a simple black line drawing on a white background, built only from the strokes of these two sketches ([parent a] and [parent b]): reuse and rearrange their lines, and do not add any new lines.} Because the result is an image rather than vector strokes, we cannot trace any output stroke back to its source. It receives the two parents as images together with this instruction; we keep its single output per triplet, resized to $512^2$ and composited on white, and score it exactly like the rendered vector children.

\paragraph{Selecting strokes.}
What happens if the child may inherit but cannot bend? Random selection retains 13 strokes from both parents, close to the number ours typically keeps (15.8 for ControlSketch, 13.1 for Sketchy). Greedy CLIP selection adds or removes one stroke at a time, choosing the move that raises similarity to the target most; it makes 24.6 moves on average and retains 11--50 strokes (31.8 on average). VLM selection instead numbers every stroke and asks Qwen3-VL which to keep, retaining 8--77 strokes (32.1 on average). Neither method can reshape the chosen strokes.

\paragraph{Selecting and bending strokes.}
SoS~\cite{cheng2026strokeofsurprise} comes closest because it moves existing strokes, but its original task is to make one drawing read as two objects, not to inherit two drawings without adding anything. We initialise it from all strokes of both parents, as marked by $^\dagger$ in \cref{tab:main}, and optimise for the same 2{,}000 steps. It may also add $\delta{=}16$ new strokes, which we show in black so that the distinction from inherited strokes remains visible. Concretely, we run its official code with its default two-phase B\'ezier configuration and change only the inputs. The first phase is the overlay of both parents, at their original positions and stroke width, with the caption \texttt{a [parent a] and a [parent b]}; the second phase adds the $\delta$ strokes, with the target as its caption. Its joint optimisation of both phases is unchanged, so it may also move the parents' strokes. We keep its single final drawing per triplet, with every parent stroke and every added stroke.

\section{The Unlabelled Referee}
\label{sec:supp_unlabelled}
Our referee normally knows that its parents are, say, a fish and a dog. But sketches may arrive without labels. Can it still prevent those earlier identities from showing through? In Ours (unlabelled), we ask the referee what each parent depicts once, before optimisation. Its answer, shortened to at most four words, replaces the ground-truth class in all subsequent pruning and contrastive questions.

The referee names $82.9\%$ of ControlSketch parents and $52.3\%$ of Sketchy parents correctly (199 from each dataset). Some differences are small---a woman becomes \texttt{a person}, a windmill \texttt{a wind turbine}, a crab \texttt{a lobster}---but others change the object entirely, such as a bear called \texttt{a fish}. Hand-drawn Sketchy sketches are harder to name than the more consistent ControlSketch drawings. Nevertheless, the referee still guides the child away from whatever it sees in each parent, even when that name is not the dataset label (\cref{fig:supp_unl}).

This is reflected in the results: unlabelled crossover succeeds on $58\%$ of ControlSketch and $57\%$ of Sketchy triplets (\cref{tab:main}), only 11 and 3 points behind ours. Longer optimisation and additional parents help it too (\cref{fig:supp_unl_curves}). With InternVL3-38B~\cite{zhu2025internvl3} judging, unlabelled success rises from $41\%$ to $86\%$ on ControlSketch and from $39\%$ to $74\%$ on Sketchy between 1{,}000 and 5{,}000 steps, exceeding base crossover throughout. With five parents, it reaches $90\%$ and $93\%$, close to ours ($93\%$ and $91\%$). Judged instead by Qwen3-VL, ours likewise stays above base crossover at every step; with more parents, its success rises from $77\%$ to $94\%$ on ControlSketch and from $80\%$ to $89\%$ on Sketchy.

\section{Learning an Unseen Class}
\label{sec:supp_unseen}
The main paper suggests a use beyond individual sketch generation: a dataset could gain a new category without drawing any examples of it. But would a classifier learn that category from children assembled out of other classes? \Cref{tab:supp_unseen} tests this possibility and expands the Unseen column of \cref{tab:dist}.

For each of 15 classes, we remove its real sketches from classifier training and substitute 20 children whose parents belong to other classes. We train either from those 20 children alone or with five real sketches added, then test on held-out real sketches of the removed class. With our children alone, the classifier reaches $88.1$ and $78.5$ F1, compared with $97.7$ and $89.6$ from 20 real examples---gaps of only $9.6$ and $11.1$ points. Selection without bending teaches little because its outputs still look like their parents; even free-stroke SDS reaches only $77.5$ and $66.7$. When five real sketches are available, our children still contribute the most, improving F1 by $9.9$ and $31.8$ points over five real sketches alone. Thus, inherited strokes can help introduce a class that the dataset had never contained.
\begin{table}[t]
\centering
\caption{\textbf{Learning an unseen class.} F1 on the held-out dataset sketches of a class that the classifier knows only from 20 children (300 per method: 15 classes $\times$ 20), alone or with five dataset sketches. References in grey. Mean over the 15 classes; best in bold, second underlined.}
\label{tab:supp_unseen}
\tabsetup
\setlength{\tabbandw}{\linewidth}
\begin{tabular*}{\linewidth}{@{\extracolsep{\fill}}lcccc@{}}
\toprule
 & \multicolumn{2}{c}{ControlSketch} & \multicolumn{2}{c}{Sketchy} \\
\cmidrule(lr){2-3}\cmidrule(lr){4-5}
Training data for the class & \tabhead{Children\\only\,\up} & \tabhead{$+$5\\dataset\,\up} & \tabhead{Children\\only\,\up} & \tabhead{$+$5\\dataset\,\up} \\
\midrule
\g{20 dataset sketches} & \g{97.7} & -- & \g{89.6} & -- \\
\g{None} & \g{0.0} & \g{86.3} & \g{0.0} & \g{53.2} \\
\g{SDS (from scratch)} & \g{77.5} & \g{94.1} & \g{66.7} & \g{80.4} \\
\midrule
Random selection & 1.0 & 91.4 & 8.9 & 67.0 \\
Greedy CLIP selection & 13.0 & 94.1 & 32.1 & 75.5 \\
VLM selection & 8.3 & 93.0 & 23.1 & 69.5 \\
Stroke of Surprise & 84.7 & 95.6 & 57.6 & 80.6 \\
Base crossover & 75.1 & 94.4 & 69.1 & 82.2 \\
\midrule
\rowband{0pt}{0.8pt}Ours (unlabelled) & \underline{87.1} & \underline{95.8} & \underline{76.1} & \underline{83.9} \\
\rowband{0.8pt}{0pt}\textbf{Ours} & \textbf{88.1} & \textbf{96.2} & \textbf{78.5} & \textbf{85.0} \\
\bottomrule
\end{tabular*}
\end{table}

\section{Abstraction, Style and Variety}
\label{sec:supp_style}
A parent determines which geometry is available, but the optimiser also decides how much of it survives. We examine how that decision changes detail, what happens when the parents have different drawing styles, and whether different parents produce different children of one target.

\begin{figure}[t]
  \centering
  \includegraphics[width=\linewidth,height=0.92\textheight,keepaspectratio]{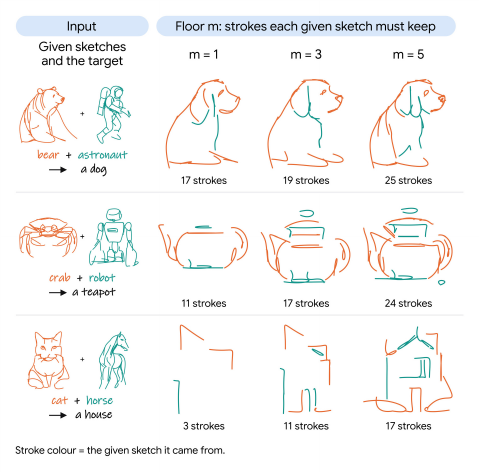}
  \caption{\textbf{From rough to detailed.} How many inherited strokes does a child need? Increasing the floor from $m{=}1$ to $3$ and $5$ gives the same children more detail (counts shown), but may force unwanted strokes to stay. Over 100 ControlSketch triplets, success drops from $68\%$ at our default $m{=}3$ to $58\%$ at $m{=}5$.}
  \label{fig:supp_rough}
\end{figure}

\paragraph{From rough to detailed.}
A sketch may need only a few lines to be recognisable, but more strokes can give it parts that would otherwise be missing. The parent floor $m$ controls how many strokes each parent must retain (\cref{fig:supp_rough}). At $m{=}1$, a house is little more than three lines; by $m{=}5$, it has a roof, door and window. Yet forcing strokes into the child can also hurt. Over 100 ControlSketch triplets, success under Qwen3-VL is $64\%$, $68\%$ and $58\%$ for $m{=}1,3,5$, with mean retained counts of $15.8$, $15.8$ and $16.9$. At $m{=}1$, $11\%$ of children keep at most two strokes from a parent; at $m{=}5$, the unnecessary forced strokes reduce success by ten points. We therefore use $m{=}3$.

\begin{figure*}[p]
  \centering
  \includegraphics[width=\linewidth,height=0.92\textheight,keepaspectratio]{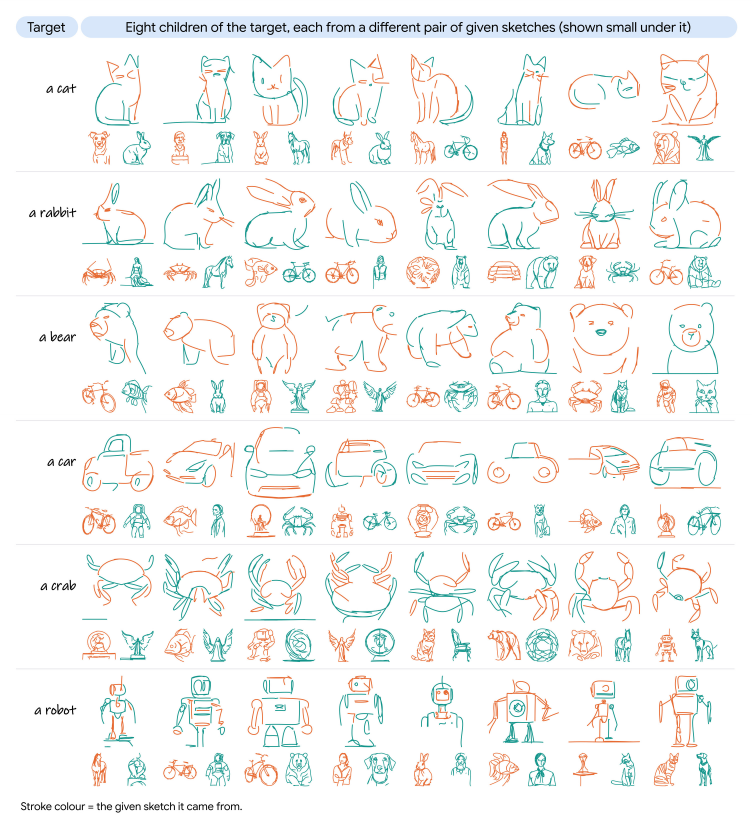}
  \caption{\textbf{Many children of one target.} Eight children per target, each bred from a different pair of ControlSketch sketches of other classes (shown under it, in their colours; 5{,}000 steps).}
  \label{fig:supp_many}
\end{figure*}

\begin{figure*}[t]
  \centering
  \includegraphics[width=\linewidth,height=0.92\textheight,keepaspectratio]{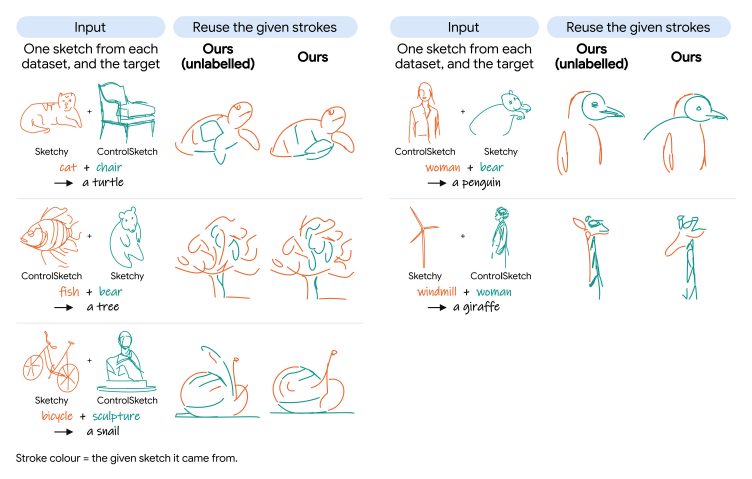}
  \caption{\textbf{Parents from two datasets.} One ControlSketch and one Sketchy sketch give strokes to the same child, without (left) and with (right) the parents' names.}
  \label{fig:supp_cross}
\end{figure*}

The keep-penalty weight $\lambda_\ell$ changes this balance less. Across $0.03$--$3$ on 20 triplets per dataset, mean retained counts stay between $15.4$ and $17.4$, with success between $65\%$ and $100\%$. The default $\lambda_\ell{=}0.3$ is best or tied on both datasets ($90\%$ and $100\%$), so we retain it.

\paragraph{Parents from two datasets.}
Must both parents draw in the same style? ControlSketch sketches are generated in a consistent style, whereas Sketchy sketches come from different people. We therefore pair one of each for the same 100 targets (\cref{tab:supp_cross}). Success drops to $48\%$ for ours and $53\%$ unlabelled, below the same-dataset settings, as the child must reconcile two different stroke styles. Yet concealment holds: only $4\%$ of the labelled children are named as a parent, as few as with two Sketchy parents. \Cref{fig:supp_cross} shows how both types of strokes can still contribute to one object.
\begin{table}[t]
\centering
\caption{\textbf{Parents from two datasets.} Ours with one ControlSketch and one Sketchy parent, for the same 100 targets (2{,}000 steps). Success, Qwen and Lik.\ use Qwen3-VL as the judge; the first two rows are the Qwen3-VL values of \cref{tab:supp_judge}. Rates in \%; best in bold, second underlined.}
\label{tab:supp_cross}
\tabsetup
\setlength{\tabbandw}{\linewidth}
\begin{tabular*}{\linewidth}{@{\extracolsep{\fill}}lcccccc@{}}
\toprule
Parents & Success\up & CLIP-L\up & SigLIP\up & Qwen\up & Parent\down & Lik.\down \\
\midrule
Both ControlSketch & \textbf{68.0} & \textbf{77.0} & \textbf{82.0} & \textbf{5.57} & 6.0 & $-$6.53 \\
Both Sketchy & \underline{59.0} & 67.0 & \underline{77.0} & \underline{4.20} & \textbf{4.0} & \textbf{$-$8.93} \\
\midrule
One from each, unlabelled & 53.0 & \underline{69.0} & 71.0 & \underline{4.20} & \underline{5.0} & \underline{$-$7.06} \\
One from each & 48.0 & 64.0 & 71.0 & 4.11 & \textbf{4.0} & $-$6.34 \\
\bottomrule
\end{tabular*}
\end{table}

\paragraph{Many children of one target.}
One target need not have one fixed drawing. In \cref{fig:supp_many}, we breed each of six targets from eight different ControlSketch pairs. The children differ because each pair offers different strokes, yet they still carry the drawing style of the dataset. This is the variation needed if crossover is to add more than one example of a new class.
\begin{figure*}[t]
  \centering
  \includegraphics[width=\linewidth,height=0.92\textheight,keepaspectratio]{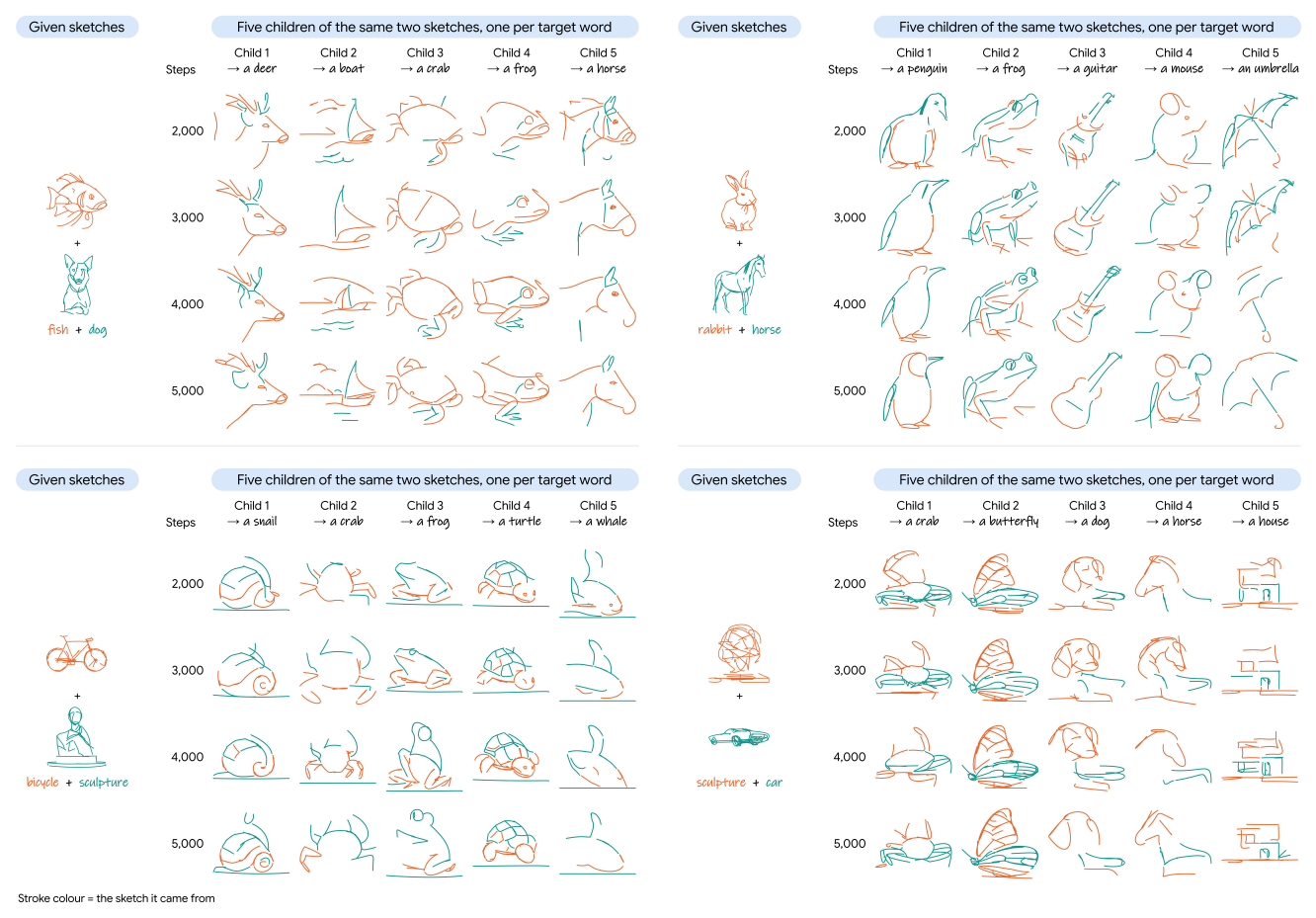}
  \caption{\textbf{One pair, many targets.} Four of the 20 pairs of \cref{tab:onepair}. Each block turns the same two given sketches (left) into five children, one per target word (columns; child~1's target is the pair's original one), shown after 2{,}000 to 5{,}000 steps (rows). Every stroke keeps the colour of its given sketch.}
  \label{fig:supp_onepair}
\end{figure*}

\begin{figure*}[t]
  \centering
  \includegraphics[width=\linewidth,height=0.92\textheight,keepaspectratio]{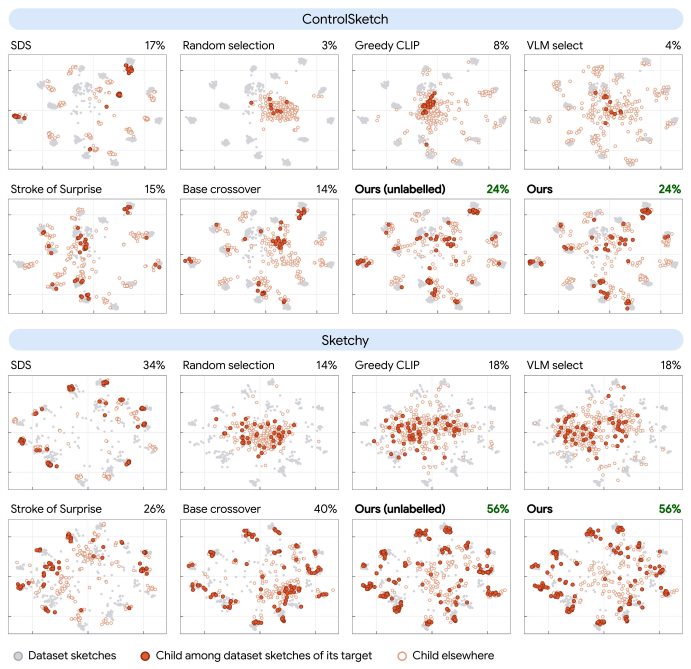}
  \caption{\textbf{Every method on the t-SNE maps.} One t-SNE~\cite{vandermaaten2008tsne} per dataset of the dataset sketches (grey) and 300 children per method (20 for each of 15 classes, bred from parents of other classes). Filled points land among dataset sketches of their target, hollow ones elsewhere; the number gives their share. Ours, labelled or not, places the most children among the sketches of their target on both datasets.}
  \label{fig:supp_tsne}
\end{figure*}

\begin{figure*}[t]
  \centering
  \includegraphics[width=\linewidth,height=0.92\textheight,keepaspectratio]{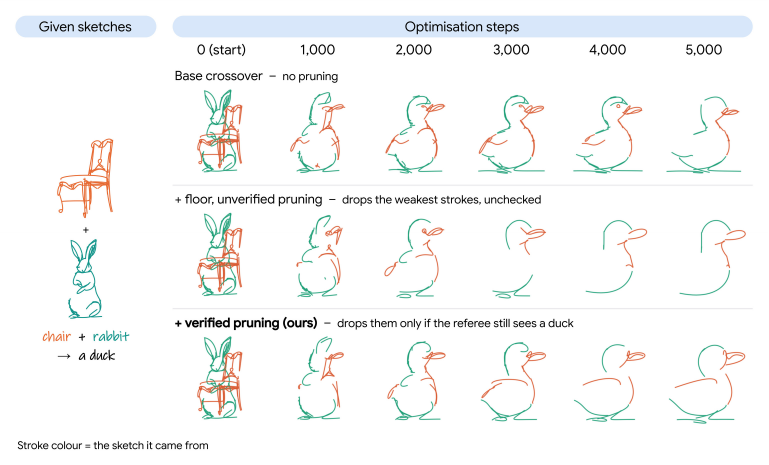}
  \caption{\textbf{Verified pruning over a run.} A chair and rabbit become a duck over 5{,}000 steps, shown every 1{,}000. Base crossover keeps clutter; unverified pruning removes the duck's body with it. Our referee removes strokes only while the duck remains recognisable, preserving the target throughout. The three settings correspond to \cref{tab:ablation}.}
  \label{fig:whyrvp}
\end{figure*}

\begin{figure*}[t]
  \centering
  \includegraphics[width=\linewidth,height=0.92\textheight,keepaspectratio]{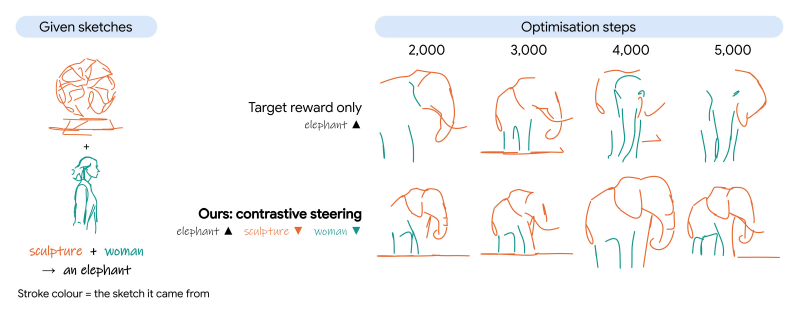}
  \caption{\textbf{Contrastive steering over a run.} A sculpture and woman become an elephant. From 2{,}000 to 5{,}000 steps, target-only reward ($\alpha{=}0$) lets the child drift towards the woman; contrastive steering keeps the elephant distinct from both parents.}
  \label{fig:whypcr}

  \vspace{14pt}
  \includegraphics[width=\linewidth,height=0.92\textheight,keepaspectratio]{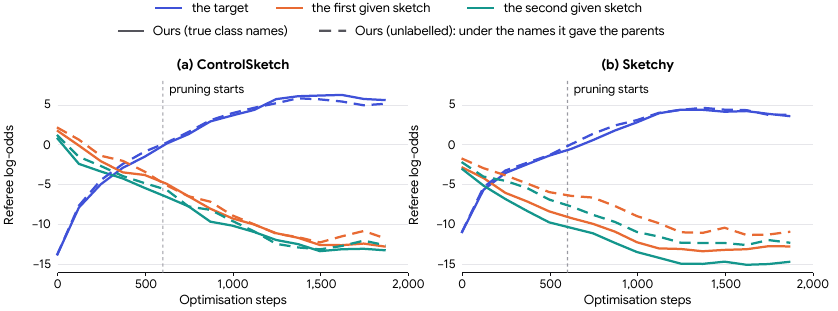}
  \caption{\textbf{The referee over a run.} When does a child stop looking like its parents? Mean referee log-odds over 100 runs per dataset move towards the target (blue) and away from both parents (orange, teal), before pruning begins (vertical grey line). Solid curves use known parent classes; dashed use the referee's own names. The change happens in both settings.}
  \label{fig:referee}
\end{figure*}

\begin{figure*}[t]
  \centering
  \includegraphics[width=\linewidth,height=0.92\textheight,keepaspectratio]{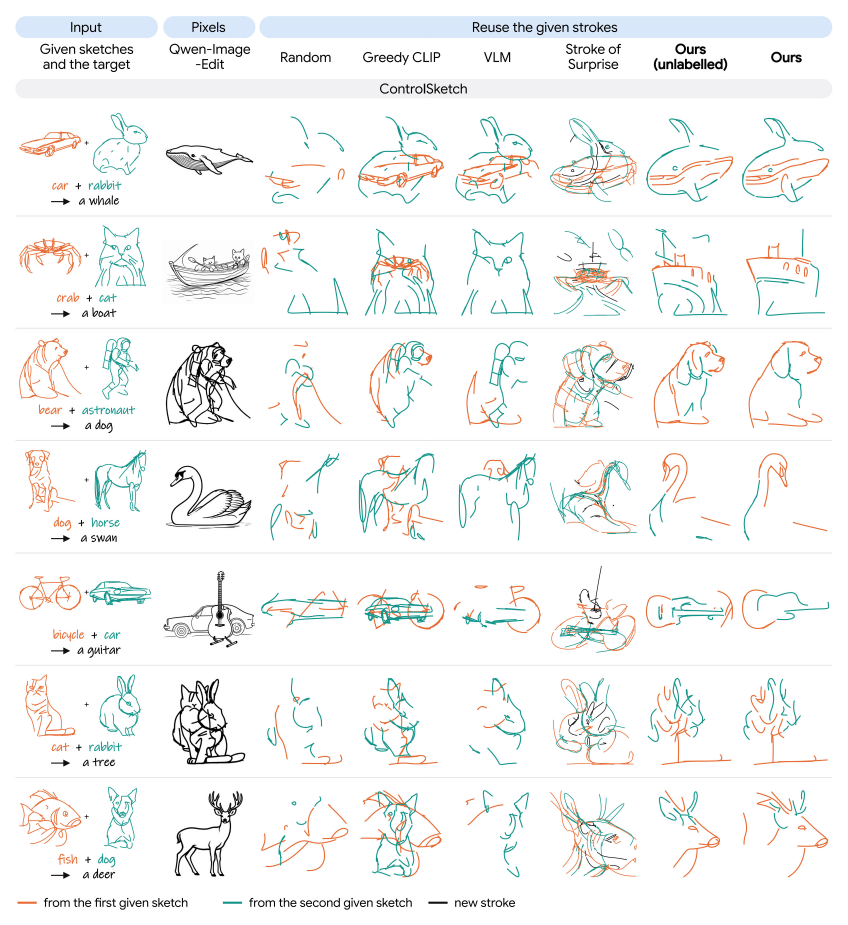}
  \caption{\textbf{More comparisons.} Every method that reuses the given strokes, with Qwen-Image-Edit, which edits pixels, as a reference. Selection cannot bend the given strokes, and Stroke of Surprise adds new ones (black); ours, labelled or not, builds the target from the parents' strokes alone, each in the colour of its parent.}
  \label{fig:supp_cmp}
\end{figure*}

\begin{figure*}[t]
  \centering
  \includegraphics[width=\linewidth,height=0.92\textheight,keepaspectratio]{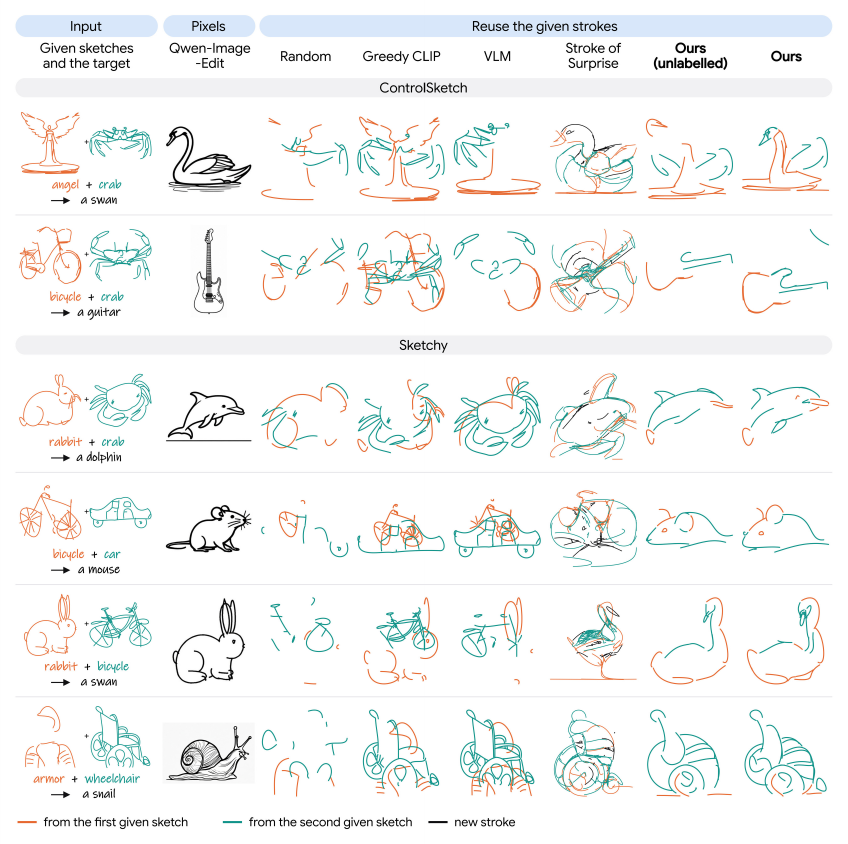}
  \caption{\textbf{More comparisons} (continued), on ControlSketch (top) and Sketchy (bottom).}
  \label{fig:supp_cmp2}
\end{figure*}

\begin{figure*}[p]
  \centering
  \includegraphics[width=\linewidth,height=0.92\textheight,keepaspectratio]{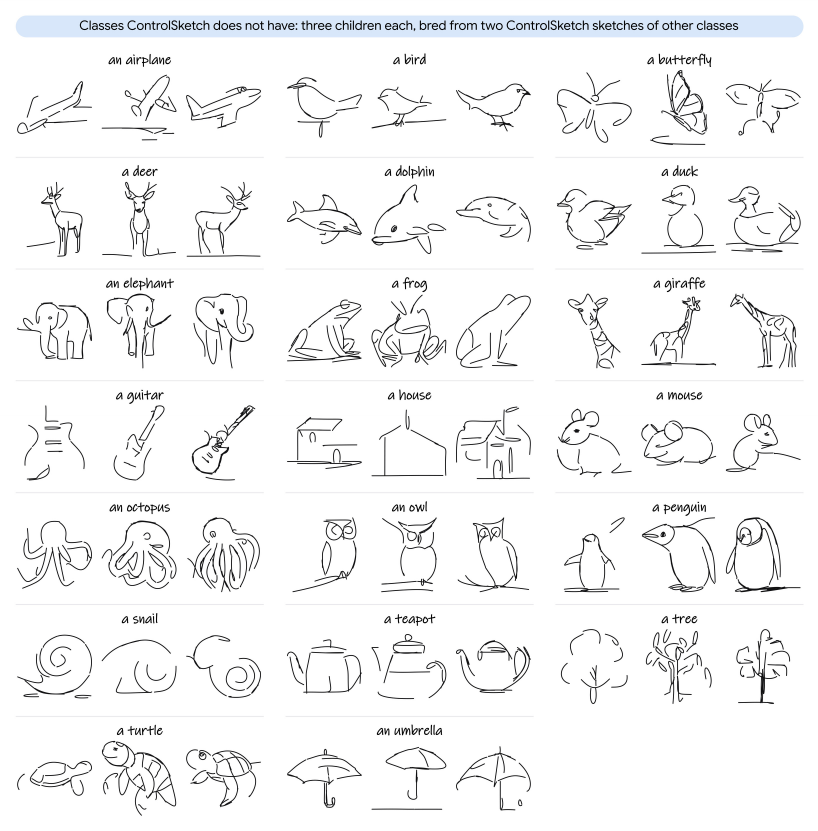}
  \caption{\textbf{New categories from old sketches (ControlSketch).} Children of 20 of the 23 target classes absent from ControlSketch, each bred from two ControlSketch sketches of other classes (5{,}000 steps); the best three of five children per class.}
  \label{fig:extend}
\end{figure*}

\begin{figure*}[t]
  \centering
  \includegraphics[width=\linewidth,height=0.92\textheight,keepaspectratio]{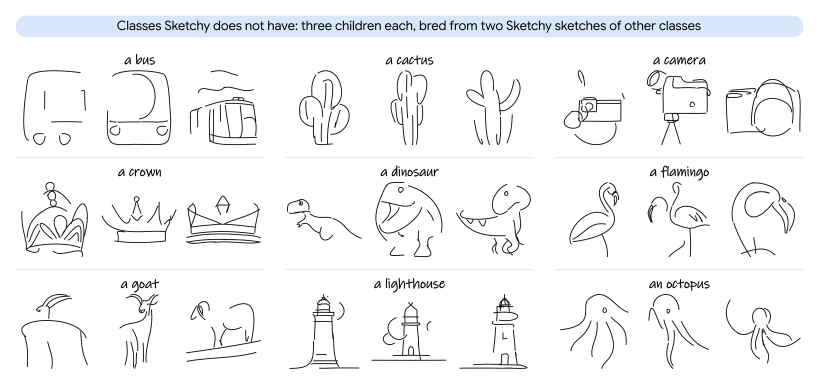}
  \caption{\textbf{New categories from old sketches (Sketchy).} Children of classes that Sketchy does not have, each bred from two Sketchy sketches of other classes (5{,}000 steps); the best three of five children per class, for the nine classes with at least three clear children.}
  \label{fig:extend_sk}
\end{figure*}

\begin{figure*}[t]
  \centering
  \includegraphics[width=\linewidth,height=0.92\textheight,keepaspectratio]{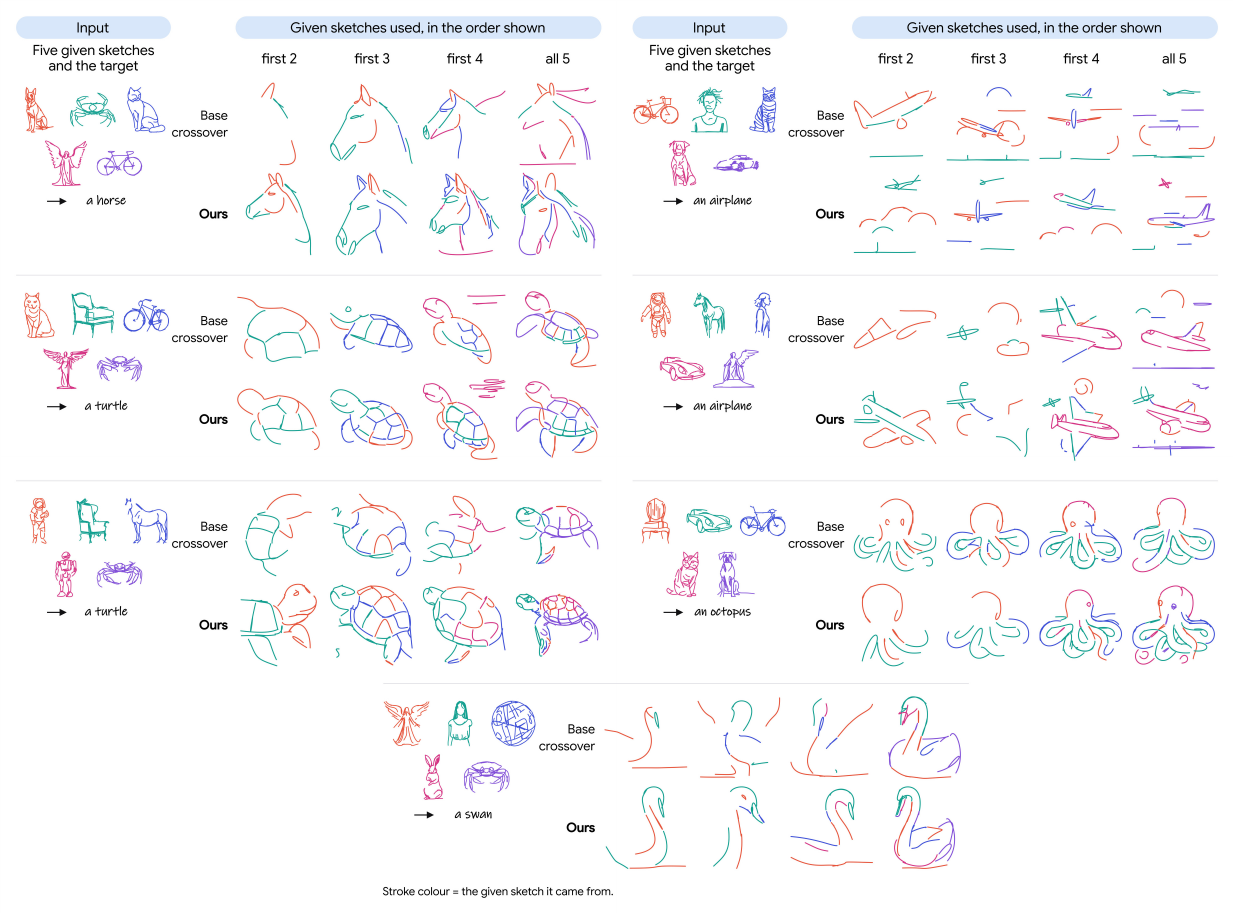}
  \caption{\textbf{More parents, richer children (ControlSketch).} The same target bred from the first two to all five given sketches (5{,}000 steps), base crossover above ours, each stroke in the colour of its parent.}
  \label{fig:multi_supp}
\end{figure*}

\begin{figure*}[p]
  \centering
  \includegraphics[width=\linewidth,height=0.92\textheight,keepaspectratio]{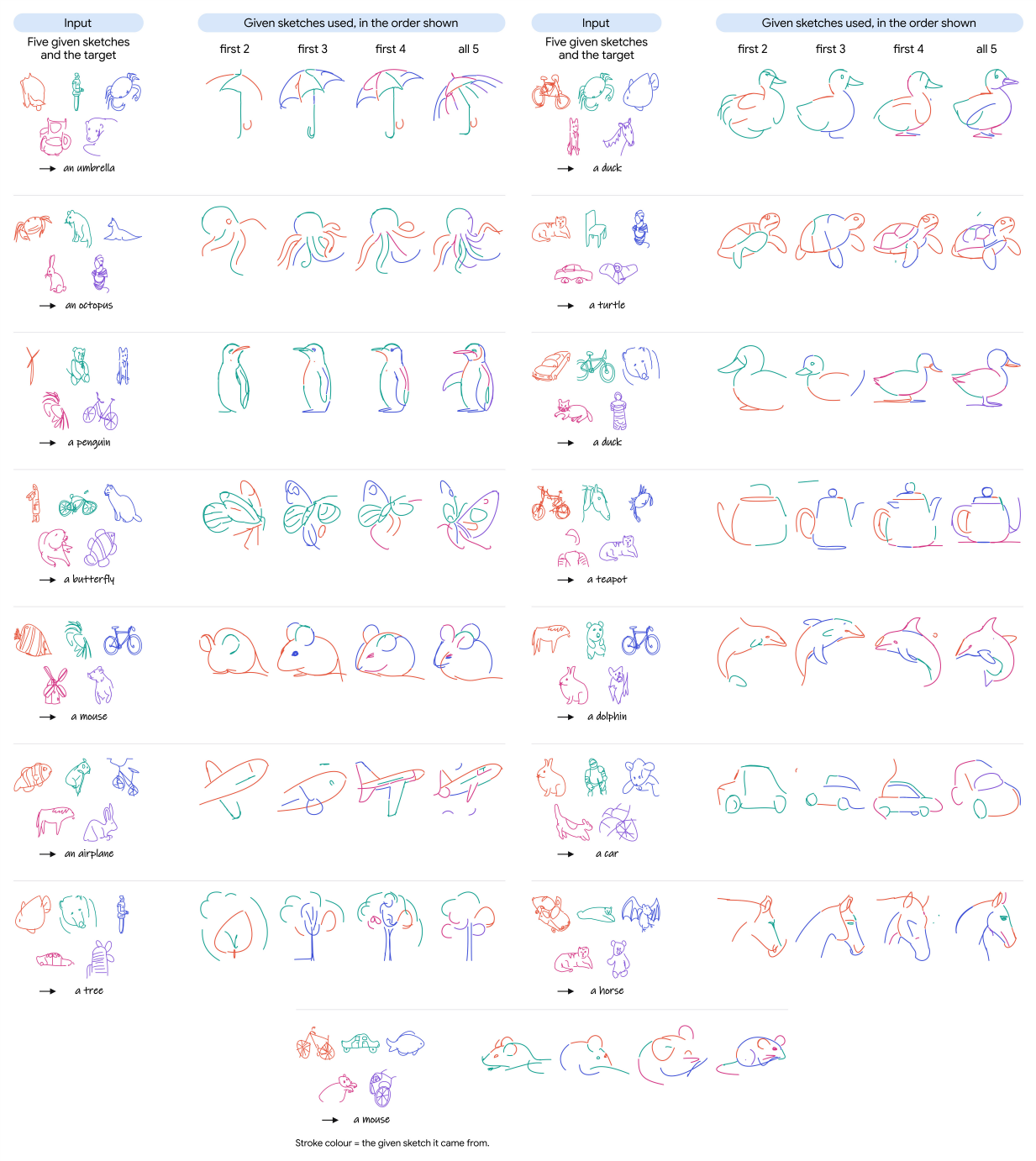}
  \caption{\textbf{More parents, richer children (Sketchy).} Ours with the first two to all five given sketches (5{,}000 steps), each stroke in the colour of its parent.}
  \label{fig:multi_supp_sk}
\end{figure*}

\begin{figure*}[t]
  \centering
  \includegraphics[width=\linewidth,height=0.92\textheight,keepaspectratio]{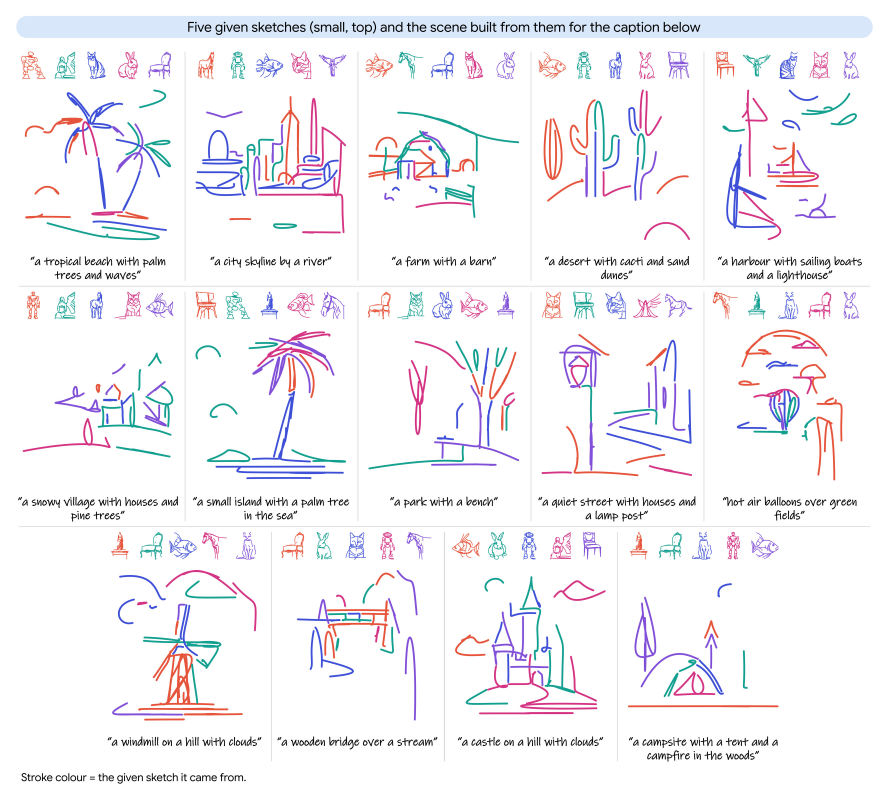}
  \caption{\textbf{Scenes.} Each scene is built from the five given sketches above it, for the caption below it (5{,}000 steps); every stroke keeps the colour of the sketch it came from.}
  \label{fig:supp_scenes}
\end{figure*}

\begin{figure*}[p]
  \centering
  \includegraphics[width=\linewidth,height=0.92\textheight,keepaspectratio]{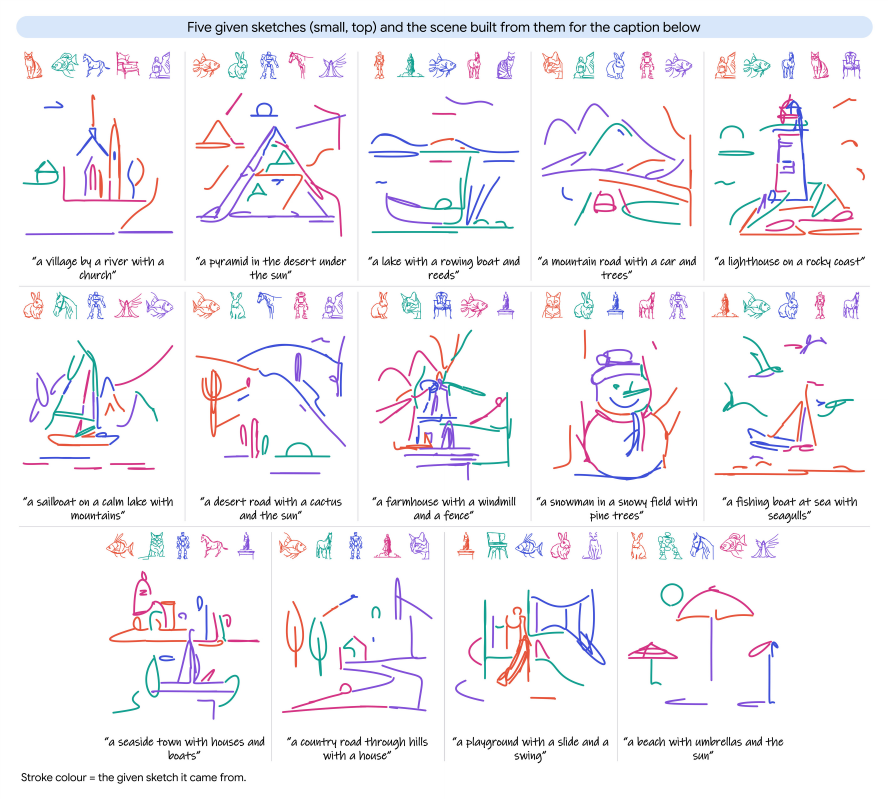}
  \caption{\textbf{Scenes} (continued).}
  \label{fig:supp_scenes2}
\end{figure*}

\begin{figure*}[t]
  \centering
  \includegraphics[width=\linewidth,height=0.92\textheight,keepaspectratio]{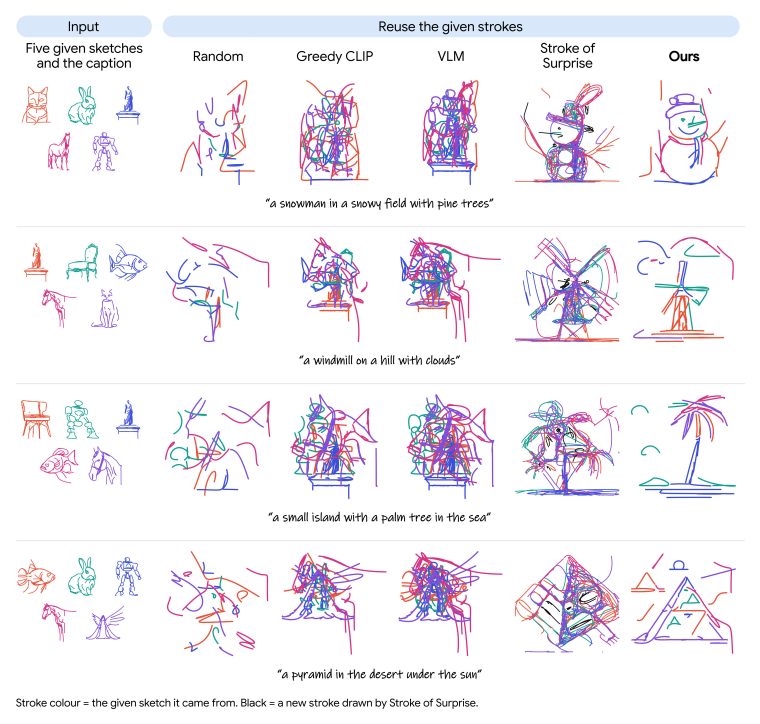}
  \caption{\textbf{Scenes, compared.} The same five sketches and caption given to every method that reuses strokes. Selection keeps the given sketches as they are, and Stroke of Surprise adds new strokes (black); ours builds each object from its parents' strokes and arranges them into the scene.}
  \label{fig:supp_scenes_cmp}
\end{figure*}

\begin{figure*}[t]
  \centering
  \includegraphics[width=\linewidth,height=0.92\textheight,keepaspectratio]{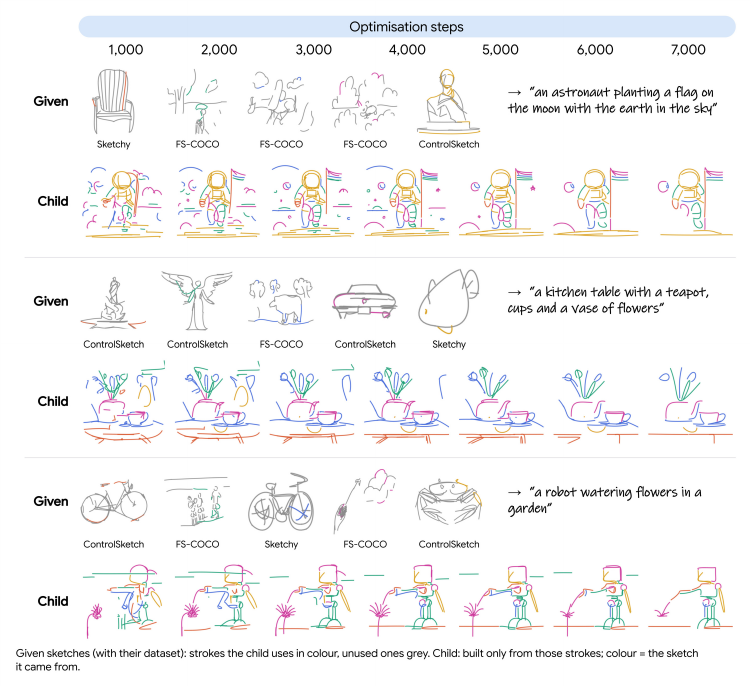}
  \caption{\textbf{Scenes from three datasets.} Each scene is bred from five given sketches that mix FS-COCO~\cite{chowdhury2022fscoco} scene sketches with ControlSketch and Sketchy objects (dataset under each), for the caption on the right; one 7{,}000-step run per scene, shown every 1{,}000 steps. The given sketches show the strokes the child uses in colour and the rest in grey. The child holds only copies of these strokes: FS-COCO's short strokes may stretch, but none is added.}
  \label{fig:supp_limit}
\end{figure*}

\begin{figure*}[t]
  \centering
  \includegraphics[width=\linewidth,height=0.92\textheight,keepaspectratio]{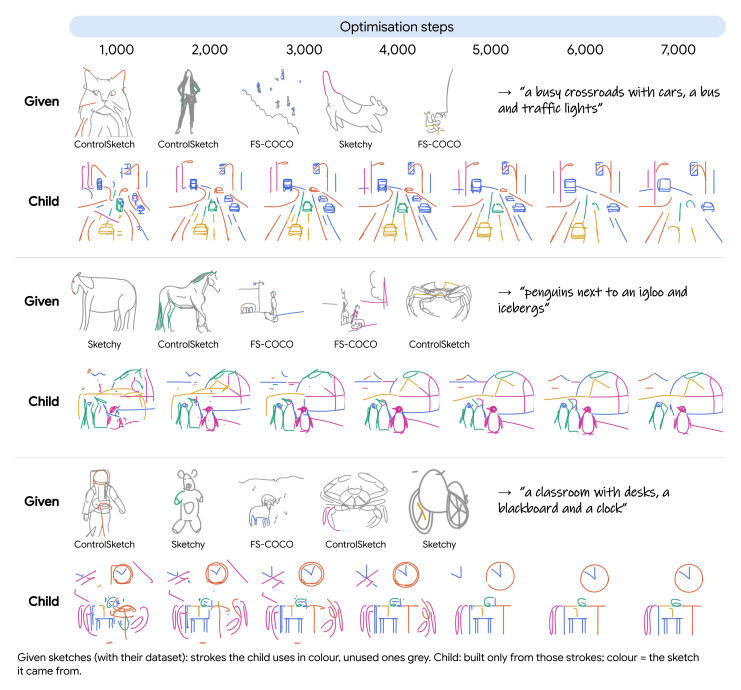}
  \caption{\textbf{Scenes from three datasets} (continued). The longest runs can also remove too much: by 7{,}000 steps, the classroom keeps little more than a clock and its desks.}
  \label{fig:supp_limit2}
\end{figure*}

\section{Further Tests}
\label{sec:supp_further}
The previous experiments vary the parents while fixing the target. We now reverse that choice, try parents with fewer strokes, add more parents, and ask whether rigid strokes could replace bending.

\paragraph{One pair, many targets.}
If one pair of parents can make a deer, could the same pair make something else? We give each of 20 pairs its original target and four new ones (\cref{tab:onepair}). Success on the new targets is $71.2\%$, essentially the same as the original $70\%$, and $55\%$ of pairs succeed on at least four of the five targets. \Cref{fig:supp_onepair} makes this visible: a fish and a dog become a deer, boat, crab, frog and horse, with longer runs generally cleaning the inherited strokes. The same geometry need not be tied to one meaning.
\begin{table}[t]
\centering
\caption{\textbf{One pair, many targets.} Each of 20 pairs is turned into five targets (2{,}000 steps); $\geq$4 of 5: pairs that succeed on at least four. Success with Qwen3-VL as the judge. Rates in \%; the better of the two rows in bold.}
\label{tab:onepair}
\tabsetup
\setlength{\tabbandw}{\linewidth}
\begin{tabular*}{\linewidth}{@{\extracolsep{\fill}}lccccc@{}}
\toprule
Targets & Success\up & CLIP-L\up & SigLIP\up & Sketch\up & $\geq$4 of 5\up \\
\midrule
Original target & 70.0 & \textbf{85.0} & \textbf{85.0} & 38.9 & \multirow{2}{*}{55.0} \\
Four new targets, same parents & \textbf{71.2} & \textbf{85.0} & 82.5 & \textbf{46.8} & \\
\bottomrule
\end{tabular*}
\end{table}

\paragraph{Abstract parents.}
So far, parents have offered relatively rich curves. What happens when they are only QuickDraw doodles? Such sketches contain fewer, rougher strokes, and a child must make do with those limited shapes. Stroke selection alone never reaches the target in our 50-triplet test (\cref{tab:quickdraw}). Ours succeeds in $6\%$ of crossovers, with $18\%$ CLIP-L recognition, showing that small bends sometimes recover the intended object. The low success also exposes the limitation described in the main paper: when the parents do not offer suitable geometry, no amount of selection can reliably invent it.
\begin{table}[t]
\centering
\caption{\textbf{Abstract parents.} Both given sketches are QuickDraw doodles (50 triplets, 2{,}000 steps). Success with Qwen3-VL as the judge. Rates in \%; best in bold, second underlined.}
\label{tab:quickdraw}
\tabsetup
\setlength{\tabbandw}{\linewidth}
\begin{tabular*}{\linewidth}{@{\extracolsep{\fill}}lcccccc@{}}
\toprule
Method & Success\up & CLIP-L\up & SigLIP\up & Sketch\up & Parent\down & KID\down \\
\midrule
Random selection & \underline{0.0} & 0.0 & \underline{8.0} & \underline{2.0} & 44.0 & \textbf{0.01} \\
VLM selection~\cite{qwen3vl} & \underline{0.0} & \underline{2.0} & \underline{8.0} & 0.0 & \underline{40.0} & \textbf{0.01} \\
\midrule
\rowband{0pt}{0pt}\textbf{Ours} & \textbf{6.0} & \textbf{18.0} & \textbf{18.0} & \textbf{10.0} & \textbf{14.0} & \textbf{0.01} \\
\bottomrule
\end{tabular*}
\end{table}

\paragraph{More given sketches.}
One way to offer richer geometry is to provide more parents. With two to five ControlSketch sketches and 5{,}000 steps (\cref{tab:nsketches,fig:multi_supp,fig:multi_supp_sk}), CLIP-L rises from $86\%$ to $97\%$, SigLIP from $91\%$ to $98\%$, and CLIP-S from $29.2$ to $30.0$. Meanwhile, no more than $1\%$ of the children are mistaken for a parent. More sources therefore give the child more ways to form a target without necessarily revealing its origins.
\begin{table}[t]
\centering
\caption{\textbf{More given sketches.} Ours on 100 ControlSketch triplets with 2--5 given sketches (the two of each triplet plus up to three more; 5{,}000 steps). KID against QuickDraw sketches of the same targets. Rates in \%; best in bold, second underlined.}
\label{tab:nsketches}
\tabsetup
\setlength{\tabbandw}{\linewidth}
\begin{tabular*}{\linewidth}{@{\extracolsep{\fill}}lcccccc@{}}
\toprule
Given sketches & CLIP-L\up & SigLIP\up & CLIP-S\up & Parent\down & KID\down & Aesthetic\up \\
\midrule
2 & 86.0 & 91.0 & 29.2 & \textbf{0.0} & \textbf{0.02} & 4.32 \\
3 & 91.0 & \underline{94.0} & 29.6 & \underline{1.0} & \textbf{0.02} & \underline{4.37} \\
4 & \underline{95.0} & \textbf{98.0} & \underline{29.8} & \underline{1.0} & \underline{0.03} & \textbf{4.46} \\
5 & \textbf{97.0} & \textbf{98.0} & \textbf{30.0} & \textbf{0.0} & \underline{0.03} & \textbf{4.46} \\
\bottomrule
\end{tabular*}
\end{table}

\paragraph{Rigid strokes.}
But do the inherited strokes really need to bend, or would moving them intact be enough? We replace each stroke's free bend $\Delta_i$ with one similarity transform that can translate, rotate and uniformly scale it, leaving the other parts of the method unchanged. Rigid strokes move a mean $12.2$ pixels per control point, against $18.3$ for ours on a $512^2$ canvas, but cannot change shape. Our bends change a kept stroke's shape by only $9.3\%$ of its size on average, measured after the best similarity fit. That small flexibility matters: restricting strokes to rigid motion reduces success from $69\%$ to $23\%$ (\cref{tab:ablation}). Crossover does not require large deformations, but it does need some.

\section{User Study Protocol}
\label{sec:supp_user}
A model may call a drawing a deer when a person still sees a fish. We therefore also ask people, in the blind user study of \cref{tab:user}, whether the children are recognisable, preferable and natural-looking.

\paragraph{Participants and children.}
Forty volunteers took part online, each judging children from VLM selection, SoS and ours: three methods that use the given strokes without editing pixels. The children were rendered in black, with method names hidden and order randomised. Each participant saw one child from each method, giving 40 judgements per method.

\paragraph{Questions.}
We first show a child alone and ask the participant to name it from six randomly ordered labels---the target, the two parents and three other classes---or to choose \emph{Unrecognisable}. This gives \emph{Target}, \emph{Parent} and \emph{Unrec.} Participants then rate their confidence on a three-point scale; \emph{Mean} is the average, while \emph{Sure} requires both the correct target and the highest confidence.

To ask which method best solves crossover, we next show the parents, target and all three children side by side, and request a preferred result (\emph{Pref.}). Finally, we ask whether each child seems human-drawn or computer-made (\emph{Drawn}).

\paragraph{Results.}
Participants name ours correctly in $97.5\%$ of judgements, with only $2.5\%$ mistaken for a parent; $90\%$ identify the target with full confidence. SoS reaches $57.5\%$ target recognition and $25\%$ parent recognition, while VLM selection reaches $0\%$ and $55\%$: merely retaining parent strokes rarely creates the new object. Ours is also preferred in $87.5\%$ of comparisons and judged human-drawn in $67.5\%$, ahead of both alternatives.

\section{Additional Results}
\label{sec:supp_more}
The following figures return to the central question from several directions: where the children lie among real sketches, which interventions shape them, what the referee sees, and whether the same inherited strokes can reach new classes and complete scenes.

\paragraph{Every method on the t-SNE maps.}
The main paper's t-SNE (\cref{fig:dist}) places different methods together, but their distributions are easier to see separately. \Cref{fig:supp_tsne} therefore gives each method its own panel and includes Sketchy. On ControlSketch, $24\%$ of our children fall among dataset sketches of their target, and $24\%$ unlabelled, compared with $17\%$ for free-stroke SDS. On Sketchy, the corresponding figures are $56\%$ and $56\%$, against $40\%$ for base crossover and $34\%$ for SDS. Random and greedy CLIP selection gather near the middle, far from the target classes: they retain fragments rather than assembling a new object. VLM selection behaves similarly on Sketchy and spreads across the map on ControlSketch.

\paragraph{Verified pruning over a run.}
Why is a low keep score not enough to decide which stroke should leave? \Cref{fig:whyrvp} follows a chair and rabbit becoming a duck over 5{,}000 steps. Base crossover finds the duck by 2{,}000 steps, but leaves much of the parents' clutter. A stroke floor followed by unverified pruning clears that clutter, yet by 3{,}000 steps it also strips away most of the duck's body. With verified pruning, the referee approves removal only while the duck remains recognisable, so the child keeps its body as unnecessary strokes disappear. This explains the benefit of checking a decision rather than trusting its keep score alone.

\paragraph{Contrastive steering over a run.}
Removing clutter still leaves another problem: a child can return to looking like its parents. In \cref{fig:whypcr}, a sculpture and a woman are asked to become an elephant. A target-only reward ($\alpha{=}0$) produces an elephant at 2{,}000--3{,}000 steps, but later strokes drift upright towards the standing woman. The reward still sees enough of an elephant to allow that drift. Contrastive steering also penalises resemblance to the parents, keeping the elephant recognisable throughout the longer run.

\paragraph{What the referee sees.}
We can also follow the referee's perception rather than only the finished child. Averaged over 100 runs per dataset (\cref{fig:referee}), the target begins far below zero, at log-odds around $-14$ on ControlSketch and $-11$ on Sketchy, while the parents lie between $-3$ and $+2$. Yet within a few hundred steps, well before pruning begins at step 600, the curves cross. At the end the target is around $+5$ and $+4$, with both parents below $-10$. Even when asked about the parents under its own names, the unlabelled referee follows almost the same trajectory (dashed). Thus, steering changes what the sketch reads as before pruning begins removing strokes.
\suppnewpage

\paragraph{More comparisons.}
Do the differences of \cref{fig:qual} persist beyond its examples? \Cref{fig:supp_cmp,fig:supp_cmp2} extend the comparison to 13 more triplets from both datasets. Random selection scatters fragments, while greedy CLIP and VLM selection often keep recognisable parts of the parents: a car and rabbit remain visible where a whale should be. SoS moves the strokes, but also piles them together and adds new ones (black). Qwen-Image-Edit sometimes draws a convincing pixel image, yet can keep an entire parent in it---cats in the boat, a car behind the guitar, a rabbit where a swan should be. Ours, with or without parent labels, instead forms the intended child from traceable parent strokes, shown in their source colours.
\suppnewpage

\paragraph{New categories from old sketches.}
The unseen-class test showed that children can teach a classifier categories absent from its training set. What do those children actually look like? \Cref{fig:extend,fig:extend_sk} show 20 new target classes made from ControlSketch's 15 classes, from airplanes to umbrellas, and new Sketchy classes such as bus, cactus and crown. We show the best three of five children per class: all 20 new target classes and the nine Sketchy classes with at least three clear examples, using 5{,}000 steps. Although their categories are new to the dataset, their strokes retain its drawing style.
\suppnewpage

\paragraph{More parents, richer children.}
More parents offer more geometry, but also more strokes that must be sorted. \Cref{fig:multi_supp,fig:multi_supp_sk} follow a target as the first two, three, four and finally five parents contribute. Additional strokes can give the child details the first two lacked. Base crossover, however, grows cluttered because it cannot reliably remove unneeded strokes as the pool grows. Our referee-guided method keeps the target clear while preserving a contribution from every parent.
\suppnewpage

\paragraph{Scenes.}
We have shown how inherited strokes form individual objects. Can they also form the objects of a whole scene? \Cref{fig:supp_scenes,fig:supp_scenes2} show 28 more scenes made from five ControlSketch parents and one caption over 5{,}000 steps, from \texttt{a city skyline by a river} to \texttt{a castle on a hill with clouds} and \texttt{a snowman in a snowy field with pine trees}. Each parent may donate strokes to different scene components, and the floor $m{=}2$ for at least three parents keeps all five involved.
\suppnewpage

Given the same parents and caption (\cref{fig:supp_scenes_cmp}), random selection leaves scattered fragments, while greedy CLIP and VLM selection pile up unbent parent sketches. SoS adds new strokes but often remains cluttered. Ours instead constructs the individual objects from inherited strokes and brings them together into a recognisable scene.
\suppnewpage

\paragraph{Pushing crossover further: scenes from three datasets.}
A scene from five object sketches is one step beyond a single child. What if the parents themselves include whole hand-drawn scenes? We add FS-COCO~\cite{chowdhury2022fscoco} to ControlSketch and Sketchy, selecting five parents with at least one FS-COCO scene, one ControlSketch object and one Sketchy object (\cref{fig:supp_limit,fig:supp_limit2}). The captions range from \texttt{an astronaut planting a flag on the moon with the earth in the sky} to \texttt{a busy crossroads with cars, a bus and traffic lights}.
\suppnewpage

These parents bring 161--219 strokes, so we optimise for 7{,}000 steps and show the child every 1{,}000. Many scenes become recognisable by step 2{,}000, though clutter remains; later steps remove much of it. Too much optimisation can also destroy useful details: by 7{,}000 steps, the classroom is reduced largely to a clock and desks. The final children retain 28--77 strokes, all inherited. FS-COCO's short strokes sometimes stretch to $1.6$ times their original length, compared with $1.1$ times for ControlSketch and Sketchy, but no new stroke is ever introduced. For the astronaut example, we retain only the 40--41 longest strokes of each of three FS-COCO parents to fit the run in one GPU. This extension shows both the reach of crossover and its dependence on what the parents can provide.


\begin{thebibliography}{106}
\providecommand{\natexlab}[1]{#1}
\providecommand{\url}[1]{\texttt{#1}}
\expandafter\ifx\csname urlstyle\endcsname\relax
  \providecommand{\doi}[1]{doi: #1}\else
  \providecommand{\doi}{doi: \begingroup \urlstyle{rm}\Url}\fi

\bibitem[Aigerman and Groueix(2024)]{aigerman2024escher}
Noam Aigerman and Thibault Groueix.
\newblock {Generative Escher Meshes}.
\newblock In \emph{ACM SIGGRAPH}, 2024.

\bibitem[Alaniz et~al.(2022)Alaniz, Mancini, Dutta, Marcos, and Akata]{alaniz2022primitives}
Stephan Alaniz, Massimiliano Mancini, Anjan Dutta, Diego Marcos, and Zeynep Akata.
\newblock {Abstracting Sketches through Simple Primitives}.
\newblock In \emph{ECCV}, 2022.

\bibitem[Alayrac et~al.(2022)Alayrac, Donahue, Luc, Miech, Barr, Hasson, Lenc, Mensch, Millican, Reynolds, et~al.]{alayrac2022flamingo}
Jean-Baptiste Alayrac, Jeff Donahue, Pauline Luc, Antoine Miech, Iain Barr, Yana Hasson, Karel Lenc, Arthur Mensch, Katherine Millican, Malcolm Reynolds, et~al.
\newblock Flamingo: a visual language model for few-shot learning.
\newblock \emph{NeurIPS}, 2022.

\bibitem[Arar et~al.(2025)Arar, Frenkel, Cohen-Or, Shamir, and Vinker]{arar2025swiftsketch}
Ellie Arar, Yarden Frenkel, Daniel Cohen-Or, Ariel Shamir, and Yael Vinker.
\newblock {SwiftSketch: A Diffusion Model for Image-to-Vector Sketch Generation}.
\newblock In \emph{ACM SIGGRAPH}, 2025.

\bibitem[Avrahami et~al.(2023)Avrahami, Aberman, Fried, Cohen-Or, and Lischinski]{avrahami2023breakascene}
Omri Avrahami, Kfir Aberman, Ohad Fried, Daniel Cohen-Or, and Dani Lischinski.
\newblock {Break-A-Scene: Extracting Multiple Concepts from a Single Image}.
\newblock In \emph{ACM SIGGRAPH Asia}, 2023.

\bibitem[Bai et~al.(2026)Bai, Li, Luo, Lai, Wang, Chen, and Sun]{bai2025vlm3d}
Weimin Bai, Yubo Li, Weijian Luo, Zeqiang Lai, Yequan Wang, Wenzheng Chen, and He Sun.
\newblock {Let Language Constrain Geometry: Vision--Language Models as Semantic and Spatial Critics for 3D Generation}.
\newblock In \emph{ICML}, 2026.

\bibitem[Bandyopadhyay et~al.(2024{\natexlab{a}})Bandyopadhyay, Bhunia, Chowdhury, Sain, Xiang, Hospedales, and Song]{bandyopadhyay2024sketchinr}
Hmrishav Bandyopadhyay, Ayan~Kumar Bhunia, Pinaki~Nath Chowdhury, Aneeshan Sain, Tao Xiang, Timothy Hospedales, and Yi-Zhe Song.
\newblock {SketchINR: A First Look into Sketches as Implicit Neural Representations}.
\newblock In \emph{CVPR}, 2024{\natexlab{a}}.

\bibitem[Bandyopadhyay et~al.(2024{\natexlab{b}})Bandyopadhyay, Koley, Das, Bhunia, Sain, Chowdhury, Xiang, and Song]{bandyopadhyay2024doodle3d}
Hmrishav Bandyopadhyay, Subhadeep Koley, Ayan Das, Ayan~Kumar Bhunia, Aneeshan Sain, Pinaki~Nath Chowdhury, Tao Xiang, and Yi-Zhe Song.
\newblock {Doodle Your 3D: From Abstract Freehand Sketches to Precise 3D Shapes}.
\newblock In \emph{CVPR}, 2024{\natexlab{b}}.

\bibitem[Bhunia et~al.(2022)Bhunia, Koley, Khilji, Sain, Chowdhury, Xiang, and Song]{bhunia2022noisetolerant}
Ayan~Kumar Bhunia, Subhadeep Koley, Abdullah Faiz Ur~Rahman Khilji, Aneeshan Sain, Pinaki~Nath Chowdhury, Tao Xiang, and Yi-Zhe Song.
\newblock {Sketching without Worrying: Noise-Tolerant Sketch-Based Image Retrieval}.
\newblock In \emph{CVPR}, 2022.

\bibitem[Bhunia et~al.(2023)Bhunia, Koley, Kumar, Sain, Chowdhury, Xiang, and Song]{bhunia2023sketch2saliency}
Ayan~Kumar Bhunia, Subhadeep Koley, Amandeep Kumar, Aneeshan Sain, Pinaki~Nath Chowdhury, Tao Xiang, and Yi-Zhe Song.
\newblock {Sketch2Saliency: Learning to Detect Salient Objects from Human Drawings}.
\newblock In \emph{CVPR}, 2023.

\bibitem[Black et~al.(2024)Black, Janner, Du, Kostrikov, and Levine]{black2024ddpo}
Kevin Black, Michael Janner, Yilun Du, Ilya Kostrikov, and Sergey Levine.
\newblock {Training Diffusion Models with Reinforcement Learning}.
\newblock In \emph{ICLR}, 2024.

\bibitem[Bourouis et~al.(2024)Bourouis, Fan, and Gryaditskaya]{bourouis2024openvocab}
Ahmed Bourouis, Judith~E. Fan, and Yulia Gryaditskaya.
\newblock {Open Vocabulary Semantic Scene Sketch Understanding}.
\newblock In \emph{CVPR}, 2024.

\bibitem[Brooks et~al.(2023)Brooks, Holynski, and Efros]{brooks2023instructpix2pix}
Tim Brooks, Aleksander Holynski, and Alexei~A. Efros.
\newblock {InstructPix2Pix: Learning to Follow Image Editing Instructions}.
\newblock In \emph{CVPR}, 2023.

\bibitem[Burgert et~al.(2024)Burgert, Li, Leite, Ranasinghe, and Ryoo]{burgert2024diffusionillusions}
Ryan Burgert, Xiang Li, Abe Leite, Kanchana Ranasinghe, and Michael~S. Ryoo.
\newblock {Diffusion Illusions: Hiding Images in Plain Sight}.
\newblock In \emph{ACM SIGGRAPH}, 2024.

\bibitem[Chan et~al.(2022)Chan, Durand, and Isola]{chan2022linedrawings}
Caroline Chan, Fr{\'e}do Durand, and Phillip Isola.
\newblock {Learning to Generate Line Drawings that Convey Geometry and Semantics}.
\newblock In \emph{CVPR}, 2022.

\bibitem[Chefer et~al.(2023)Chefer, Alaluf, Vinker, Wolf, and Cohen-Or]{chefer2023attendexcite}
Hila Chefer, Yuval Alaluf, Yael Vinker, Lior Wolf, and Daniel Cohen-Or.
\newblock {Attend-and-Excite: Attention-Based Semantic Guidance for Text-to-Image Diffusion Models}.
\newblock \emph{ACM TOG}, 2023.

\bibitem[Chen et~al.(2024)Chen, Wu, Wang, Su, Chen, Xing, Zhong, Zhang, Zhu, Lu, Li, Luo, Lu, Qiao, and Dai]{chen2024internvl}
Zhe Chen, Jiannan Wu, Wenhai Wang, Weijie Su, Guo Chen, Sen Xing, Muyan Zhong, Qinglong Zhang, Xizhou Zhu, Lewei Lu, Bin Li, Ping Luo, Tong Lu, Yu Qiao, and Jifeng Dai.
\newblock {InternVL: Scaling up Vision Foundation Models and Aligning for Generic Visual-Linguistic Tasks}.
\newblock In \emph{CVPR}, 2024.

\bibitem[Cheng et~al.(2026)Cheng, Zhang, and Liu]{cheng2026strokeofsurprise}
Huai-Hsun Cheng, Siang-Ling Zhang, and Yu-Lun Liu.
\newblock Stroke of surprise: Progressive semantic illusions in vector sketching.
\newblock In \emph{SIGGRAPH}. ACM, 2026.

\bibitem[Cho et~al.(2024)Cho, Hu, Garg, Anderson, Krishna, Baldridge, Bansal, Pont-Tuset, and Wang]{cho2024dsg}
Jaemin Cho, Yushi Hu, Roopal Garg, Peter Anderson, Ranjay Krishna, Jason Baldridge, Mohit Bansal, Jordi Pont-Tuset, and Su Wang.
\newblock {Davidsonian Scene Graph: Improving Reliability in Fine-grained Evaluation for Text-to-Image Generation}.
\newblock In \emph{ICLR}, 2024.

\bibitem[Chowdhury et~al.(2022)Chowdhury, Sain, Bhunia, Xiang, Gryaditskaya, and Song]{chowdhury2022fscoco}
Pinaki~Nath Chowdhury, Aneeshan Sain, Ayan~Kumar Bhunia, Tao Xiang, Yulia Gryaditskaya, and Yi-Zhe Song.
\newblock {FS-COCO: Towards Understanding of Freehand Sketches of Common Objects in Context}.
\newblock In \emph{ECCV}, 2022.

\bibitem[Chowdhury et~al.(2023{\natexlab{a}})Chowdhury, Bhunia, Sain, Koley, Xiang, and Song]{chowdhury2023detection}
Pinaki~Nath Chowdhury, Ayan~Kumar Bhunia, Aneeshan Sain, Subhadeep Koley, Tao Xiang, and Yi-Zhe Song.
\newblock {What Can Human Sketches Do for Object Detection?}
\newblock In \emph{CVPR}, 2023{\natexlab{a}}.

\bibitem[Chowdhury et~al.(2023{\natexlab{b}})Chowdhury, Bhunia, Sain, Koley, Xiang, and Song]{chowdhury2023scenetrilogy}
Pinaki~Nath Chowdhury, Ayan~Kumar Bhunia, Aneeshan Sain, Subhadeep Koley, Tao Xiang, and Yi-Zhe Song.
\newblock {SceneTrilogy: On Human Scene-Sketch and its Complementarity with Photo and Text}.
\newblock In \emph{CVPR}, 2023{\natexlab{b}}.

\bibitem[Clark et~al.(2024)Clark, Vicol, Swersky, and Fleet]{clark2024draft}
Kevin Clark, Paul Vicol, Kevin Swersky, and David~J. Fleet.
\newblock {Directly Fine-Tuning Diffusion Models on Differentiable Rewards}.
\newblock In \emph{ICLR}, 2024.

\bibitem[Das et~al.(2022)Das, Yang, Hospedales, Xiang, and Song]{das2022sketchode}
Ayan Das, Yongxin Yang, Timothy~M. Hospedales, Tao Xiang, and Yi-Zhe Song.
\newblock {SketchODE: Learning Neural Sketch Representation in Continuous Time}.
\newblock In \emph{ICLR}, 2022.

\bibitem[Das et~al.(2023)Das, Yang, Hospedales, Xiang, and Song]{das2023chirodiff}
Ayan Das, Yongxin Yang, Timothy~M. Hospedales, Tao Xiang, and Yi-Zhe Song.
\newblock {ChiroDiff: Modelling Chirographic Data with Diffusion Models}.
\newblock In \emph{ICLR}, 2023.

\bibitem[Esser et~al.(2024)Esser, Kulal, Blattmann, Entezari, M{\"u}ller, Saini, Levi, Lorenz, Sauer, Boesel, et~al.]{esser2024sd3}
Patrick Esser, Sumith Kulal, Andreas Blattmann, Rahim Entezari, Jonas M{\"u}ller, Harry Saini, Yam Levi, Dominik Lorenz, Axel Sauer, Frederic Boesel, et~al.
\newblock Scaling rectified flow transformers for high-resolution image synthesis.
\newblock In \emph{ICML}, 2024.

\bibitem[Feng et~al.(2023)Feng, Zhu, Fu, Jampani, Akula, He, Basu, Wang, and Wang]{feng2023layoutgpt}
Weixi Feng, Wanrong Zhu, Tsu-Jui Fu, Varun Jampani, Arjun Akula, Xuehai He, Sugato Basu, Xin~Eric Wang, and William~Yang Wang.
\newblock {LayoutGPT: Compositional Visual Planning and Generation with Large Language Models}.
\newblock In \emph{NeurIPS}, 2023.

\bibitem[Frans et~al.(2022)Frans, Soros, and Witkowski]{frans2022clipdraw}
Kevin Frans, Lisa Soros, and Olaf Witkowski.
\newblock {Clipdraw: Exploring text-to-drawing synthesis through language-image encoders}.
\newblock \emph{NeurIPS}, 2022.

\bibitem[Frantar and Alistarh(2023)]{frantar2023sparsegpt}
Elias Frantar and Dan Alistarh.
\newblock {SparseGPT: Massive Language Models Can Be Accurately Pruned in One-Shot}.
\newblock In \emph{ICML}, 2023.

\bibitem[Gal et~al.(2024)Gal, Vinker, Alaluf, Bermano, Cohen-Or, Shamir, and Chechik]{gal2024breathing}
Rinon Gal, Yael Vinker, Yuval Alaluf, Amit Bermano, Daniel Cohen-Or, Ariel Shamir, and Gal Chechik.
\newblock Breathing life into sketches using text-to-video priors.
\newblock In \emph{CVPR}, 2024.

\bibitem[Gandikota et~al.(2023)Gandikota, Materzy{\'n}ska, Fiotto-Kaufman, and Bau]{gandikota2023erasing}
Rohit Gandikota, Joanna Materzy{\'n}ska, Jaden Fiotto-Kaufman, and David Bau.
\newblock {Erasing Concepts from Diffusion Models}.
\newblock In \emph{ICCV}, 2023.

\bibitem[Geng et~al.(2024{\natexlab{a}})Geng, Park, and Owens]{geng2024factorized}
Daniel Geng, Inbum Park, and Andrew Owens.
\newblock {Factorized Diffusion: Perceptual Illusions by Noise Decomposition}.
\newblock In \emph{ECCV}, 2024{\natexlab{a}}.

\bibitem[Geng et~al.(2024{\natexlab{b}})Geng, Park, and Owens]{geng2024visualanagrams}
Daniel Geng, Inbum Park, and Andrew Owens.
\newblock {Visual Anagrams: Generating Multi-View Optical Illusions with Diffusion Models}.
\newblock In \emph{CVPR}, 2024{\natexlab{b}}.

\bibitem[Ghosh et~al.(2023)Ghosh, Hajishirzi, and Schmidt]{ghosh2023geneval}
Dhruba Ghosh, Hannaneh Hajishirzi, and Ludwig Schmidt.
\newblock {GenEval: An Object-Focused Framework for Evaluating Text-to-Image Alignment}.
\newblock In \emph{NeurIPS}, 2023.

\bibitem[Ha and Eck(2018)]{ha2018sketchrnn}
David Ha and Douglas Eck.
\newblock {A Neural Representation of Sketch Drawings}.
\newblock In \emph{ICLR}, 2018.

\bibitem[Hertz et~al.(2022)Hertz, Perel, Giryes, Sorkine-Hornung, and Cohen-Or]{hertz2022spaghetti}
Amir Hertz, Or Perel, Raja Giryes, Olga Sorkine-Hornung, and Daniel Cohen-Or.
\newblock {SPAGHETTI: Editing Implicit Shapes Through Part Aware Generation}.
\newblock \emph{ACM TOG}, 2022.

\bibitem[Hertz et~al.(2023)Hertz, Aberman, and Cohen-Or]{hertz2023dds}
Amir Hertz, Kfir Aberman, and Daniel Cohen-Or.
\newblock {Delta Denoising Score}.
\newblock In \emph{ICCV}, 2023.

\bibitem[Hu et~al.(2023)Hu, Liu, Kasai, Wang, Ostendorf, Krishna, and Smith]{hu2023tifa}
Yushi Hu, Benlin Liu, Jungo Kasai, Yizhong Wang, Mari Ostendorf, Ranjay Krishna, and Noah~A. Smith.
\newblock {TIFA: Accurate and Interpretable Text-to-Image Faithfulness Evaluation with Question Answering}.
\newblock In \emph{ICCV}, 2023.

\bibitem[Huang et~al.(2023)Huang, Sun, Xie, Li, and Liu]{huang2023t2icompbench}
Kaiyi Huang, Kaiyue Sun, Enze Xie, Zhenguo Li, and Xihui Liu.
\newblock {T2I-CompBench: A Comprehensive Benchmark for Open-world Compositional Text-to-Image Generation}.
\newblock In \emph{NeurIPS}, 2023.

\bibitem[Huang et~al.(2024)Huang, Wang, Shi, Tang, Qi, and Zhang]{huang2024dreamtime}
Yukun Huang, Jianan Wang, Yukai Shi, Boshi Tang, Xianbiao Qi, and Lei Zhang.
\newblock {DreamTime: An Improved Optimization Strategy for Diffusion-Guided 3D Generation}.
\newblock In \emph{ICLR}, 2024.

\bibitem[Iluz et~al.(2023)Iluz, Vinker, Hertz, Berio, Cohen-Or, and Shamir]{iluz2023wordasimage}
Shir Iluz, Yael Vinker, Amir Hertz, Daniel Berio, Daniel Cohen-Or, and Ariel Shamir.
\newblock {Word-As-Image for Semantic Typography}.
\newblock \emph{ACM TOG}, 2023.

\bibitem[Jain et~al.(2023)Jain, Xie, and Abbeel]{jain2023vectorfusion}
Ajay Jain, Amber Xie, and Pieter Abbeel.
\newblock {VectorFusion: Text-to-SVG by Abstracting Pixel-Based Diffusion Models}.
\newblock In \emph{CVPR}, 2023.

\bibitem[Katzir et~al.(2024)Katzir, Patashnik, Cohen-Or, and Lischinski]{katzir2024nfsd}
Oren Katzir, Or Patashnik, Daniel Cohen-Or, and Dani Lischinski.
\newblock {Noise-free Score Distillation}.
\newblock In \emph{ICLR}, 2024.

\bibitem[Kim et~al.(2023)Kim, Lee, Choi, Jeong, Sohn, and Shin]{kim2023csd}
Subin Kim, Kyungmin Lee, June~Suk Choi, Jongheon Jeong, Kihyuk Sohn, and Jinwoo Shin.
\newblock {Collaborative Score Distillation for Consistent Visual Editing}.
\newblock In \emph{NeurIPS}, 2023.

\bibitem[Kirstain et~al.(2023)Kirstain, Polyak, Singer, Matiana, Penna, and Levy]{kirstain2023pickapic}
Yuval Kirstain, Adam Polyak, Uriel Singer, Shahbuland Matiana, Joe Penna, and Omer Levy.
\newblock {Pick-a-Pic: An Open Dataset of User Preferences for Text-to-Image Generation}.
\newblock In \emph{NeurIPS}, 2023.

\bibitem[Koley et~al.(2023)Koley, Bhunia, Sain, Chowdhury, Xiang, and Song]{koley2023picture}
Subhadeep Koley, Ayan~Kumar Bhunia, Aneeshan Sain, Pinaki~Nath Chowdhury, Tao Xiang, and Yi-Zhe Song.
\newblock {Picture that Sketch: Photorealistic Image Generation from Abstract Sketches}.
\newblock In \emph{CVPR}, 2023.

\bibitem[Koley et~al.(2024{\natexlab{a}})Koley, Bhunia, Sain, Chowdhury, Xiang, and Song]{koley2024abstraction}
Subhadeep Koley, Ayan~Kumar Bhunia, Aneeshan Sain, Pinaki~Nath Chowdhury, Tao Xiang, and Yi-Zhe Song.
\newblock {How to Handle Sketch-Abstraction in Sketch-Based Image Retrieval?}
\newblock In \emph{CVPR}, 2024{\natexlab{a}}.

\bibitem[Koley et~al.(2024{\natexlab{b}})Koley, Bhunia, Sain, Chowdhury, Xiang, and Song]{koley2024matchmakers}
Subhadeep Koley, Ayan~Kumar Bhunia, Aneeshan Sain, Pinaki~Nath Chowdhury, Tao Xiang, and Yi-Zhe Song.
\newblock {Text-to-Image Diffusion Models are Great Sketch-Photo Matchmakers}.
\newblock In \emph{CVPR}, 2024{\natexlab{b}}.

\bibitem[Koley et~al.(2024{\natexlab{c}})Koley, Bhunia, Sekhri, Sain, Chowdhury, Xiang, and Song]{koley2024itsall}
Subhadeep Koley, Ayan~Kumar Bhunia, Deeptanshu Sekhri, Aneeshan Sain, Pinaki~Nath Chowdhury, Tao Xiang, and Yi-Zhe Song.
\newblock {It's All About Your Sketch: Democratising Sketch Control in Diffusion Models}.
\newblock In \emph{CVPR}, 2024{\natexlab{c}}.

\bibitem[Koo et~al.(2023)Koo, Yoo, Nguyen, and Sung]{koo2023salad}
Juil Koo, Seungwoo Yoo, Minh~Hieu Nguyen, and Minhyuk Sung.
\newblock {SALAD: Part-Level Latent Diffusion for 3D Shape Generation and Manipulation}.
\newblock In \emph{ICCV}, 2023.

\bibitem[Koo et~al.(2024)Koo, Park, and Sung]{koo2024pds}
Juil Koo, Chanho Park, and Minhyuk Sung.
\newblock {Posterior Distillation Sampling}.
\newblock In \emph{CVPR}, 2024.

\bibitem[Li et~al.(2023)Li, Li, Savarese, and Hoi]{li2023blip2}
Junnan Li, Dongxu Li, Silvio Savarese, and Steven Hoi.
\newblock {BLIP-2: Bootstrapping Language-Image Pre-training with Frozen Image Encoders and Large Language Models}.
\newblock In \emph{ICML}, 2023.

\bibitem[Li et~al.(2024)Li, Zhang, and Yang]{li2024tp2o}
Jun Li, Zedong Zhang, and Jian Yang.
\newblock {TP2O: Creative Text Pair-to-Object Generation using Balance Swap-Sampling}.
\newblock In \emph{ECCV}, 2024.

\bibitem[Li et~al.(2020)Li, Luk{\'a}{\v{c}}, Gharbi, and Ragan-Kelley]{li2020diffvg}
Tzu-Mao Li, Michal Luk{\'a}{\v{c}}, Micha{\"e}l Gharbi, and Jonathan Ragan-Kelley.
\newblock {Differentiable Vector Graphics Rasterization for Editing and Learning}.
\newblock \emph{ACM TOG}, 2020.

\bibitem[Lian et~al.(2024)Lian, Li, Yala, and Darrell]{lian2024llmgrounded}
Long Lian, Boyi Li, Adam Yala, and Trevor Darrell.
\newblock {LLM-grounded Diffusion: Enhancing Prompt Understanding of Text-to-Image Diffusion Models with Large Language Models}.
\newblock \emph{TMLR}, 2024.

\bibitem[Liang et~al.(2024)Liang, Yang, Lin, Li, Xu, and Chen]{liang2024luciddreamer}
Yixun Liang, Xin Yang, Jiantao Lin, Haodong Li, Xiaogang Xu, and Yingcong Chen.
\newblock {LucidDreamer: Towards High-Fidelity Text-to-3D Generation via Interval Score Matching}.
\newblock In \emph{CVPR}, 2024.

\bibitem[Lin et~al.(2024)Lin, Pathak, Li, Li, Xia, Neubig, Zhang, and Ramanan]{lin2024vqascore}
Zhiqiu Lin, Deepak Pathak, Baiqi Li, Jiayao Li, Xide Xia, Graham Neubig, Pengchuan Zhang, and Deva Ramanan.
\newblock {Evaluating Text-to-Visual Generation with Image-to-Text Generation}.
\newblock In \emph{ECCV}, 2024.

\bibitem[Liu et~al.(2023)Liu, Li, Wu, and Lee]{liu2023llava}
Haotian Liu, Chunyuan Li, Qingyang Wu, and Yong~Jae Lee.
\newblock {Visual Instruction Tuning}.
\newblock In \emph{NeurIPS}, 2023.

\bibitem[Liu et~al.(2022)Liu, Li, Du, Torralba, and Tenenbaum]{liu2022composable}
Nan Liu, Shuang Li, Yilun Du, Antonio Torralba, and Joshua~B. Tenenbaum.
\newblock {Compositional Visual Generation with Composable Diffusion Models}.
\newblock In \emph{ECCV}, 2022.

\bibitem[McAllister et~al.(2024)McAllister, Ge, Huang, Jacobs, Efros, Holynski, and Kanazawa]{mcallister2024bridge}
David McAllister, Songwei Ge, Jia-Bin Huang, David~W. Jacobs, Alexei~A. Efros, Aleksander Holynski, and Angjoo Kanazawa.
\newblock {Rethinking Score Distillation as a Bridge Between Image Distributions}.
\newblock In \emph{NeurIPS}, 2024.

\bibitem[Meng et~al.(2022)Meng, He, Song, Song, Wu, Zhu, and Ermon]{meng2022sdedit}
Chenlin Meng, Yutong He, Yang Song, Jiaming Song, Jiajun Wu, Jun-Yan Zhu, and Stefano Ermon.
\newblock {SDEdit: Guided Image Synthesis and Editing with Stochastic Differential Equations}.
\newblock In \emph{ICLR}, 2022.

\bibitem[Nakayama et~al.(2023)Nakayama, Uy, Huang, Hu, Li, and Guibas]{nakayama2023difffacto}
George~Kiyohiro Nakayama, Mikaela~Angelina Uy, Jiahui Huang, Shi-Min Hu, Ke Li, and Leonidas Guibas.
\newblock Difffacto: Controllable part-based 3d point cloud generation with cross diffusion.
\newblock In \emph{ICCV}, 2023.

\bibitem[Ng et~al.(2024)Ng, Zhu, Song, and Xiang]{ng2024partcraft}
Kam~Woh Ng, Xiatian Zhu, Yi-Zhe Song, and Tao Xiang.
\newblock {PartCraft: Crafting Creative Objects by Parts}.
\newblock In \emph{ECCV}, 2024.

\bibitem[Peebles and Xie(2023)]{peebles2023dit}
William Peebles and Saining Xie.
\newblock {Scalable Diffusion Models with Transformers}.
\newblock In \emph{ICCV}, 2023.

\bibitem[Podell et~al.(2024)Podell, English, Lacey, Blattmann, Dockhorn, M{\"u}ller, Penna, and Rombach]{podell2024sdxl}
Dustin Podell, Zion English, Kyle Lacey, Andreas Blattmann, Tim Dockhorn, Jonas M{\"u}ller, Joe Penna, and Robin Rombach.
\newblock {SDXL: Improving Latent Diffusion Models for High-Resolution Image Synthesis}.
\newblock In \emph{ICLR}, 2024.

\bibitem[Poole et~al.(2023)Poole, Jain, Barron, and Mildenhall]{poole2023dreamfusion}
Ben Poole, Ajay Jain, Jonathan~T. Barron, and Ben Mildenhall.
\newblock {DreamFusion: Text-to-3D using 2D Diffusion}.
\newblock In \emph{ICLR}, 2023.

\bibitem[Qu et~al.(2023{\natexlab{a}})Qu, Gryaditskaya, Li, Pang, Xiang, and Song]{qu2023sketchxai}
Zhiyu Qu, Yulia Gryaditskaya, Ke Li, Kaiyue Pang, Tao Xiang, and Yi-Zhe Song.
\newblock {SketchXAI: A First Look at Explainability for Human Sketches}.
\newblock In \emph{CVPR}, 2023{\natexlab{a}}.

\bibitem[Qu et~al.(2023{\natexlab{b}})Qu, Xiang, and Song]{qu2023sketchdreamer}
Zhiyu Qu, Tao Xiang, and Yi-Zhe Song.
\newblock {SketchDreamer: Interactive Text-Augmented Creative Sketch Ideation}.
\newblock In \emph{BMVC}, 2023{\natexlab{b}}.

\bibitem[{Qwen Team}(2025)]{qwen3vl}
{Qwen Team}.
\newblock {Qwen3-VL}.
\newblock \url{https://github.com/QwenLM/Qwen3-VL}, 2025.

\bibitem[Radford et~al.(2021)Radford, Kim, Hallacy, Ramesh, Goh, Agarwal, Sastry, Askell, Mishkin, Clark, Krueger, and Sutskever]{radford2021clip}
Alec Radford, Jong~Wook Kim, Chris Hallacy, Aditya Ramesh, Gabriel Goh, Sandhini Agarwal, Girish Sastry, Amanda Askell, Pamela Mishkin, Jack Clark, Gretchen Krueger, and Ilya Sutskever.
\newblock {Learning Transferable Visual Models From Natural Language Supervision}.
\newblock In \emph{ICML}, 2021.

\bibitem[Richardson et~al.(2024)Richardson, Goldberg, Alaluf, and Cohen-Or]{richardson2024conceptlab}
Elad Richardson, Kfir Goldberg, Yuval Alaluf, and Daniel Cohen-Or.
\newblock {ConceptLab: Creative Concept Generation using VLM-Guided Diffusion Prior Constraints}.
\newblock \emph{ACM TOG}, 2024.

\bibitem[Rocamonde et~al.(2024)Rocamonde, Montesinos, Nava, Perez, and Lindner]{rocamonde2024vlmrm}
Juan Rocamonde, Victoriano Montesinos, Elvis Nava, Ethan Perez, and David Lindner.
\newblock {Vision-Language Models are Zero-Shot Reward Models for Reinforcement Learning}.
\newblock In \emph{ICLR}, 2024.

\bibitem[Rodriguez et~al.(2025)Rodriguez, Puri, Agarwal, Laradji, Rodriguez, Rajeswar, Vazquez, Pal, and Pedersoli]{rodriguez2025starvector}
Juan~A. Rodriguez, Abhay Puri, Shubham Agarwal, Issam~H. Laradji, Pau Rodriguez, Sai Rajeswar, David Vazquez, Christopher Pal, and Marco Pedersoli.
\newblock {StarVector: Generating Scalable Vector Graphics Code from Images and Text}.
\newblock In \emph{CVPR}, 2025.

\bibitem[Rombach et~al.(2022)Rombach, Blattmann, Lorenz, Esser, and Ommer]{rombach2022ldm}
Robin Rombach, Andreas Blattmann, Dominik Lorenz, Patrick Esser, and Bj{\"o}rn Ommer.
\newblock {High-Resolution Image Synthesis with Latent Diffusion Models}.
\newblock In \emph{CVPR}, 2022.

\bibitem[Saharia et~al.(2022)Saharia, Chan, Saxena, Li, Whang, Denton, Ghasemipour, Gontijo~Lopes, Karagol~Ayan, Salimans, et~al.]{saharia2022imagen}
Chitwan Saharia, William Chan, Saurabh Saxena, Lala Li, Jay Whang, Emily~L Denton, Kamyar Ghasemipour, Raphael Gontijo~Lopes, Burcu Karagol~Ayan, Tim Salimans, et~al.
\newblock Photorealistic text-to-image diffusion models with deep language understanding.
\newblock \emph{NeurIPS}, 2022.

\bibitem[Sain et~al.(2023)Sain, Bhunia, Chowdhury, Koley, Xiang, and Song]{sain2023clip}
Aneeshan Sain, Ayan~Kumar Bhunia, Pinaki~Nath Chowdhury, Subhadeep Koley, Tao Xiang, and Yi-Zhe Song.
\newblock {CLIP for All Things Zero-Shot Sketch-Based Image Retrieval, Fine-Grained or Not}.
\newblock In \emph{CVPR}, 2023.

\bibitem[Sangkloy et~al.(2016)Sangkloy, Burnell, Ham, and Hays]{sangkloy2016sketchy}
Patsorn Sangkloy, Nathan Burnell, Cusuh Ham, and James Hays.
\newblock {The Sketchy Database: Learning to Retrieve Badly Drawn Bunnies}.
\newblock \emph{ACM TOG}, 2016.

\bibitem[Sangkloy et~al.(2022)Sangkloy, Jitkrittum, Yang, and Hays]{sangkloy2022thousand}
Patsorn Sangkloy, Wittawat Jitkrittum, Diyi Yang, and James Hays.
\newblock {A Sketch Is Worth a Thousand Words: Image Retrieval with Text and Sketch}.
\newblock In \emph{ECCV}, 2022.

\bibitem[Sun et~al.(2024)Sun, Liu, Bair, and Kolter]{sun2024wanda}
Mingjie Sun, Zhuang Liu, Anna Bair, and J.~Zico Kolter.
\newblock {A Simple and Effective Pruning Approach for Large Language Models}.
\newblock In \emph{ICLR}, 2024.

\bibitem[Tanveer et~al.(2023)Tanveer, Wang, Mahdavi-Amiri, and Zhang]{tanveer2023dsfusion}
Maham Tanveer, Yizhi Wang, Ali Mahdavi-Amiri, and Hao Zhang.
\newblock {DS-Fusion: Artistic Typography via Discriminated and Stylized Diffusion}.
\newblock In \emph{ICCV}, 2023.

\bibitem[Thamizharasan et~al.(2024)Thamizharasan, Liu, Agarwal, Fisher, Gharbi, Wang, Jacobson, and Kalogerakis]{thamizharasan2024vecfusion}
Vikas Thamizharasan, Difan Liu, Shantanu Agarwal, Matthew Fisher, Micha{\"e}l Gharbi, Oliver Wang, Alec Jacobson, and Evangelos Kalogerakis.
\newblock {VecFusion: Vector Font Generation with Diffusion}.
\newblock In \emph{CVPR}, 2024.

\bibitem[van~der Maaten and Hinton(2008)]{vandermaaten2008tsne}
Laurens van~der Maaten and Geoffrey Hinton.
\newblock {Visualizing Data using t-SNE}.
\newblock \emph{JMLR}, 2008.

\bibitem[Vinker et~al.(2022)Vinker, Pajouheshgar, Bo, Bachmann, Bermano, Cohen-Or, Zamir, and Shamir]{vinker2022clipasso}
Yael Vinker, Ehsan Pajouheshgar, Jessica~Y. Bo, Roman~Christian Bachmann, Amit~Haim Bermano, Daniel Cohen-Or, Amir Zamir, and Ariel Shamir.
\newblock {CLIPasso: Semantically-Aware Object Sketching}.
\newblock \emph{ACM TOG}, 2022.

\bibitem[Vinker et~al.(2023{\natexlab{a}})Vinker, Alaluf, Cohen-Or, and Shamir]{vinker2023clipascene}
Yael Vinker, Yuval Alaluf, Daniel Cohen-Or, and Ariel Shamir.
\newblock {CLIPascene: Scene Sketching with Different Types and Levels of Abstraction}.
\newblock In \emph{ICCV}, 2023{\natexlab{a}}.

\bibitem[Vinker et~al.(2023{\natexlab{b}})Vinker, Voynov, Cohen-Or, and Shamir]{vinker2023inspiration}
Yael Vinker, Andrey Voynov, Daniel Cohen-Or, and Ariel Shamir.
\newblock {Concept Decomposition for Visual Exploration and Inspiration}.
\newblock \emph{ACM TOG}, 2023{\natexlab{b}}.

\bibitem[Vinker et~al.(2025)Vinker, Shaham, Zheng, Zhao, Fan, and Torralba]{vinker2025sketchagent}
Yael Vinker, Tamar~Rott Shaham, Kristine Zheng, Alex Zhao, Judith~E. Fan, and Antonio Torralba.
\newblock {SketchAgent: Language-Driven Sequential Sketch Generation}.
\newblock In \emph{CVPR}, 2025.

\bibitem[Voynov et~al.(2023)Voynov, Aberman, and Cohen-Or]{voynov2023sketchguided}
Andrey Voynov, Kfir Aberman, and Daniel Cohen-Or.
\newblock {Sketch-Guided Text-to-Image Diffusion Models}.
\newblock In \emph{ACM SIGGRAPH}, 2023.

\bibitem[Wallace et~al.(2024)Wallace, Dang, Rafailov, Zhou, Lou, Purushwalkam, Ermon, Xiong, Joty, and Naik]{wallace2024diffusiondpo}
Bram Wallace, Meihua Dang, Rafael Rafailov, Linqi Zhou, Aaron Lou, Senthil Purushwalkam, Stefano Ermon, Caiming Xiong, Shafiq Joty, and Nikhil Naik.
\newblock {Diffusion Model Alignment Using Direct Preference Optimization}.
\newblock In \emph{CVPR}, 2024.

\bibitem[Wang et~al.(2023{\natexlab{a}})Wang, Du, Li, Yeh, and Shakhnarovich]{wang2023sjc}
Haochen Wang, Xiaodan Du, Jiahao Li, Raymond~A. Yeh, and Greg Shakhnarovich.
\newblock {Score Jacobian Chaining: Lifting Pretrained 2D Diffusion Models for 3D Generation}.
\newblock In \emph{CVPR}, 2023{\natexlab{a}}.

\bibitem[Wang et~al.(2023{\natexlab{b}})Wang, Deng, Qi, Li, and Song]{wang2023sketchknitter}
Qiang Wang, Haoge Deng, Yonggang Qi, Da Li, and Yi-Zhe Song.
\newblock {SketchKnitter: Vectorized Sketch Generation with Diffusion Models}.
\newblock In \emph{ICLR}, 2023{\natexlab{b}}.

\bibitem[Wang et~al.(2023{\natexlab{c}})Wang, Lu, Wang, Bao, Li, Su, and Zhu]{wang2023prolificdreamer}
Zhengyi Wang, Cheng Lu, Yikai Wang, Fan Bao, Chongxuan Li, Hang Su, and Jun Zhu.
\newblock {ProlificDreamer: High-Fidelity and Diverse Text-to-3D Generation with Variational Score Distillation}.
\newblock In \emph{NeurIPS}, 2023{\natexlab{c}}.

\bibitem[Wu et~al.(2025)Wu, Li, Zhou, Lin, Gao, Yan, Yin, Bai, Xu, Chen, et~al.]{wu2025qwenimage}
Chenfei Wu, Jiahao Li, Jingren Zhou, Junyang Lin, Kaiyuan Gao, Kun Yan, Sheng-ming Yin, Shuai Bai, Xiao Xu, Yilei Chen, et~al.
\newblock Qwen-image technical report.
\newblock \emph{arXiv preprint arXiv:2508.02324}, 2025.

\bibitem[Wu et~al.(2023)Wu, Su, Ma, and Liao]{wu2023iconshop}
Ronghuan Wu, Wanchao Su, Kede Ma, and Jing Liao.
\newblock {IconShop: Text-Guided Vector Icon Synthesis with Autoregressive Transformers}.
\newblock \emph{ACM TOG}, 2023.

\bibitem[Wu et~al.(2024)Wu, Lian, Gonzalez, Li, and Darrell]{wu2024sld}
Tsung-Han Wu, Long Lian, Joseph~E. Gonzalez, Boyi Li, and Trevor Darrell.
\newblock {Self-correcting LLM-controlled Diffusion Models}.
\newblock In \emph{CVPR}, 2024.

\bibitem[Xing et~al.(2023)Xing, Wang, Zhou, Zhang, Yu, and Xu]{xing2023diffsketcher}
Ximing Xing, Chuang Wang, Haitao Zhou, Jing Zhang, Qian Yu, and Dong Xu.
\newblock {DiffSketcher: Text Guided Vector Sketch Synthesis through Latent Diffusion Models}.
\newblock In \emph{NeurIPS}, 2023.

\bibitem[Xing et~al.(2024)Xing, Zhou, Wang, Zhang, Xu, and Yu]{xing2024svgdreamer}
Ximing Xing, Haitao Zhou, Chuang Wang, Jing Zhang, Dong Xu, and Qian Yu.
\newblock {SVGDreamer: Text Guided SVG Generation with Diffusion Model}.
\newblock In \emph{CVPR}, 2024.

\bibitem[Xu et~al.(2023)Xu, Liu, Wu, Tong, Li, Ding, Tang, and Dong]{xu2023imagereward}
Jiazheng Xu, Xiao Liu, Yuchen Wu, Yuxuan Tong, Qinkai Li, Ming Ding, Jie Tang, and Yuxiao Dong.
\newblock {ImageReward: Learning and Evaluating Human Preferences for Text-to-Image Generation}.
\newblock In \emph{NeurIPS}, 2023.

\bibitem[Xu et~al.(2022)Xu, Hospedales, Yin, Song, Xiang, and Wang]{xu2022sketchsurvey}
Peng Xu, Timothy~M Hospedales, Qiyue Yin, Yi-Zhe Song, Tao Xiang, and Liang Wang.
\newblock Deep learning for free-hand sketch: A survey.
\newblock \emph{IEEE TPAMI}, 2022.

\bibitem[Yang et~al.(2024{\natexlab{a}})Yang, Yu, Meng, Xu, Ermon, and Cui]{yang2024rpg}
Ling Yang, Zhaochen Yu, Chenlin Meng, Minkai Xu, Stefano Ermon, and Bin Cui.
\newblock {Mastering Text-to-Image Diffusion: Recaptioning, Planning, and Generating with Multimodal LLMs}.
\newblock In \emph{ICML}, 2024{\natexlab{a}}.

\bibitem[Yang et~al.(2024{\natexlab{b}})Yang, Wang, Li, Lin, Lin, Liu, and Wang]{yang2024idea2img}
Zhengyuan Yang, Jianfeng Wang, Linjie Li, Kevin Lin, Chung-Ching Lin, Zicheng Liu, and Lijuan Wang.
\newblock {Idea2Img: Iterative Self-Refinement with GPT-4V for Automatic Image Design and Generation}.
\newblock In \emph{ECCV}, 2024{\natexlab{b}}.

\bibitem[Ye et~al.(2024)Ye, Liu, Li, Wang, Wang, Wang, Duan, and Zhu]{ye2024dreamreward}
Junliang Ye, Fangfu Liu, Qixiu Li, Zhengyi Wang, Yikai Wang, Xinzhou Wang, Yueqi Duan, and Jun Zhu.
\newblock {Dreamreward: Text-to-3d generation with human preference}.
\newblock In \emph{ECCV}, 2024.

\bibitem[Yu et~al.(2024)Yu, Guo, Li, Liang, Zhang, and Qi]{yu2024csd}
Xin Yu, Yuan-Chen Guo, Yangguang Li, Ding Liang, Song-Hai Zhang, and Xiaojuan Qi.
\newblock {Text-to-3D with Classifier Score Distillation}.
\newblock In \emph{ICLR}, 2024.

\bibitem[Zhai et~al.(2023)Zhai, Mustafa, Kolesnikov, and Beyer]{zhai2023siglip}
Xiaohua Zhai, Basil Mustafa, Alexander Kolesnikov, and Lucas Beyer.
\newblock {Sigmoid Loss for Language Image Pre-Training}.
\newblock In \emph{ICCV}, 2023.

\bibitem[Zhang et~al.(2023)Zhang, Rao, and Agrawala]{zhang2023controlnet}
Lvmin Zhang, Anyi Rao, and Maneesh Agrawala.
\newblock {Adding Conditional Control to Text-to-Image Diffusion Models}.
\newblock In \emph{ICCV}, 2023.

\bibitem[Zhang et~al.(2024)Zhang, Zhao, and Liao]{zhang2024neuralpath}
Peiying Zhang, Nanxuan Zhao, and Jing Liao.
\newblock {Text-to-Vector Generation with Neural Path Representation}.
\newblock \emph{ACM TOG}, 2024.

\bibitem[Zhu et~al.(2025)Zhu, Wang, Chen, Liu, Ye, Gu, Tian, Duan, Su, Shao, et~al.]{zhu2025internvl3}
Jinguo Zhu, Weiyun Wang, Zhe Chen, Zhaoyang Liu, Shenglong Ye, Lixin Gu, Hao Tian, Yuchen Duan, Weijie Su, Jie Shao, et~al.
\newblock Internvl3: Exploring advanced training and test-time recipes for open-source multimodal models.
\newblock \emph{arXiv preprint arXiv:2504.10479}, 2025.

\end{thebibliography}
\end{document}